\documentclass[10pt,twocolumn,letterpaper]{article}

\PassOptionsToPackage{table}{xcolor}
\usepackage[pagenumbers]{cvpr}  %

\usepackage{comment}

\usepackage{cuted} %

\usepackage{currfile} %

\usepackage{caption} %

\newcommand{\ourmethod}{KeyLoc\xspace} %
\DeclareMathOperator*{\argmin}{arg\,min}

\usepackage{multirow}

\newcommand{\suppmat}{\textit{Supp.~Mat.}}

\newcommand{\point}{\mathbf{p}}

\newcommand{\pointfeatureset}{\mathbf{g}}
\newcommand{\pointfeature}{\mathbf{f}}
\newcommand{\pcd}{\mathcal{P}}
\newcommand{\revisedpcd}{\mathcal{P}'}
\newcommand{\landmarks}{\mathcal{P}_{\mathrm{L}}}

\AtBeginDocument{\definecolor{keylocrow}{RGB}{234,241,253}} %

\definecolor{cvprblue}{rgb}{0.21,0.49,0.74}
\usepackage[pagebackref,breaklinks,colorlinks,allcolors=cvprblue]{hyperref}
\usepackage[table]{xcolor}
\definecolor{reprocolor}{gray}{0.35}  %
\newcommand{\repro}[1]{#1}

\newcommand{\keyicon}{\raisebox{-0.2em}{\includegraphics[height=1.1em]{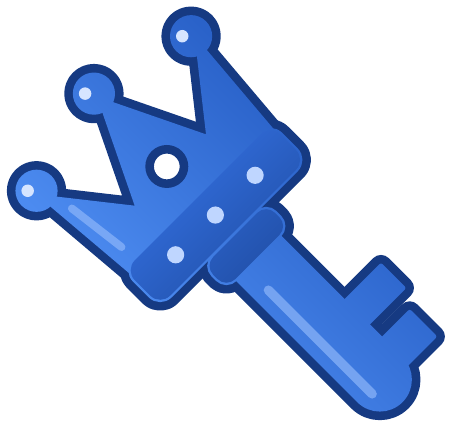}}}
\title{\texorpdfstring{\keyicon\,}{}KeyLoc: Keypoints, Not Gaussians, as Landmarks for Visual Relocalization}

\author{%
Wenlei Yang$^{1}$ \quad Alessio Mazzucchelli$^{2,3}$ \quad Elisa Ricci$^{4,2}$\\
Gabriele Costante$^{5}$ \quad Yiming Wang$^{2}$ \quad Simone Felicioni$^{4}$\\[0.2em]
{\small $^{1}$Politecnico di Milano \quad $^{2}$Fondazione Bruno Kessler \quad $^{3}$Universitat Polit\`ecnica de Catalunya}\\
{\small $^{4}$University of Trento \quad $^{5}$University of Perugia}
}

\begin{document}
\maketitle
\begin{strip}
\centering
\includegraphics[width=\linewidth]{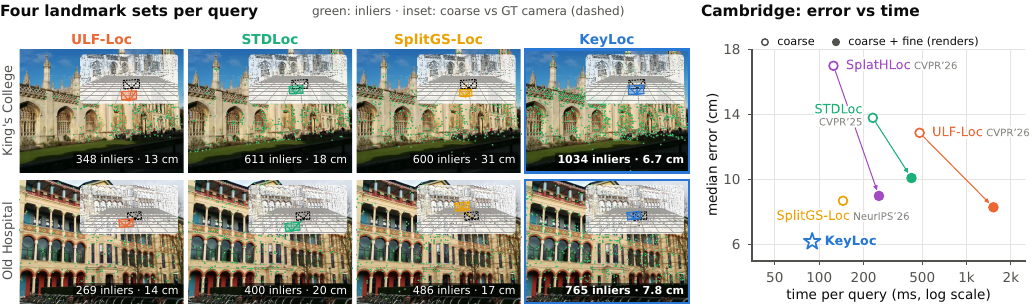}
\vspace{-20pt}
\captionsetup{hypcap=false}
\captionof{figure}{\textbf{Keypoint landmarks provide more inliers and better pose estimates, with no fine stage.}
Left: two Cambridge queries matched against the landmarks of four methods. Green dots: PnP-RANSAC inliers. Numbers: inlier count and coarse pose error. Inset: coarse camera (solid) and ground truth (dashed) on a 10\,cm grid.
Right: median translation error, averaged across the five Cambridge scenes, versus mean time per query on a single A100 GPU. Hollow marker: coarse stage. Filled marker: results after the fine stage.%
}
\captionsetup{hypcap=true}
\label{fig:teaser}%
\end{strip}

\begin{abstract}
Visual relocalization methods based on 3D Gaussian Splatting have recently gained attention, achieving promising results.
State-of-the-art methods typically adopt a coarse-to-fine pipeline, where the coarse stage initializes the camera pose by matching query keypoints to Gaussian landmarks.
Since refinement can hardly recover from poor initialization, this stage is critical.
However, our in-depth investigation identifies three limitations of Gaussian landmarks.
First, placement: Gaussian centers may not coincide with the 3D points observed by image keypoints, introducing spatial offsets.
Second, descriptors: aggregating features across multiple views with inconsistent appearances can reduce landmark discriminability.
Third, coverage: fixed landmark budgets and scoring criteria may exclude useful keypoints.
To address these limitations, we introduce KeyLoc, a coarse-only framework that constructs landmarks directly from training-view keypoints rather than Gaussian centers. At query time, it estimates camera poses through keypoint--landmark matching, without map rendering.
Experiments on four datasets show that KeyLoc alone rivals or outperforms full coarse-to-fine pipelines while achieving the lowest inference time.
Project page: \href{https://wenlyver.github.io/keyloc-reloc/}{\texttt{wenlyver.github.io/keyloc-reloc}}.

\end{abstract}
\section{Introduction} \label{sec:intro}
Visual relocalization estimates the 6-DoF camera pose of a query image in a known scene, serving as a core component of augmented reality, robot navigation and loop closure. 
Three families of methods dominate the field.
Structure-based pipelines match local image features against a sparse structure-from-motion (SfM) model~\cite{sattler2012activesearch,sarlin2019hloc}.
A more recent family learns scene-specific representations with a network to infer geometric information from visual observations. It includes absolute pose regression (APR), which directly predicts camera poses from images~\cite{kendall2015posenet,brahmbhatt2018geometry}, and
scene coordinate regression (SCR), which predicts 3D coordinates for image pixels~\cite{brachmann2022dsacstar,brachmann2023ace,wang2024glace}.

Rendering-based methods have emerged as a competitive alternative. 
They build on radiance fields, in particular 3D Gaussian Splatting (3DGS)~\cite{kerbl20233dgs}.
Its fast and realistic novel view synthesis made it popular for relocalization, since one model serves both as the map and as a renderer~\cite{botashev2024gsloc,liu2025gscpr,sidorov2025gsplatloc,cheng2025logs}.
Current state-of-the-art relocalizers are based on 3DGS and share a \emph{two-stage} coarse-to-fine framework~\cite{stdloc2025,ulfloc2026,splathloc2026}.
The \emph{coarse localization} stage takes only the query image and estimates an initial pose, typically by matching query features to 3D Gaussian landmarks.
Then, the \emph{fine localization} stage takes the query image and the coarse estimate, and returns an updated pose. %
It renders the map at the current estimate, matches the rendering to the query, lifts the matches to 3D with the rendered depth and solves PnP with RANSAC~\cite{fischler1981ransac}. %

While 3DGS excels at novel view rendering, providing advantages in the fine localization stage, our preliminary analysis reveals that Gaussian primitives are not ideal as 3D landmarks for the coarse stage (\cref{sec:preliminary}).
In existing methods, Gaussian centers are mostly used as landmark positions, while their descriptors are constructed either by optimizing feature fields~\cite{sidorov2025gsplatloc,stdloc2025} or by aggregating features lifted from multiple views~\cite{ulfloc2026,lee2026disambiguating}. This leads to three main problems.
First, \emph{placement}: a Gaussian covers an extended 3D region, but only its center serves as a landmark.
A query keypoint is therefore matched to that center and not to the 3D point it observes, introducing 2D-3D correspondence errors.
Second, \emph{descriptors}: each landmark descriptor aggregates features from multiple views. When these features are not multi-view consistent, the aggregated descriptor loses distinctiveness, making matching with query keypoints unreliable. 
Third, \emph{coverage}: sampling landmarks from Gaussians with a fixed budget (\eg 20K) constrains the geometrical span across diverse scenes.
This risks omitting viable keypoint candidates based on Gaussian placement or selection criteria rather than keypoint quality.

All three matter in the coarse stage: accurate \emph{placement} makes correspondences precise, distinctive \emph{descriptors} make them correct, and broad \emph{coverage} makes them sufficient.
Otherwise, correspondences can be sparse and noisy, 
and PnP-RANSAC fails to recover an accurate pose.
Existing methods partially tackle these problems. SplitGS-Loc~\cite{lee2026disambiguating} attempts to alleviate the \emph{placement} problem by splitting Gaussians to improve their 2D-3D correspondence. Similarly, ULF-Loc~\cite{ulfloc2026} addresses the \emph{descriptor} problem by mitigating alpha-blending feature bias, yet leaves multi-view inconsistency entirely neglected. No method tackles all three jointly, so the coarse stage remains suboptimal.

Since Gaussian landmarks are limited in these aspects, we introduce \ourmethod, focusing on constructing the 3D landmarks from keypoints in multiple training views in the coarse stage (\cref{fig:teaser}).
\ourmethod is in line with structure-based localization~\cite{sarlin2019hloc,sattler2017efficient}, but we explicitly address the above-mentioned limitations by enforcing multi-view and geometric consistency.
Specifically, to address the \emph{placement} problem, \ourmethod builds 3D points by lifting 2D keypoints of the training views to 3D with depth, and then refining each point across the views that observe it. This provides landmarks directly anchored to image keypoints, rather than to Gaussian centers, as they may not coincide with the keypoints in 3D. 
To improve the \emph{descriptors}, a keypoint in a training view is associated with an existing landmark only if its feature vector is consistent with the landmark's descriptor. Otherwise, a keypoint with low similarity initializes a new landmark.
Finally, to address \emph{coverage}, we derive the landmark set directly from the available keypoints, without imposing any budget. %

We evaluate on indoor (7-Scenes~\cite{shotton2013scoreforests}, 12-Scenes~\cite{valentin2016twelvescenes}, Indoor6~\cite{do2022sld}) and outdoor (Cambridge Landmarks~\cite{kendall2015posenet}) benchmarks.
With the coarse stage alone, \ourmethod achieves the lowest median error among all coarse stages.
It reduces the median error by 19\% and 29\% compared with the next-best coarse stage on 7-Scenes and Cambridge, respectively.
It also outperforms full coarse-to-fine pipelines on Cambridge and 12-Scenes, and on Indoor6 in all metrics but the mean translation error. Combined with an existing fine stage, it further achieves the lowest error on 7-Scenes.

\noindent To summarize, our contributions are three-fold:
\begin{itemize}
    \item We show with dedicated analyses that Gaussian landmarks limit the coarse stage of relocalizers in placement, descriptors and coverage.
    \item We propose \ourmethod, which builds landmarks from training-view keypoints with multi-view and geometric consistency, without fixed landmark budget.
    \item \ourmethod achieves the best localization accuracy among coarse stages on four datasets at the lowest latency, while even surpassing the two-stage pipelines on Cambridge and 12-Scenes.
\end{itemize}

\section{Related Work}
\label{sec:related}
\begin{figure*}[t!]
    \centering
    \makebox[\textwidth][l]{%
        \makebox[2.0in]{\large\textbf{1. Placement}}\hspace{0.1375in}%
        \makebox[2.1in]{\large\textbf{2. Descriptors}}\hspace{0.1375in}%
        \makebox[2.5in]{\large\textbf{3. Coverage}}}\\[1pt]
    \makebox[\textwidth][l]{\rule{2.0in}{0.4pt}\hspace{0.1375in}\rule{2.1in}{0.4pt}\hspace{0.1375in}\rule{2.5in}{0.4pt}}\\[3pt]
    \includegraphics[width=\textwidth]{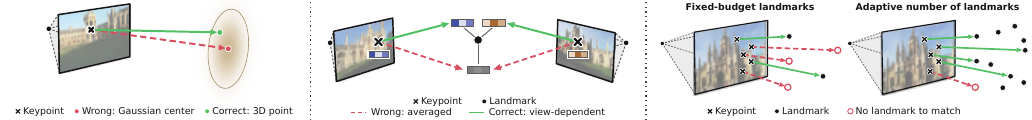}\\[0pt]
    \includegraphics[width=\textwidth]{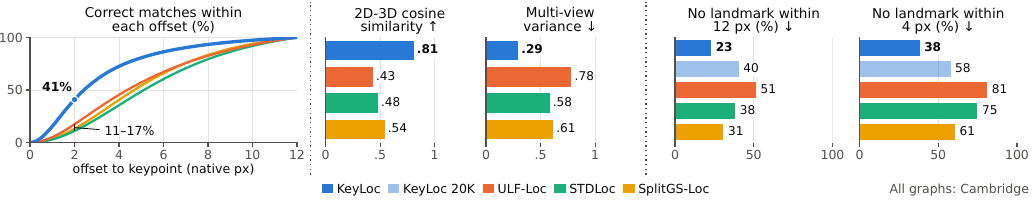}
    \vspace{-20pt}
    \caption{\textbf{The three problems of Gaussian landmarks.} Top: illustrations. Bottom: measurements on Cambridge (\cref{sec:preliminary}).
    \textbf{1. Placement.} Gaussian centers lie farther from the keypoints they match than the landmarks of \ourmethod.
    \textbf{2. Descriptors.} Existing methods merge dissimilar features into one descriptor: low similarity to the descriptor and high variance across views.
    \textbf{3. Coverage.} A fixed budget of landmarks leaves many query keypoints with no landmark nearby. \ourmethod 20K keeps the 20K landmarks with most observations.
    }
    \label{fig:problems}
\end{figure*}

\noindent\textbf{Structure-based and hierarchical localization.}
Structure-based methods establish 2D--3D correspondences between the query and a sparse SfM model~\cite{schonberger2016sfm}.
They then estimate the pose with a PnP solver~\cite{lepetit2009epnp} inside RANSAC~\cite{fischler1981ransac}.
Early methods match handcrafted features directly against the 3D points~\cite{lowe2004sift,sattler2011direct,sattler2012activesearch}.
Learning-based methods have progressively improved the matching pipeline, from keypoint detection and description~\cite{detone2018superpoint,dusmanu2019d2net,revaud2019r2d2,potje2024xfeat}, sparse~\cite{sarlin2020superglue,lindenberger2023lightglue} and semi-dense or dense matchers~\cite{sun2021loftr,wang2024eloftr,lu2025jamma,leroy2024mast3r,giang2024deviloc}, yielding more robust correspondences.
Hierarchical pipelines such as HLoc~\cite{sarlin2019hloc} and InLoc~\cite{taira2018inloc} first retrieve database images with global descriptors~\cite{arandjelovic2016netvlad,torii2015densevlad,alibey2023mixvpr,izquierdo2024salad,lowry2016vprsurvey}.
They then match only against the retrieved views.
Several other lines of work extend this setting, as mesh-based maps~\cite{panek2022meshloc}, direct feature-metric alignment~\cite{sarlin2021pixloc}, descriptor-free matching~\cite{wang2024dgcgnn}, scene-specific landmarks~\cite{do2022sld}, or virtual keyframes rendered to cover large viewpoint changes~\cite{li2025gpvkvl}.
Closest to \ourmethod, Ye~\etal~\cite{ye2021surfel} grow map points by projecting them into posed training views with depth from a surfel map, and FaVoR~\cite{polizzi2025favor} triangulates keypoints tracked across posed training images.
\ourmethod returns to the classical direct matching paradigm~\cite{sattler2011direct,sattler2012activesearch,sattler2017efficient}, matching query keypoints to all landmarks without an image retrieval stage. 
Unlike SfM-based approaches, which require pairwise matches and sufficient triangulation angles, \ourmethod lifts keypoints using the estimated depth, enabling landmarks to be built even from observations with small baselines. 

\noindent\textbf{Regression-based localization.}
Absolute pose regression (APR) maps an image directly to a pose~\cite{kendall2015posenet,shavit2021mstransformer,shavit2022pae,chen2022dfnet,lin2024pmnet}.
Several works augment APR training with synthesized views~\cite{purkait2018synthetic,moreau2022lens,li2025rap} or refine its output by feature synthesis~\cite{chen2024nefes,liu2024hrapr}.
Map-relative regression~\cite{chen2024marepo} and relative pose regression~\cite{dong2025reloc3r,arnold2022mapfree} improve generalization, but accuracy remains below geometry-based methods.
Scene coordinate regression (SCR) regresses dense 3D coordinates and solves PnP-RANSAC~\cite{shotton2013scoreforests,brachmann2018dsacpp,brachmann2022dsacstar,li2020hscnet}.
ACE~\cite{brachmann2023ace} reduced mapping time to minutes.
Later work scales SCR~\cite{wang2024glace}, decouples the network from the map~\cite{tang2023neumap,bruns2025aceg,barroso2026scene}, or adds uncertainty~\cite{chen2024nerfscr}.
These methods can serve as the coarse localization stage, and several approaches refine their outputs~\cite{liu2025gscpr,liu2024hrapr}.

\noindent\textbf{Radiance-field-based localization.}
Neural radiance fields~\cite{mildenhall2020nerf} enabled pose estimation through inverse rendering~\cite{yenchen2021inerf} and matching against rendered or implicit features~\cite{moreau2023crossfire,zhao2024pnerfloc,zhou2024nerfmatch,zhai2025neuraloc}.
3DGS~\cite{kerbl20233dgs} further accelerated rendering, enabling its integration into the loop.
There are three main approaches: %
(i) photometric or inverse-rendering refinement~\cite{botashev2024gsloc,sun2023icomma,cheng2025logs,sidorov2025gsplatloc}, which is sensitive to the initialization and appearance changes; (ii) direct pose estimation from a Gaussian model~\cite{bortolon20246dgs}; or (iii) matching-based refinement of APR or SCR predictions~\cite{liu2025gscpr}.
Recent work also investigates refinement under pose-prior and geometric uncertainty~\cite{kong2026rethinking}.
A separate line distills 2D features into Gaussians, following feature fields~\cite{zhou2024feature3dgs,qin2024langsplat,shi2024legaussians}.
These distilled features are used for 2D--3D matching~\cite{sidorov2025gsplatloc,zhai2025splatloc,pietrantoni2025gsffs}.
The most competitive approaches in the literature follow this line. Among them, STDLoc~\cite{stdloc2025} introduces a sparse-to-dense pipeline with a scene-specific keypoint detector and dense rendered-feature refinement. ULF-Loc~\cite{ulfloc2026} shows that $\alpha$-blended feature distillation yields biased per-Gaussian descriptors. It replaces them with geometry-weighted feature fusion, coupled with keypoint-consistent landmark sampling.
SplatHLoc~\cite{splathloc2026} argues that rendered features suffer from a gap with respect to query features. It exploits their complementary strengths through coarse matching with rendered features and semi-dense fine matching~\cite{lu2025jamma} on RGB views. %
Finally, SplitGS-Loc~\cite{lee2026disambiguating} tackles the ambiguity of 2D--3D correspondences by splitting Gaussians into smaller components.
\ourmethod adopts a different strategy for landmark construction, deriving them from 2D keypoints rather than using 3D Gaussian centers.
\section{Preliminary} \label{sec:preliminary}

\begin{figure*}[t!]
\centering
\includegraphics[width=\linewidth]{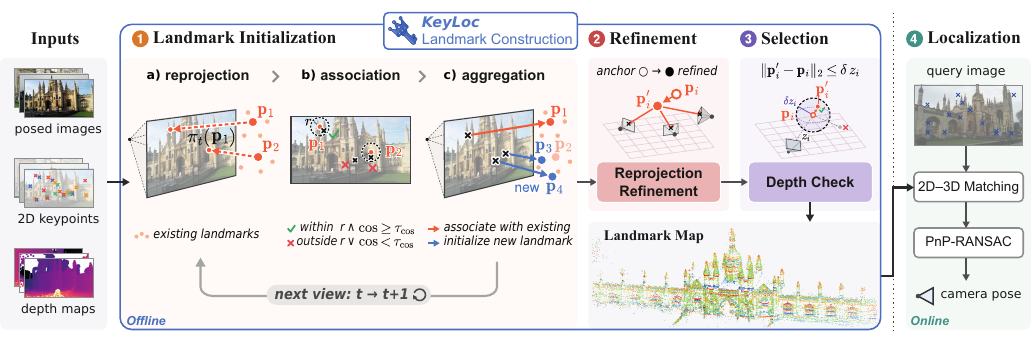}
\vspace{-20pt}
\captionsetup{hypcap=false}
\captionof{figure}{\textbf{Overview of \ourmethod.}
 \textbf{Inputs:} SuperPoint keypoints and depth maps of the posed training images, provided by any depth estimator.
(1) \textbf{Landmark Initialization:} A keypoint is associated with a visible landmark if it lies within $r$ of its reprojection and their cosine similarity is at least $\tau_{\mathrm{cos}}$. Otherwise, it starts a new landmark.
(2) \textbf{Landmark Refinement:} Landmark positions are refined by minimizing their reprojection error. %
(3) \textbf{Landmark Selection:} The depth check removes landmarks whose positions have shifted excessively during refinement. %
(4) \textbf{Localization:}
At query time, PnP-RANSAC estimates the pose from 2D--3D matches, with no rendering. %
}
\captionsetup{hypcap=true}
\label{fig:\currfilebase}%
\end{figure*}

In this section, we provide preliminary evidence supporting our findings on three main problems of existing methods: \textit{placement}, \textit{descriptors}, and \textit{coverage}. 
Specifically, we focus on landmark representation at the coarse localization stage, keeping the subsequent matching and pose estimation pipeline fixed across all experiments.
Following standard practice in visual localization, each query keypoint is matched to its most similar landmark based on cosine similarity, and the resulting 2D--3D correspondences are used by PnP-RANSAC to estimate the camera pose. We conduct the experiments on Cambridge Landmarks~\cite{kendall2015posenet}. 
We evaluate the three most recent and best-performing methods for 3DGS-based visual localization, namely STDLoc~\cite{stdloc2025}, ULF-Loc~\cite{ulfloc2026}, and SplitGS-Loc~\cite{lee2026disambiguating}.
Each method is evaluated using its original implementation and map representation.
We additionally include \ourmethod in the comparison to highlight its ability to overcome the limitations observed in existing methods, leaving its detailed description to \cref{sec:method}.

\noindent\textbf{Placement: \textit{imprecise correspondences}.}
A Gaussian represents a spatially extended 3D region, but existing methods use only its center as the landmark.
During matching, a query keypoint is therefore matched to the Gaussian center, not to the 3D point it observes, even though its corresponding 3D point may lie elsewhere within the region represented by the Gaussian (\cref{fig:problems}, panel~1, top).
This introduces a spatial offset in the resulting 2D--3D correspondence, which can negatively affect PnP-RANSAC. 
To measure this offset, we project each matched inlier landmark into the query image using the ground-truth camera pose and compute the pixel distance to the matched keypoint.
We plot the cumulative distribution of this offset over correct matches, \ie, those whose landmark lies in front of the camera and within 12 native pixels of the keypoint (\cref{fig:problems}, panel~1, bottom).
The curve shows that, for existing methods, only 11--17\% of correct matches lie within 2 pixels, highlighting the lower geometric accuracy of the correspondences. Gaussian centers thus lead to imprecise matches.

\noindent\textbf{Descriptors: \textit{reduced distinctiveness}.}
A landmark can be observed from multiple viewpoints, often exhibiting significantly different appearances.
Existing methods aggregate all observed features into a single descriptor, which can mix dissimilar appearance features and reduce descriptor distinctiveness.
Consequently, the aggregated descriptor may poorly represent the view-dependent appearance observed in a given query, leading to unreliable keypoint--landmark matches (\cref{fig:problems}, panel~2, top). 
To validate this problem, we examine how well each landmark descriptor represents the features observed across different views. For each landmark, we collect the image features used to construct its descriptor, and 
we compute two metrics: \emph{feature-to-descriptor cosine similarity}, defined as the mean cosine similarity between the collected features and the landmark descriptor, and \emph{multi-view feature variance}, measuring the variance of these features across views.
We take the median across landmarks in each scene and then average it over scenes (\cref{fig:problems}, panel~2, bottom).
Existing methods exhibit low cosine similarity and high variance, %
indicating poor multi-view consistency.
As a result, aggregating inconsistent features into a single representation loses view-specific distinctiveness, ultimately compromising matching reliability.

\noindent\textbf{Coverage: \textit{uncovered keypoints}.}
A query keypoint can only be correctly matched if a landmark exists at a sufficiently close 3D location.
However, existing methods select a fixed budget of Gaussian landmarks (\eg, 20K), typically relying on a scoring-based selection strategy that depends on Gaussian placement.
This leaves portions of the scene without sufficient coverage. Consequently, many 3D scene points that correspond to query keypoints cannot be matched correctly to any landmark, regardless of descriptor quality (\cref{fig:problems}, panel~3, top). 
To quantify the coverage limitation independently of feature matching, we use the ground-truth camera pose and measure, for each query keypoint, whether at least one 3D landmark projects within 4 or 12 pixels of its 2D position %
while satisfying a depth consistency constraint. We report the portion of uncovered keypoints (\cref{fig:problems}, panel~3, bottom). Existing methods leave 31--51\% of keypoints uncovered at 12 pixels and 61--81\% at 4 pixels, highlighting how Gaussian-based landmark selection under a fixed budget limits spatial coverage.

\section{Method} \label{sec:method}

\Cref{sec:preliminary} showed three problems of selecting landmarks from Gaussians: \textit{placement}, \textit{descriptors} and \textit{coverage}.
To address them, we propose \ourmethod, which builds its 3D landmarks directly from 2D keypoints of the posed training views instead of from the Gaussians.
Compared with SfM-based maps, \ourmethod requires neither pairwise image matching nor triangulation, as it lifts keypoints directly to 3D with depth from any estimation method. %
As shown in \cref{fig:method}, landmarks are built in three blocks.
First, landmark initialization builds a set of candidate landmarks $\pcd = \{(\point_i,\pointfeatureset_i)\}_i$ from the keypoints and depth of the training views (\cref{sec:method:init}).
Each landmark %
has a 3D position ${\point}_i \in \mathbb{R}^3$ and %
a descriptor ${\pointfeatureset}_i$. To address placement, $\point_i$ is lifted from a keypoint instead of taken from a Gaussian center.
To address descriptors, a keypoint is associated with an existing landmark only if its feature is similar to the landmark descriptor. 
Then, landmark refinement minimizes the reprojection error of 3D points with sufficient multi-view observations, yielding the refined landmarks $\revisedpcd$ (\cref{sec:method:refinement}).
Finally, landmark selection removes the landmarks that refinement moved too far relative to their depth, and keeps the others as the final landmarks $\landmarks \subseteq \revisedpcd$ (\cref{sec:method:selection}).
This geometry-based check removes unreliable landmarks without imposing a fixed budget, addressing coverage.
The query pose is then estimated from $\landmarks$ (\cref{sec:method:pose}).

\subsection{Landmark initialization} 
\label{sec:method:init}
We initialize the point cloud as $\pcd \leftarrow \emptyset$ and incrementally populate it by processing the training views one at a time.
In each view, we detect keypoints with SuperPoint~\cite{detone2018superpoint}.
In the first view, each keypoint $k$ initializes a new candidate landmark $i$ by lifting its position $\mathbf{x}_k$ to 3D and assigning its feature $\pointfeature_k$ as descriptor:
\begin{equation}
\label{eq:landmark_init}
\pcd \leftarrow \pcd \cup \{(\point_i,\pointfeatureset_i)\},
\quad
\point_i = \pi_t^{-1}(\mathbf{x}_k),
\quad
\pointfeatureset_i = \mathbf{f}_k,
\end{equation}
where $\pi_t^{-1}(\cdot)$ lifts a keypoint of view $t$ to 3D with its estimated depth.
For each subsequent view $t$, we first project the existing landmarks into the current image and establish candidate associations with the image keypoints based on two criteria: (i) spatial proximity and (ii) descriptor similarity. 
First, to skip occluded landmarks, we keep only those visible in the current view. A landmark is visible if it projects inside the image and its depth is within 5\% of the estimated depth at that pixel.
Then, a keypoint $k$ %
and a visible landmark $i$ are considered compatible if
\begin{equation}
\label{eq:association_check}
    \|\mathbf{x}_k - \pi_t(\point_i)\|_2 \le r
    \quad\text{and}\quad
    (\pointfeature_{k})^{\top}\pointfeatureset_i \ge \tau_{\mathrm{cos}},
\end{equation}
where $\pi_t(\cdot)$ projects a 3D point into view $t$, $r$ is a search radius and $\tau_{\mathrm{cos}}$ a cosine threshold.
Since multiple keypoints may be compatible with the same landmark and vice versa, we enforce a mutual best-match constraint to obtain one-to-one associations. Therefore, a keypoint is associated with a landmark only if each is the other's best match among all compatible candidates, preventing ambiguous associations.
Upon matching, landmark descriptor is updated as the normalized average of its current descriptor and the keypoint features.
We call the keypoints associated with a landmark across views its observations, %
at most one per view. We denote the observation of landmark $i$ in view $t$ by $\mathbf{x}_i^t$. %
Finally, each keypoint that is not associated starts a new landmark (\cref{eq:landmark_init}).
The descriptor test keeps keypoints with different appearances apart. A 3D location that looks different across views can thus hold several landmarks.

\subsection{Landmark refinement} \label{sec:method:refinement}
During landmark initialization, the 3D position of each landmark comes from lifting a single keypoint with the estimated depth of its view. However, noise and depth estimation errors introduce spatial offsets in 3D positions, potentially degrading localization performance. We therefore discard landmarks with fewer than three observations, and refine the positions of the remaining ones by minimizing their reprojection error across views:
\begin{equation}
\label{eq:ref}
    \point_i' = \argmin_{\point} \sum_t \rho\big(\|\pi_t(\point) - \mathbf{x}_i^t\|_2\big),
\end{equation}
where $t$ runs over the views that observe landmark $i$. As in COLMAP~\cite{schonberger2016sfm}, the Huber loss $\rho$ limits the influence of wrong observations. Starting from $\point_i$, we keep the Gauss--Newton result only if it lowers the cost, otherwise $\point_i' = \point_i$. The refined landmarks form $\revisedpcd = \{(\point_i',\pointfeatureset_i)\}_i$.

\subsection{Landmark selection} \label{sec:method:selection}
The refinement step can produce unreliable positions, particularly when the initial depth estimate or some observations are inaccurate. 
To reject landmarks whose positions change excessively during refinement, we introduce a depth-normalized displacement check. 
Since depth errors grow with distance, the check measures the displacement relative to the depth.
Let $z_i$ denote the median depth of landmark $\point_i$ across views.  %
We retain a landmark only if
\begin{equation}
\label{eq:depthcheck}
    \|\point_i' - \point_i\|_2 \le \delta \,z_i,
\end{equation}
where $\delta$ is a relative threshold. The kept landmarks form $\landmarks$.
This selection criterion relies solely on geometric consistency. We impose no fixed budget on the number of landmarks and do not rank them using a selection score, allowing the landmark density to adapt to the scene structure.

\subsection{Pose estimation with landmarks} \label{sec:method:pose}

At query time, we follow the coarse localization stage of \cref{sec:preliminary}.
Each keypoint of the query image is matched to the landmark in $\landmarks$ with the most similar descriptor. These 2D--3D correspondences are passed to
PnP-RANSAC~\cite{fischler1981ransac} %
to estimate the camera pose.
Optionally, the estimated pose can also initialize a fine localization stage (\cref{sec:exp}). %

\section{Experiments} \label{sec:exp}
We compare \ourmethod against state-of-the-art methods on two established benchmarks, followed by a more extensive evaluation against
the main 3DGS relocalization methods on a total of four datasets.
Qualitative results and an ablation study further complement the evaluation.

\begin{table}[!tp]
    \centering
    \footnotesize
    \setlength{\tabcolsep}{3.5pt}
    \renewcommand{\arraystretch}{0.85}
    \resizebox{\columnwidth}{!}{%
    \begin{tabular}{@{}llcc@{}}
        \toprule
        & Method & 7-Scenes & Cambridge \\
        \midrule
        \rowcolor[RGB]{236,236,243}[0pt][\tabcolsep]\multicolumn{4}{@{}l}{\textit{Coarse stage only}} \\
        \midrule
        \multirow{2}{*}{APR}
        & Marepo~\cite{chen2024marepo}                   & 2.9/1.04 & -- \\
        & RAP$_{\text{coarse}}$~\cite{li2025rap}                        & 5/2.18 & 56/1.28$^\dagger$ \\
        \midrule
        \multirow{3}{*}{SCR}
        & DSAC*~\cite{brachmann2022dsacstar}             & 1.07/0.34 & 18.6/0.36 \\
        & ACE~\cite{brachmann2023ace}                    & 1.10/0.34 & 25/0.4 \\
        & GLACE~\cite{wang2024glace}                     & 1.2/0.36 & 14/0.3 \\
        \midrule
        \multirow{6}{*}{\shortstack{Scene-\\agnostic}}
        & SACReg~\cite{revaud2024sacreg}                & -- & 9.6/0.20 \\
        & DUSt3R~\cite{wang2024dust3r}                  & 1.90/0.63 & 15.8/0.24 \\ %
        & Reloc3r~\cite{dong2025reloc3r}                & 2.38/0.57 & 55/0.56 \\ %
        & FastForward~\cite{barroso2026scene}           & -- & 27/0.4 \\
        & Reloc-VGGT~\cite{deng2025relocvggt}           & -- & 37/0.38 \\
        & VGP-Nav~\cite{pan2026vgpnav}                 & -- & 31/0.38$^\dagger$ \\
        \midrule
        \multirow{6}{*}{NeRF/GS}
        & GSplatLoc$_{\text{coarse}}$~\cite{sidorov2025gsplatloc} & 4.7/0.94 & 29/0.62$^\dagger$ \\
        & STDLoc$_{\text{coarse}}$~\cite{stdloc2025}     & 1.3/0.32 (\repro{1.10/0.33}) & 13.8/0.21 (\repro{10.72/0.18}) \\ %
        & ULF-Loc$_{\text{coarse}}$~\cite{ulfloc2026}    & \repro{1.00/0.33} & \repro{12.88/0.21} \\
        & GS-RelocNet$_{\text{coarse}}$~\cite{wang2025gsrelocnet} & 0.75/0.26 & 9/0.20$^\dagger$ \\
        & SplatHLoc$_{\text{coarse}}$~\cite{splathloc2026} & 2.36/0.64 & 17/0.25 \\
        & SplitGS-Loc~\cite{lee2026disambiguating}       & 1.0/0.26 (\repro{0.90/0.28}) & \underline{8.7}/\underline{0.15} \\ %
        \midrule
        \multirow{6}{*}{FM}
        & AS (SIFT)~\cite{sattler2017efficient}     & \underline{0.73}/\underline{0.24} & 14/0.23 \\ %
        & HLoc (SP+SG)~\cite{sarlin2019hloc,sarlin2020superglue} & 1.27/0.27 & 11.0/0.21 \\ %
        & DeViLoc~\cite{giang2024deviloc}                & 0.77/0.25 & 10.8/0.20 \\ %
        & MASt3R~\cite{leroy2024mast3r}                  & 1.35/0.46 & -- \\ %
        & MASt3R+Kapture~\cite{leroy2024mast3r}          & -- & 9/0.2 \\ %
        & \textbf{\ourmethod}                                  & \textbf{0.59}/\textbf{0.19} & \textbf{6.19}/\textbf{0.11} \\
        \midrule
        \rowcolor[RGB]{232,242,234}[0pt][\tabcolsep]\multicolumn{4}{@{}l}{\textit{Coarse + fine stages}} \\
        \midrule
        \multirow{14}{*}{NeRF/GS}
        & GSplatLoc$_{\text{fine}}$~\cite{sidorov2025gsplatloc}          & 1.40/0.37 & 16/0.48$^\dagger$ \\
        & FaVoR~\cite{polizzi2025favor}                 & 1.4/0.4 & 15/0.3 \\ %
        & GSFFs-PR Feature~\cite{pietrantoni2025gsffs}   & 4.2/0.34 & 12/0.28$^\dagger$ \\
        & ACE+GS-CPR~\cite{liu2025gscpr}                 & 0.79/0.25 & 15/0.33$^\dagger$ \\
        & LoGS~\cite{cheng2025logs}                      & 0.71/0.22 & 10/0.20 \\
        & RAP$_{\text{fine}}$~\cite{li2025rap} & 0.61/0.20 & 14/0.25 \\
        & GSVisLoc~\cite{khatib2025gsvisloc}            & 1.3/0.33 & 17/0.36$^\dagger$ \\
        & GS-RelocNet$_{\text{fine}}$~\cite{wang2025gsrelocnet}         & 0.71/0.23 & \underline{7}/0.16$^\dagger$ \\
        & STDLoc$_{\text{fine}}$~\cite{stdloc2025}                       & 0.76/0.24 & 10.1/0.14 (\repro{8.64/0.13}) \\
        & ULF-Loc$_{\text{fine}}$~\cite{ulfloc2026}                      & 0.70/0.20 & 8.3/0.13 \\
        & SplatHLoc$_{\text{fine}}$~\cite{splathloc2026}                 & 0.55/0.17 (\repro{\underline{0.46}/\textbf{0.15}}) & 9/0.13 \\
        & \textbf{\ourmethod} + ULF-Loc fine                   & 0.52/\underline{0.17} & 7.65/0.12 \\ %
        & \textbf{\ourmethod} + STDLoc fine                    & 0.77/0.23 & \textbf{6.67}/\textbf{0.10} \\
        & \textbf{\ourmethod} + SplatHLoc fine                 & \textbf{0.43}/\textbf{0.15} & 7.47/\underline{0.11} \\
        \bottomrule
    \end{tabular}}
    \caption{\textbf{Average median error} (cm/$^\circ$) on 7-Scenes and Cambridge Landmarks. %
    The fine stages of the last three rows are initialized from the coarse pose of \ourmethod. 
    \textbf{Best} and \underline{second best} are highlighted. $^\dagger$: four scenes, without Court. Parentheses indicate better reproduced results than published ones. %
    }
    \label{tab:main_avg}
\end{table}

\begin{table}[t]
    \centering
    \footnotesize
    \setlength{\tabcolsep}{3pt}
    \renewcommand{\arraystretch}{0.9}
    \resizebox{\columnwidth}{!}{%
    \begin{tabular}{l cc ccc}
        \toprule
        \multirow{2}{*}{Method} & Median & Mean & \multicolumn{3}{c}{Recall (\%)} \\
        \cmidrule(l){4-6}
        & (cm/$^\circ$) & (cm/$^\circ$) & \multicolumn{3}{c}{thresholds per dataset} \\
        \midrule
        \textit{7-Scenes} & & & 5\,cm, 5$^\circ$ & 2\,cm, 2$^\circ$ & 1\,cm, 1$^\circ$ \\
        STDLoc$_{\text{coarse}}$ & 1.3/0.32 (\repro{1.10/0.33}) & \repro{1.53/0.46} & \repro{97.7} & \repro{83.2} & \repro{49.9} \\
        SplatHLoc$_{\text{coarse}}$ & 2.36/0.64 & \repro{5.28/1.49} & \repro{75.2} & \repro{45.2} & \repro{21.7} \\
        ULF-Loc$_{\text{coarse}}$ & \repro{1.00/0.33} & \repro{1.58/0.51} & \repro{98.0} & \repro{87.6} & \repro{56.5} \\
        SplitGS-Loc & 1.0/0.26 (\repro{0.90/0.28}) & \repro{1.11/0.36} & \repro{99.1} & \repro{89.8} & \repro{58.9} \\
        \cmidrule(l){1-6}
        STDLoc$_{\text{fine}}$ & 0.76/0.24 & \repro{\underline{1.10}/\underline{0.33}} & 99.1 (\repro{\underline{99.4}}) & 90.9 (\repro{92.2}) & 72.8 \\
        SplatHLoc$_{\text{fine}}$ & 0.55/0.17 (\repro{\textbf{0.46}/\textbf{0.15}}) & \repro{1.99/0.70} & \repro{97.8} & \textbf{93.8} & \repro{\textbf{83.7}} \\
        ULF-Loc$_{\text{fine}}$ & 0.70/0.20 & \repro{1.25/0.46} & \textbf{99.5} & \underline{93.2} & 75.0 \\
        \cmidrule(l){1-6}
        \rowcolor{keylocrow}\textbf{\ourmethod} & \underline{0.59}/\underline{0.19} & \textbf{0.80}/\textbf{0.26} & 99.3 & 92.0 & \underline{78.1} \\
        \midrule
        \textit{Cambridge} & & & 50\,cm, 5$^\circ$ & 15\,cm, 5$^\circ$ & 10\,cm, 5$^\circ$ \\
        STDLoc$_{\text{coarse}}$ & 13.8/0.21 (\repro{10.72/0.18}) & \repro{27.4/0.33} & \repro{92.6} & \repro{67.8} & \repro{52.6} \\
        SplatHLoc$_{\text{coarse}}$ & 17/0.25 & \repro{58.2/0.75} & \repro{81.2} & \repro{51.0} & \repro{39.9} \\
        ULF-Loc$_{\text{coarse}}$ & \repro{12.88/0.21} & \repro{192.4/2.91} & 89.4 & 63.1 & \repro{44.0} \\
        SplitGS-Loc & 8.7/0.15 & \repro{\underline{19.7}/\underline{0.26}} & \repro{94.3} & \repro{71.6} & \repro{58.0} \\
        \cmidrule(l){1-6}
        STDLoc$_{\text{fine}}$ & 10.1/0.14 (\repro{8.64/\underline{0.13}}) & \repro{27.8/0.64} & \underline{95.4} & 70.8 (\repro{\underline{73.0}}) & 59.9 (\repro{60.0}) \\
        SplatHLoc$_{\text{fine}}$ & 9/\underline{0.13} & \repro{42.6/0.52} & \repro{90.2} & \repro{67.3} & \repro{57.3} \\
        ULF-Loc$_{\text{fine}}$ & \underline{8.3}/\underline{0.13} & \repro{187.0/2.73} & 93.7 & 72.0 & \underline{62.2} \\
        \cmidrule(l){1-6}
        \rowcolor{keylocrow}\textbf{\ourmethod} & \textbf{6.19}/\textbf{0.11} & \textbf{12.3}/\textbf{0.19} & \textbf{96.2} & \textbf{81.4} & \textbf{72.2} \\
        \midrule
        \textit{12-Scenes} & & & 5\,cm, 5$^\circ$ & 2\,cm, 2$^\circ$ & 1\,cm, 1$^\circ$ \\
        STDLoc$_{\text{coarse}}$ & \repro{0.53/0.23} & \repro{3.46/0.80} & \repro{99.0} & \repro{96.0} & \repro{83.4} \\
        SplatHLoc$_{\text{coarse}}$ & 1.34/0.37 & \repro{2.23/0.68} & \repro{89.2} & 71.3 & \repro{46.1} \\
        ULF-Loc$_{\text{coarse}}$ & \repro{0.38/0.17} & \repro{2.80/0.78} & \repro{99.1} & \repro{98.5} & \repro{91.6} \\
        SplitGS-Loc & \repro{0.38/0.16} & \repro{1.82/0.39} & \repro{\underline{99.6}} & \repro{\underline{98.8}} & \repro{92.7} \\
        \cmidrule(l){1-6}
        STDLoc$_{\text{fine}}$ & 0.4/0.18 (\repro{0.32/\underline{0.14}}) & \repro{6.41/1.81} & 98.4 & 97.2 (\repro{97.5}) & 90.1 (\repro{92.5}) \\
        SplatHLoc$_{\text{fine}}$ & \underline{0.3}/\underline{0.14} & \repro{\underline{0.64}/\underline{0.26}} & \repro{98.0} & 97.3 & \repro{91.0} \\
        ULF-Loc$_{\text{fine}}$ & \underline{0.3}/0.15 & \repro{3.03/1.34} & 99.2 & \underline{98.8} & \underline{94.1} \\
        \cmidrule(l){1-6}
        \rowcolor{keylocrow}\textbf{\ourmethod} & \textbf{0.21}/\textbf{0.09} & \textbf{0.27}/\textbf{0.12} & \textbf{100.0} & \textbf{99.7} & \textbf{97.6} \\
        \midrule
        \textit{Indoor6} & & & 10\,cm, 10$^\circ$ & 5\,cm, 5$^\circ$ & 2\,cm, 2$^\circ$ \\
        STDLoc$_{\text{coarse}}$ & \repro{4.67/0.86} & \repro{267.2/25.63} & \repro{67.6} & \repro{56.0} & \repro{27.5} \\
        SplatHLoc$_{\text{coarse}}$ & \repro{13.64/1.85} & \repro{\underline{39.3}/7.64} & \repro{44.3} & \repro{26.0} & \repro{8.4} \\
        ULF-Loc$_{\text{coarse}}$ & \repro{6.17/0.97} & \repro{250.8/28.25} & \repro{61.9} & \repro{52.6} & \repro{28.1} \\
        SplitGS-Loc & \repro{\underline{2.73}/\underline{0.47}} & \repro{147.2/13.36} & \repro{\underline{79.3}} & \repro{\underline{71.2}} & \repro{40.4} \\
        \cmidrule(l){1-6}
        STDLoc$_{\text{fine}}$ & \repro{4.77/0.93} & \repro{285.5/33.84} & \repro{67.3} & \repro{61.7} & \repro{37.6} \\
        SplatHLoc$_{\text{fine}}$ & \repro{4.63/0.80} & \repro{\textbf{31.1}/\underline{6.65}} & \repro{67.7} & \repro{57.5} & \repro{\underline{42.9}} \\
        ULF-Loc$_{\text{fine}}$ & \repro{5.10/2.17} & \repro{260.9/32.88} & \repro{61.7} & \repro{56.5} & \repro{35.8} \\
        \cmidrule(l){1-6}
        \rowcolor{keylocrow}\textbf{\ourmethod} & \textbf{1.35}/\textbf{0.26} & 53.1/\textbf{6.42} & \textbf{87.9} & \textbf{81.9} & \textbf{65.5} \\
        \bottomrule
    \end{tabular}}
    \caption{\textbf{Localization on four datasets.} Rows per dataset: %
    3DGS baselines, before and after refinement, followed by \ourmethod.
    Median and Mean: translation/rotation error. Parentheses indicate better results from our runs than the published ones. \textbf{Best} and \underline{second best} per column within a dataset are highlighted. %
    }
    \label{tab:stagea}
\end{table}

\noindent\textbf{Datasets.}
We consider four publicly available benchmarks to assess the performance of \ourmethod.
\textit{7-Scenes}~\cite{shotton2013scoreforests}, \textit{12-Scenes}~\cite{valentin2016twelvescenes}, \textit{Indoor6}~\cite{do2022sld} contain indoor scenes, while \textit{Cambridge Landmarks}~\cite{kendall2015posenet} includes outdoor scenes.
For Cambridge, we follow the preprocessing steps of STDLoc. %
For \textit{7-Scenes} and \textit{12-Scenes}, methods are evaluated against the same ground truth~\cite{brachmann2021limits}. 
More details are in \suppmat

\begin{table}[t]
    \centering
    \footnotesize
    \setlength{\tabcolsep}{3pt}
    \resizebox{0.89\columnwidth}{!}{%
    \begin{tabular}{l ccc ccc}
    \toprule
        & \multicolumn{3}{c}{7-Scenes} & \multicolumn{3}{c}{Cambridge} \\
        \cmidrule(lr){2-4}\cmidrule(l){5-7}
        Method & Inliers & Coarse & Fine & Inliers & Coarse & Fine \\
        \midrule
        STDLoc~\cite{stdloc2025} & 600 & 178 & 600 & 374 & 231 & 192 \\
        SplatHLoc~\cite{splathloc2026} & 1,094 & 227 & 263 & 600 & 125 & 129 \\
        ULF-Loc~\cite{ulfloc2026} & 820 & 107 & 188 & 231 & 480 & 1,041 \\
        SplitGS-Loc~\cite{lee2026disambiguating} & 1,019 & 67 & -- & 490 & 145 & -- \\
        \midrule
        \rowcolor{keylocrow}\textbf{\ourmethod} & \textbf{1,323} & \textbf{64} & -- & \textbf{743} & \textbf{90} & -- \\
        \bottomrule
    \end{tabular}}
    \caption{\textbf{Runtime per query} (ms) on a single A100 GPU: mean per query, averaged over scenes. Fine: time added by the fine stage at its default iterations. \textbf{Bold}: fastest coarse stage and most inliers.
    }
    \label{tab:runtime}
\end{table}

\noindent\textbf{Metrics.}
We report both median and mean translation and rotation errors, in centimeters and degrees, respectively.
The median is the most commonly reported metric in the relocalization literature, and provides a robust measure of localization accuracy. However, as it is not sensitive to the magnitude of large errors and may therefore not reveal severe localization failures, we also report the mean error. 
Additionally, recall measures the percentage of queries for which both translation and rotation errors fall below the corresponding thresholds.
All metrics are computed per scene and then averaged across the scenes of each dataset.
We report published results when available.
For methods whose results are not provided in the original papers, we run the official implementations. When reproduced results outperform the published ones, we indicate them in parentheses.

\noindent\textbf{Compared methods.}
We compare \ourmethod against five representative categories of visual localization approaches: feature matching (FM), absolute pose regression (APR), scene coordinate regression (SCR), scene-agnostic, and NeRF/3DGS methods.
Methods are grouped according to the localization stages performed at query time
(\cref{sec:intro}).
We also report the coarse stage alone for 3DGS methods that include a refinement stage.
While \ourmethod is not dependent on depth sources, for a fair comparison, we use depth rendered from the same 3DGS map as ULF-Loc and SplitGS-Loc. %
Therefore, differences among these methods can be attributed to their landmark representations and descriptors, rather than to the underlying map. %

\noindent\textbf{Implementation details.}
Keypoint detection and PnP-RANSAC follow ULF-Loc~\cite{ulfloc2026}.
Landmark construction uses a search radius $r=6$ pixels, a cosine gate $\tau_{\mathrm{cos}}=0.5$, and a displacement threshold $\delta=2\%$ on all datasets.
Sensitivity analysis (in \suppmat{}) shows that independently varying each parameter has limited impact on performance.  %
More implementation details are provided in the \suppmat

\subsection{Quantitative results}

\noindent\textbf{Comparison with the state of the art.}
\Cref{tab:main_avg} reports the average median error on 7-Scenes and Cambridge Landmarks.
Among all coarse stages (\cref{tab:main_avg}, top), \ourmethod achieves the lowest error on both datasets.
It reduces the median translation error of the next-best coarse stage by 19\% on 7-Scenes and by 29\% on Cambridge. %
On Cambridge, its median translation error is also lower than that of all coarse-to-fine pipelines.
On 7-Scenes, only the full SplatHLoc pipeline achieves a slightly lower error than \ourmethod, %
at the cost of an additional refinement step. %
Finally, the comparison with AS and HLoc highlights the benefits of depth-lifted, appearance-gated landmarks over SfM-triangulated landmarks %
in establishing more reliable 2D--3D correspondences.
Per-scene results are in \suppmat %

\noindent\textbf{Fine stage from \ourmethod.}
We evaluate the fine stages of ULF-Loc, STDLoc, and SplatHLoc initialized with the pose estimated by \ourmethod, using their original maps and default number of iterations~(\cref{tab:main_avg}, bottom).
On 7-Scenes, the fine stages of SplatHLoc and ULF-Loc reduce the error of \ourmethod, outperforming their respective full pipelines. %
Combined with the fine stage of SplatHLoc, \ourmethod achieves the lowest error among all methods on 7-Scenes.
On Cambridge, the refinement stages raise the median translation error of \ourmethod, although each still achieves lower errors than its respective full pipeline.
This increase comes from King's College: on the other four scenes, all three fine stages reduce the error (see \suppmat{}).
These results show that a fine stage can benefit from a better coarse pose, but does not necessarily improve an already accurate initialization.

\begin{figure}[t]
\centering
\includegraphics[width=\linewidth]{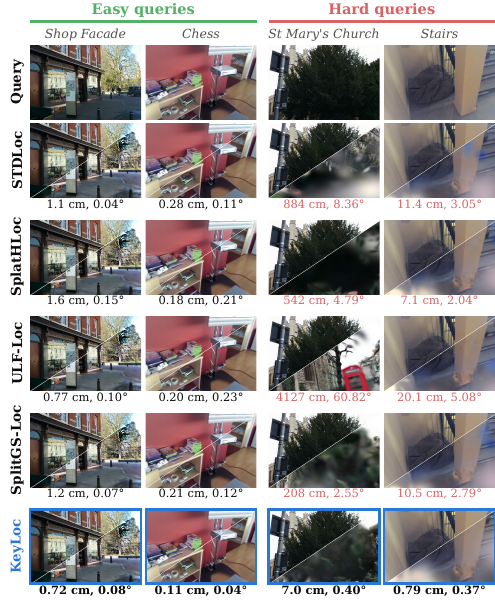}
\vspace{-20pt}
\caption{\textbf{Map rendered at the coarse pose.}
Upper left: query. Lower right: the corresponding map rendered at the estimated pose. Below: translation and rotation error. 
Errors exceeding the thresholds (1\,cm, 1$^\circ$ for 7-Scenes and 10\,cm, 5$^\circ$ for Cambridge) are shown in red, while the lowest translation error is in \textbf{bold}.}
\label{fig:renders}
\end{figure}

\noindent\textbf{Comparison with 3DGS methods.}
\Cref{tab:stagea} compares \ourmethod with 3DGS methods on four datasets. 
Among the coarse stages, \ourmethod consistently achieves the lowest median translation error and the highest recall across all datasets. %
Against the strongest coarse baseline, SplitGS-Loc, it lowers the median translation error by 29\% to 51\%, and also achieves lower mean errors. %
The advantage is largely preserved when considering fine-stage results: \ourmethod outperforms all baselines on Cambridge and 12-Scenes, and on Indoor6 in every metric except mean translation error, where SplatHLoc performs better both before and after refinement. On 7-Scenes, it achieves the lowest mean error, while the refined baselines lead the median and the recalls. %

\begin{figure}[t]
\centering
\includegraphics[width=\columnwidth]{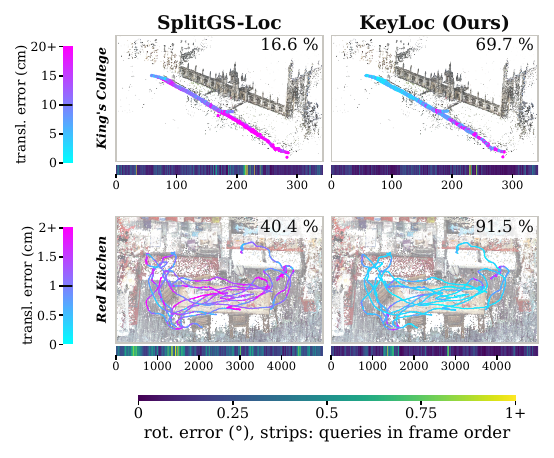}
\vspace{-25pt}
\caption{\textbf{Coarse poses of SplitGS-Loc and \ourmethod.} Cameras colored by translation error; top right: recall; strip: rotation error.}
\label{fig:traj}
\end{figure}

\noindent\textbf{Runtime.}
\ourmethod achieves the fastest coarse-stage runtime on both datasets (\cref{tab:runtime}; protocol in the \suppmat). 
This efficiency is partly due to PnP-RANSAC, which benefits from the larger number of inliers produced by \ourmethod and consequently requires fewer iterations.
The fine stages of competing methods add computational overhead, yet still yield higher errors than \ourmethod in most cases (\cref{tab:stagea}).  

\subsection{Qualitative results}

\Cref{fig:renders} provides a qualitative comparison of the maps rendered at the coarse pose estimated by each method. 
On the challenging queries, competing methods exhibit a significant misalignment between the rendering and the query, whereas \ourmethod produces better-aligned renderings, consistent with its lower localization errors.
\Cref{fig:traj} further compares the coarse trajectories estimated by \ourmethod and SplitGS-Loc on King's College and Red Kitchen, providing visual evidence of the higher recall of \ourmethod in \cref{tab:stagea}. %

\begin{table}[t]
    \centering
    \footnotesize
    \setlength{\tabcolsep}{2.5pt}
    \resizebox{\columnwidth}{!}{%
    \begin{tabular}{l rccc rccc}
        \toprule
        & \multicolumn{4}{c}{7-Scenes} & \multicolumn{4}{c}{Cambridge} \\
        \cmidrule(lr){2-5}\cmidrule(lr){6-9}
        & Land. & Med. & Mean & Rec. & Land. & Med. & Mean & Rec. \\
        \midrule
        \rowcolor{gray!15}
        \multicolumn{9}{l}{Placement} \\
        w/o landmark refinement & 178K & 0.65 & 0.86 & 74.5 & 109K & 6.66 & 13.39 & 70.7 \\
        w/ Gaussian landmarks & 178K & 0.68 & 0.88 & 73.6 & 109K & 7.10 & 13.99 & 68.2 \\
        w/o depth check & 539K & 0.70 & 1.06 & 72.4 & 124K & 6.20 & 12.65 & 72.1 \\
        \rowcolor{gray!15}
        \multicolumn{9}{l}{Descriptors} \\
        w/o cosine gate & 193K & 0.59 & 0.81 & 77.6 & 147K & 6.80 & 13.49 & 70.5 \\
        w/o mutual best-match & 165K & 0.74 & 1.12 & 70.5 & 159K & 6.90 & 13.02 & 69.6 \\
        \rowcolor{gray!15}
        \multicolumn{9}{l}{Coverage} \\
        w/ 20K, random & 20K & 0.69 & 0.90 & 73.1 & 20K & 7.90 & 36.18 & 63.3 \\
        w/ 20K, most observed & 20K & 0.64 & 0.87 & 73.9 & 20K & 6.69 & 23.62 & 67.9 \\
        \rowcolor{keylocrow}\textbf{\ourmethod} & 178K & 0.59 & 0.80 & 78.1 & 109K & 6.19 & 12.33 & 72.2 \\
        \bottomrule
    \end{tabular}}
    \caption{\textbf{Ablation of \ourmethod.} Land.: landmarks per scene. Med. and Mean: median and mean translation error (cm). Rec: recall (\%) at 1\,cm, 1$^\circ$ on 7-Scenes and 10\,cm, 5$^\circ$ on Cambridge. %
    }
    \label{tab:ablation}
\end{table}

\subsection{Ablation study}

\noindent\textbf{Architecture.}
\Cref{tab:ablation} ablates each component of the landmark construction in \ourmethod (details in \suppmat).

\noindent\emph{Placement.}
Excluding landmark refinement (\cref{eq:ref})
raises the error, %
while replacing current landmarks with their nearest Gaussian centers further degrades performance, supporting %
keypoint-based landmark positioning over Gaussian-based placement.
Removing the depth check (\cref{eq:depthcheck}) triples the number of landmarks on 7-Scenes and reduces accuracy, while having a negligible impact on Cambridge. %

\noindent\emph{Descriptors.} 
Without the cosine gate, a keypoint can join a landmark whose descriptor looks different.
This leaves 7-Scenes almost unchanged but raises the error on Cambridge.
Removing the mutual best-match constraint raises the error on both datasets, and on 7-Scenes it gives the highest median error and the lowest recall of all rows.

\noindent\emph{Coverage.} 
Imposing a fixed 20K budget as in ULF-Loc degrades all metrics, 
even when retaining the most frequently observed landmarks. Random sampling further increases median and mean errors. %
More landmarks 
in \ourmethod %
do not prevent it from achieving the lowest runtime
(\cref{tab:runtime}), but require more memory: compressing descriptors with PCA to 72 dimensions and 8-bit quantization reduces it from 176 to 14 MB on 7-Scenes and from 108 to 9 MB on Cambridge, without affecting performance (see \suppmat{}).

\begin{table}[t]
    \centering
    \footnotesize
    \setlength{\tabcolsep}{3pt}
    \resizebox{\columnwidth}{!}{%
    \begin{tabular}{@{}l ccc ccc@{}}
        \toprule
        & \multicolumn{3}{c}{7-Scenes} & \multicolumn{3}{c}{Cambridge} \\
        \cmidrule(lr){2-4}\cmidrule(lr){5-7}
        Depth source & Median & Recall & Time & Median & Recall & Time \\
        \midrule
        3DGS & \textbf{0.59} & 78.1 & 14\,min & 6.19 & 72.2 & 10\,min \\
        MVSAnywhere~\cite{izquierdo2025mvsanywhere} & 0.61 & 77.2 & 22\,min & 6.51 & 69.3 & 9\,min \\
        Depth Anything 3~\cite{lin2025depthanything3} & 0.70 & 75.1 & 19\,min & 7.54 & 65.4 & 11\,min \\
        MapAnything~\cite{keetha2026mapanything} & 0.79 & 70.3 & 60\,min & 6.53 & 69.3 & 38\,min \\
        COLMAP PatchMatch~\cite{schoenberger2016mvs} & 0.60 & \textbf{80.8} & 13.2\,h & \textbf{5.90} & \textbf{72.4} & 3.2\,h \\
        \bottomrule
    \end{tabular}}
    \caption{\textbf{\ourmethod with other depth sources.} Median: translation error (cm). Recall (\%) at 1\,cm, 1$^\circ$ on 7-Scenes and 10\,cm, 5$^\circ$ on Cambridge. Time: per-scene mean time to build the landmark map from training images.
    \textbf{Bold}: best metric per dataset.
    }
    \label{tab:gsfreesmall}
\end{table}

\noindent\textbf{Other depth sources.}
In \cref{tab:gsfreesmall}, we replace the rendered 3DGS depth with two multi-view stereo methods and two feed-forward models.
Every source outperforms the coarse stage of the other 3DGS methods in \cref{tab:stagea} on median error and recall.
Moreover, 3DGS builds in minutes and ranks first or second on every metric, while COLMAP PatchMatch is slightly more accurate but takes hours to build.

\section{Conclusion} \label{sec:conclusion}
We investigated the limitations of 3DGS as a source of landmarks for visual relocalization. Our analysis identified three main problems: inaccurate landmark positioning, unreliable descriptors, and limited coverage. Motivated by the principles of classical structure-based localization, we introduced \ourmethod, a keypoint-based approach that jointly addresses these issues within a coarse-only framework.
Experiments demonstrated its effectiveness across four datasets, with performance competitive with or better than full coarse-to-fine pipelines, while achieving the fastest runtime.
These results highlight landmark construction as a key factor in visual relocalization and suggest that the current trend of using Gaussians as landmarks should be reconsidered in favor of more classical keypoint-based representations.
However, 3DGS remains a valuable solution for novel-view rendering, which provides a natural basis for pose refinement. Our results reveal that existing refinement strategies are not consistently capable of improving upon already accurate coarse estimates. Developing more effective refinement strategies is therefore an important direction for future work.

\section*{Acknowledgments}
We acknowledge the CINECA award under the ISCRA initiative for the availability of high-performance computing resources and support.

\section*{LLM Usage Statement}
We used Claude (Anthropic) for reviewer-style feedback on the manuscript and assistance with editing and refining content created by the authors. AI assistance covered writing, experiments, dataset preparation and annotation, while the authors led all research ideation, methodological design, and core implementation.
The authors thoroughly reviewed and verified all outputs, and take full responsibility for all submitted content.

{
    \small
    \bibliographystyle{ieeenat_fullname}
    \bibliography{main}
}

\clearpage
\appendix
\setcounter{table}{0}
\setcounter{figure}{0}
\renewcommand{\theHtable}{S\arabic{table}}
\renewcommand{\theHfigure}{S\arabic{figure}}

\maketitlesupplementary
\renewcommand{\thesection}{\Alph{section}}
\renewcommand{\thetable}{S\arabic{table}}
\renewcommand{\thefigure}{S\arabic{figure}}
\makeatletter\setlength{\@fptop}{0pt}\setlength{\@dblfptop}{0pt}\makeatother

\noindent 
This supplementary material provides additional technical details and extended evaluations to complement the main manuscript. It is organized as follows:

\noindent \textbf{\Cref{sec:suppl:datasets}: Datasets.} 
Describes the datasets, ground-truth annotations, and recall thresholds.

\noindent \textbf{\Cref{sec:suppl:impl}: Implementation Details.} 
Details the 3DGS maps, landmark construction, and pose estimation procedures, and evaluates the sensitivity of \ourmethod to its parameters.

\noindent \textbf{\Cref{sec:suppl:baseline}: Baselines.} 
Specifies the source of each baseline result and describes the execution of their fine localization stages.

\noindent \textbf{\Cref{sec:suppl:perscene}: Per-scene results.} 
Reports results for all methods on each individual scene.

\noindent \textbf{\Cref{sec:suppl:runtime}: Runtime protocol.} 
Describes the evaluation protocol used to obtain the runtime results in \cref{tab:runtime}.

\noindent \textbf{\Cref{sec:suppl:ablation}: Ablation details.} 
Defines the variants considered in the ablation study reported in \cref{tab:ablation}.
\Cref{sec:suppl:abl:compression} investigates the impact of landmark descriptor compression, while \cref{sec:suppl:abl:depth} extends the results in \cref{tab:gsfreesmall} by reporting the full evaluation of \ourmethod with alternative depth sources and a reduced number of forward passes through the feed-forward models.

\section{Datasets}
\label{sec:suppl:datasets}
On 7-Scenes and 12-Scenes, all results, whether reported in prior work or obtained by us, use the same SfM pseudo ground-truth poses~\cite{brachmann2021limits} for both training and test images.
We use all twelve rooms of 12-Scenes.
On Indoor6, we consider scenes 1, 2a, 3, 4a, 5 and 6, following the train/test split and using the COLMAP poses released by Do et al.~\cite{do2022sld}. This results in 2,276 test images in total.
On Cambridge, all methods use the original ground-truth poses~\cite{kendall2015posenet}.
We evaluate the recall at three thresholds for each dataset: 5\,cm/5$^\circ$, 2\,cm/2$^\circ$ and 1\,cm/1$^\circ$ for 7-Scenes and 12-Scenes, 10\,cm/10$^\circ$, 5\,cm/5$^\circ$ and 2\,cm/2$^\circ$ for Indoor6, and 50\,cm/5$^\circ$, 15\,cm/5$^\circ$ and 10\,cm/5$^\circ$ for Cambridge.

\section{Implementation details}
\label{sec:suppl:impl}
\noindent\textbf{Maps.}
All 3DGS maps are trained exclusively on the training images, for 30K iterations at 640 pixels along the longest edge, using spherical harmonics of degree 3.
\ourmethod, ULF-Loc and SplitGS-Loc use the same 3DGS map of each scene, trained with the recipe of ULF-Loc.
STDLoc and SplatHLoc also train feature fields, as their methods require.
As in the original methods, Gaussians are initialized from the SfM point cloud of each scene.
For Cambridge, we follow the preprocessing protocol proposed by STDLoc and also used by SplatHLoc, ULF-Loc, and SplitGS-Loc. This consists of applying CLAHE to the images and using moving-object and sky masks on the training images.
As in the released code of STDLoc and ULF-Loc, query images use CLAHE without masks.

\noindent\textbf{Landmarks.}
Following prior work~\cite{stdloc2025,ulfloc2026}, we detect keypoints from all the training views with SuperPoint~\cite{detone2018superpoint} at native image resolution. We keep up to 2048 keypoints per image, for both training and query images. 
When depth information to lift a keypoint is given by 3DGS, %
the median depth rendered from the 3DGS map at the image resolution is considered. 
Landmark construction uses a search radius $r=6$ pixels, a cosine gate $\tau_{\mathrm{cos}}=0.5$, and a depth check with displacement threshold $\delta=2\%$. Refinement uses a Huber loss at 2 pixels and at most 15 Gauss--Newton iterations with step halving.
On Cambridge, masked pixels of the training images are set to zero before keypoint detection, and keypoints falling within masked regions are excluded from both landmark initialization and subsequent association.
After the 3DGS training, landmark construction takes an average of 3.8\,min per scene on 7-Scenes (67 to 448\,s) and 1.7\,min on Cambridge (45 to 126\,s). 

\noindent\textbf{Pose estimation.}
At query time, matching is performed through cosine-similarity top-1 search between query keypoints and landmarks.
PnP-RANSAC uses PoseLib\footnote{\url{https://github.com/PoseLib/PoseLib}} with a 12-pixel threshold, 1,000 to 100,000 iterations and a success probability of 0.99999, followed by PoseLib's default refinement on the inliers.
All these settings follow those used in the coarse localization stage of the official implementations of STDLoc, ULF-Loc and SplitGS-Loc.

\subsection{Sensitivity analysis}
\label{sec:suppl:abl:params}
\Cref{tab:sensitivity} changes one parameter of \ourmethod at a time: the search radius $r$, the cosine gate $\tau_{\mathrm{cos}}$, the depth check $\delta$ and the minimum number of observations.
On 7-Scenes, every value gives a median error between 0.58 and 0.64\,cm.
On Cambridge, the median error stays between 5.98 and 6.76\,cm.
Stricter values than ours help a little on Cambridge.
A radius of 4 pixels, a cosine gate of 0.7 or at least 8 observations lower the median error from 6.19 to about 6.0\,cm.
Looser values hurt: a radius of 12 pixels gives 6.76\,cm, and a cosine gate of 0.3 or lower gives 6.61\,cm.
A depth check of 2\% gives the lowest mean error on both datasets.
A tighter check removes many landmarks, 38K instead of 178K at 0.5\% on 7-Scenes, and raises the error.
\ourmethod is thus robust to its parameters.
The paper uses the same values on all datasets, rather than tuning them individually. Although the latter could yield further improvements, \ourmethod achieves competitive results with this fixed configuration, demonstrating its robustness to parameter choices. %
\begin{table}[t]
    \centering
    \footnotesize
    \setlength{\tabcolsep}{2.5pt}
    \resizebox{\columnwidth}{!}{%
    \begin{tabular}{@{}ll rccc rccc@{}}
        \toprule
        & & \multicolumn{4}{c}{7-Scenes} & \multicolumn{4}{c}{Cambridge Landmarks} \\
        \cmidrule(lr){3-6} \cmidrule(l){7-10}
        Parameter & Value & Landm. & Median & Mean & Recall & Landm. & Median & Mean & Recall \\
        \midrule
        \multirow{5}{*}{%
        $r$ (px)} & 2 & 281K & 0.64 & 0.89 & 74.5 & 132K & 6.03 & 11.85 & 74.3 \\
         & 4 & 218K & 0.61 & 0.84 & 77.2 & 120K & 5.99 & 12.09 & 73.3 \\
         & \textbf{6} & \textbf{178K} & \textbf{0.59} & \textbf{0.80} & \textbf{78.1} & \textbf{109K} & \textbf{6.19} & \textbf{12.33} & \textbf{72.2} \\
         & 8 & 157K & 0.60 & 0.81 & 77.2 & 103K & 6.47 & 13.16 & 70.8 \\
         & 12 & 142K & 0.59 & 0.81 & 78.4 & 99K & 6.76 & 13.62 & 69.1 \\
        \midrule
        \multirow{4}{*}{Cosine gate $\tau_{\mathrm{cos}}$} & 0 & 192K & 0.59 & 0.82 & 77.6 & 144K & 6.61 & 14.03 & 69.8 \\
         & 0.3 & 185K & 0.59 & 0.81 & 77.9 & 127K & 6.61 & 14.55 & 70.6 \\
         & \textbf{0.5} & \textbf{178K} & \textbf{0.59} & \textbf{0.80} & \textbf{78.1} & \textbf{109K} & \textbf{6.19} & \textbf{12.33} & \textbf{72.2} \\
         & 0.7 & 167K & 0.59 & 0.79 & 77.8 & 94K & 6.04 & 12.07 & 73.1 \\
        \midrule
        \multirow{5}{*}{Depth check $\delta$} & 0.5\% & 38K & 0.63 & 0.85 & 75.4 & 73K & 6.54 & 13.13 & 70.6 \\
         & 1\% & 98K & 0.61 & 0.81 & 77.1 & 95K & 6.52 & 12.89 & 71.0 \\
         & \textbf{2\%} & \textbf{178K} & \textbf{0.59} & \textbf{0.80} & \textbf{78.1} & \textbf{109K} & \textbf{6.19} & \textbf{12.33} & \textbf{72.2} \\
         & 5\% & 307K & 0.61 & 0.83 & 77.1 & 119K & 6.15 & 12.59 & 72.1 \\
         & 10\% & 400K & 0.63 & 0.88 & 75.9 & 122K & 6.16 & 12.76 & 72.2 \\
        \midrule
        \multirow{5}{*}{Min.\ observations} & 2 & 197K & 0.59 & 0.86 & 77.7 & 154K & 6.11 & 12.47 & 72.4 \\
         & \textbf{3} & \textbf{178K} & \textbf{0.59} & \textbf{0.80} & \textbf{78.1} & \textbf{109K} & \textbf{6.19} & \textbf{12.33} & \textbf{72.2} \\
         & 4 & 168K & 0.59 & 0.79 & 78.0 & 85K & 6.27 & 12.07 & 71.3 \\
         & 5 & 159K & 0.58 & 0.78 & 78.1 & 70K & 6.08 & 12.08 & 72.5 \\
         & 8 & 130K & 0.58 & 0.79 & 78.0 & 46K & 5.98 & 12.38 & 72.7 \\
        \bottomrule
    \end{tabular}}
    \caption{\textbf{Sensitivity of \ourmethod to its parameters.} 
    Each row changes one parameter while keeping all others fixed, using the maps of \cref{tab:stagea} and evaluating the coarse stage only.
    Bold: default value used in all other experiments. $r$ is in pixels of the training images, $\delta$ is relative to the median depth of the observing views. Landm.: landmarks per scene. Median and Mean: translation error (cm). Recall (\%): at 1\,cm, 1$^\circ$ on 7-Scenes and at 10\,cm, 5$^\circ$ on Cambridge. All values are averaged over scenes. $\tau_{\mathrm{cos}}=0$ still rejects negative cosine similarity, unlike w/o cosine gate in \cref{tab:ablation}.}
    \label{tab:sensitivity}
\end{table}

\section{Baselines}
\label{sec:suppl:baseline}
\noindent\textbf{Sources of the baseline numbers.}
For each baseline, results are either taken from the original paper or obtained by running its official implementation.
We verified that all methods were trained and evaluated using the same ground-truth poses specified in \cref{sec:suppl:datasets}. 
For \cref{tab:main_avg}, the sources of each reported result are specified in \cref{tab:provsrc}. 
Similarly, \cref{tab:provcheck} reports those for the results in \cref{tab:stagea}: medians and recall values are taken from the original papers~\cite{stdloc2025,splathloc2026,ulfloc2026,lee2026disambiguating}, whenever available.
All mean errors and all Indoor6 results are obtained from our runs.
In the main paper, when our results outperform the published ones, we report our results in parentheses. The best and second-best rankings are then determined using the better of the two values.
In this supplementary material, \cref{tab:provsrc,tab:provcheck}, and the per-scene tables of \cref{sec:suppl:perscene} report both values whenever available.

\begin{table*}[t]
    \centering
    \footnotesize
    \renewcommand{\arraystretch}{0.9}
    \setlength{\tabcolsep}{5pt}
    \begin{tabular}{l ccc ccc}
        \toprule
        & \multicolumn{3}{c}{7-Scenes} & \multicolumn{3}{c}{Cambridge} \\
        \cmidrule(lr){2-4}\cmidrule(l){5-7}
        Method & Published & Source & Ours & Published & Source & Ours \\
        \midrule
         \rowcolor[RGB]{236,236,243}[0pt][\tabcolsep]\multicolumn{7}{l}{\textit{Coarse stage only}} \\
        \midrule
        Marepo & 2.9/1.04 & \cite{liu2025gscpr} & -- & -- & -- & -- \\
        RAP$_{\text{coarse}}$ & 5/2.18 & \cite{li2025rap} & -- & 56/1.28$^\dagger$ & \cite{li2025rap} & -- \\
        DSAC* & 1.07/0.34 & R & -- & 18.6/0.36 & \cite{brachmann2022dsacstar}, avg. & -- \\
        ACE & 1.10/0.34 & \cite{stdloc2025} & -- & 25/0.4 & \cite{brachmann2023ace} & -- \\
        GLACE & 1.2/0.36 & \cite{liu2025gscpr} & -- & 14/0.3 & \cite{wang2024glace} & -- \\
        SACReg & -- & -- & -- & 9.6/0.20 & \cite{revaud2024sacreg}, avg. & -- \\
        DUSt3R & -- & -- & 1.90/0.63$^\ddagger$ & 15.8/0.24 & \cite{wang2024dust3r}, avg. & -- \\
        Reloc3r & -- & -- & 2.38/0.57 & 55/0.56 & \cite{dong2025reloc3r} & -- \\
        FastForward & -- & -- & -- & 27/0.4 & \cite{barroso2026scene} & -- \\
        Reloc-VGGT & -- & -- & -- & 37/0.38 & \cite{deng2025relocvggt} & -- \\
        VGP-Nav & -- & -- & -- & 31/0.38$^\dagger$ & \cite{pan2026vgpnav} & -- \\
        GSplatLoc$_{\text{coarse}}$ & 4.7/0.94 & \cite{sidorov2025gsplatloc} & -- & 29/0.62$^\dagger$ & \cite{sidorov2025gsplatloc} & -- \\
        STDLoc$_{\text{coarse}}$ & 1.3/0.32 & \cite{lee2026disambiguating} & \textbf{1.10/0.33} & 13.8/0.21 & \cite{stdloc2025} & \textbf{10.72/0.18} \\
        ULF-Loc$_{\text{coarse}}$ & -- & -- & 1.00/0.33 & -- & -- & 12.88/0.21 \\
        GS-RelocNet$_{\text{coarse}}$ & 0.75/0.26 & \cite{wang2025gsrelocnet} & -- & 9/0.20$^\dagger$ & \cite{wang2025gsrelocnet} & -- \\
        SplatHLoc$_{\text{coarse}}$ & 2.36/0.64 & \cite{splathloc2026} & 2.58/0.66 & 17/0.25 & \cite{splathloc2026} & 16.85/0.25 \\
        SplitGS-Loc & 1.0/0.26 & \cite{lee2026disambiguating} & \textbf{0.90/0.28} & 8.7/0.15 & \cite{lee2026disambiguating} & 9.38/0.15 \\
        AS (SIFT) & 0.73/0.24 & R & -- & 14/0.23 & \cite{sarlin2021pixloc}, avg. & -- \\
        HLoc (SP+SG) & 1.27/0.27 & R & -- & 11.0/0.21 & \cite{stdloc2025} & -- \\
        DeViLoc & -- & -- & 0.77/0.25 & 10.8/0.20 & \cite{giang2024deviloc}, avg. & -- \\
        MASt3R & -- & -- & 1.35/0.46 & -- & -- & -- \\
        MASt3R+Kapture & -- & -- & -- & 9/0.2 & \cite{barroso2026scene} & -- \\
        \midrule
        \rowcolor[RGB]{232,242,234}[0pt][\tabcolsep]\multicolumn{7}{l}{\textit{Coarse + fine stages}} \\
        \midrule
        GSplatLoc$_{\text{fine}}$ & 1.40/0.37 & \cite{sidorov2025gsplatloc} & -- & 16/0.48$^\dagger$ & \cite{sidorov2025gsplatloc} & -- \\
        FaVoR & 1.4/0.4 & \cite{polizzi2025favor} & -- & 15/0.3 & \cite{polizzi2025favor} & -- \\
        GSFFs-PR Feature & 4.2/0.34 & \cite{pietrantoni2025gsffs}, avg. & -- & 12/0.28$^\dagger$ & \cite{pietrantoni2025gsffs}, avg. & -- \\
        ACE+GS-CPR & 0.79/0.25 & \cite{liu2025gscpr}, avg. & -- & 15/0.33$^\dagger$ & \cite{liu2025gscpr} & -- \\
        LoGS & 0.71/0.22 & \cite{cheng2025logs}, avg. & -- & 10/0.20 & \cite{cheng2025logs}, avg. & -- \\
        RAP$_{\text{fine}}$ & 0.61/0.20 & \cite{li2025rap} & -- & 14/0.25 & \cite{li2025rap}, avg. & -- \\
        GSVisLoc & 1.3/0.33 & \cite{khatib2025gsvisloc} & -- & 17/0.36$^\dagger$ & \cite{khatib2025gsvisloc} & -- \\
        GS-RelocNet$_{\text{fine}}$ & 0.71/0.23 & \cite{wang2025gsrelocnet} & -- & 7/0.16$^\dagger$ & \cite{wang2025gsrelocnet} & -- \\
        STDLoc$_{\text{fine}}$ & 0.76/0.24 & \cite{stdloc2025} & 0.83/0.24 & 10.1/0.14 & \cite{stdloc2025} & \textbf{8.64/0.13} \\
        ULF-Loc$_{\text{fine}}$ & 0.70/0.20 & \cite{ulfloc2026} & 0.70/0.25 & 8.3/0.13 & \cite{ulfloc2026} & 9.24/0.14 \\
        SplatHLoc$_{\text{fine}}$ & 0.55/0.17 & \cite{splathloc2026} & \textbf{0.46/0.15} & 9/0.13 & \cite{splathloc2026} & 9.40/0.14 \\
        \bottomrule
    \end{tabular}
    \caption{\textbf{Sources of the baseline results in \cref{tab:main_avg}.} Average median error (cm/$^\circ$). Published: the number as reported in the paper of the Source column; R: computed from the pose estimates released by Brachmann et al.~\cite{brachmann2021limits}; avg.: our average of the per-scene values reported in the corresponding paper. Ours: our run of the official code. \textbf{Bold:} indicates cases where our run achieves a lower translation error than the published value, at the precision of the published number. These values appear in  parentheses in \cref{tab:main_avg}. 
    For methods without a reported published value, \cref{tab:main_avg} shows the result of our run only. $^\dagger$: four scenes, without Court. 
    $^\ddagger$: we use DenseVLAD top-1 for retrieval and set the confidence threshold to 1.5, as the default value of 3 prevents pose estimation for 61\% of the Stairs queries.
    }
    \label{tab:provsrc}
\end{table*}

\begin{table*}[t]
    \centering
    \footnotesize
    \renewcommand{\arraystretch}{0.9}
    \setlength{\tabcolsep}{3.5pt}
    \resizebox{\linewidth}{!}{%
    \begin{tabular}{l cc c cc cc cc}
        \toprule
        & \multicolumn{2}{c}{Median (cm/$^\circ$)} & Mean (cm/$^\circ$) & \multicolumn{6}{c}{Recall (\%), thresholds per dataset} \\
        \cmidrule(lr){2-3}\cmidrule(lr){4-4}\cmidrule(l){5-10}
        Method & Published & Ours & Ours & Published & Ours & Published & Ours & Published & Ours \\
        \midrule
        \textit{7-Scenes} & & & & \multicolumn{2}{c}{5\,cm, 5$^\circ$} & \multicolumn{2}{c}{2\,cm, 2$^\circ$} & \multicolumn{2}{c}{1\,cm, 1$^\circ$} \\
        STDLoc$_{\text{coarse}}$ & 1.3/0.32~\cite{lee2026disambiguating} & \textbf{1.10/0.33} & 1.53/0.46 & -- & 97.7 & -- & 83.2 & -- & 49.9 \\
        SplatHLoc$_{\text{coarse}}$ & 2.36/0.64~\cite{splathloc2026} & 2.58/0.66 & 5.28/1.49 & -- & 75.2 & -- & 45.2 & -- & 21.7 \\
        ULF-Loc$_{\text{coarse}}$ & -- & 1.00/0.33 & 1.58/0.51 & -- & 98.0 & -- & 87.6 & -- & 56.5 \\
        SplitGS-Loc & 1.0/0.26~\cite{lee2026disambiguating} & \textbf{0.90/0.28} & 1.11/0.36 & -- & 99.1 & -- & 89.8 & -- & 58.9 \\
        STDLoc$_{\text{fine}}$ & 0.76/0.24~\cite{stdloc2025} & 0.83/0.24 & 1.10/0.33 & 99.1~\cite{stdloc2025} & \textbf{99.4} & 90.9~\cite{stdloc2025} & \textbf{92.2} & 72.8~\cite{ulfloc2026} & 61.7 \\
        SplatHLoc$_{\text{fine}}$ & 0.55/0.17~\cite{splathloc2026} & \textbf{0.46/0.15} & 1.99/0.70 & -- & 97.8 & 93.8~\cite{splathloc2026} & 93.9 & -- & 83.7 \\
        ULF-Loc$_{\text{fine}}$ & 0.70/0.20~\cite{ulfloc2026} & 0.70/0.25 & 1.25/0.46 & 99.5~\cite{ulfloc2026} & 98.1 & 93.2~\cite{ulfloc2026} & 92.3 & 75.0~\cite{ulfloc2026} & 74.6 \\
        \midrule
        \textit{Cambridge} & & & & \multicolumn{2}{c}{50\,cm, 5$^\circ$} & \multicolumn{2}{c}{15\,cm, 5$^\circ$} & \multicolumn{2}{c}{10\,cm, 5$^\circ$} \\
        STDLoc$_{\text{coarse}}$ & 13.8/0.21~\cite{stdloc2025} & \textbf{10.72/0.18} & 27.4/0.33 & -- & 92.6 & -- & 67.8 & -- & 52.6 \\
        SplatHLoc$_{\text{coarse}}$ & 17/0.25~\cite{splathloc2026} & 16.85/0.25 & 58.2/0.75 & -- & 81.2 & -- & 51.0 & -- & 39.9 \\
        ULF-Loc$_{\text{coarse}}$ & -- & 12.88/0.21 & 192.4/2.91 & 89.4~\cite{ulfloc2026} & 87.8 & 63.1~\cite{ulfloc2026} & 58.3 & -- & 44.0 \\
        SplitGS-Loc & 8.7/0.15~\cite{lee2026disambiguating} & 9.38/0.15 & 19.7/0.26 & -- & 94.3 & -- & 71.6 & -- & 58.0 \\
        STDLoc$_{\text{fine}}$ & 10.1/0.14~\cite{stdloc2025} & \textbf{8.64/0.13} & 27.8/0.64 & 95.4~\cite{ulfloc2026} & 94.1 & 70.8~\cite{ulfloc2026} & \textbf{73.0} & 59.9~\cite{ulfloc2026} & \textbf{60.0} \\
        SplatHLoc$_{\text{fine}}$ & 9/0.13~\cite{splathloc2026} & 9.40/0.14 & 42.6/0.52 & -- & 90.2 & -- & 67.3 & -- & 57.3 \\
        ULF-Loc$_{\text{fine}}$ & 8.3/0.13~\cite{ulfloc2026} & 9.24/0.14 & 187.0/2.73 & 93.7~\cite{ulfloc2026} & 92.0 & 72.0~\cite{ulfloc2026} & 67.6 & 62.2~\cite{ulfloc2026} & 55.7 \\
        \midrule
        \textit{12-Scenes} & & & & \multicolumn{2}{c}{5\,cm, 5$^\circ$} & \multicolumn{2}{c}{2\,cm, 2$^\circ$} & \multicolumn{2}{c}{1\,cm, 1$^\circ$} \\
        STDLoc$_{\text{coarse}}$ & -- & 0.53/0.23 & 3.46/0.80 & -- & 99.0 & -- & 96.0 & -- & 83.4 \\
        SplatHLoc$_{\text{coarse}}$ & 1.34/0.37~\cite{splathloc2026} & 1.42/0.38 & 2.23/0.68 & -- & 89.2 & 71.3~\cite{splathloc2026} & 69.6 & -- & 46.1 \\
        ULF-Loc$_{\text{coarse}}$ & -- & 0.38/0.17 & 2.80/0.78 & -- & 99.1 & -- & 98.5 & -- & 91.6 \\
        SplitGS-Loc & -- & 0.38/0.16 & 1.82/0.39 & -- & 99.6 & -- & 98.8 & -- & 92.7 \\
        STDLoc$_{\text{fine}}$ & 0.4/0.18~\cite{ulfloc2026} & \textbf{0.32/0.14} & 6.41/1.81 & 98.4~\cite{ulfloc2026} & 98.4 & 97.2~\cite{ulfloc2026} & \textbf{97.5} & 90.1~\cite{ulfloc2026} & \textbf{92.5} \\
        SplatHLoc$_{\text{fine}}$ & 0.3/0.14~\cite{splathloc2026} & 0.25/0.11 & 0.64/0.26 & -- & 98.0 & 97.3~\cite{splathloc2026} & 95.5 & -- & 91.0 \\
        ULF-Loc$_{\text{fine}}$ & 0.3/0.15~\cite{ulfloc2026} & 0.28/0.12 & 3.03/1.34 & 99.2~\cite{ulfloc2026} & 98.3 & 98.8~\cite{ulfloc2026} & 97.8 & 94.1~\cite{ulfloc2026} & 94.1 \\
        \midrule
        \textit{Indoor6} & & & & \multicolumn{2}{c}{10\,cm, 10$^\circ$} & \multicolumn{2}{c}{5\,cm, 5$^\circ$} & \multicolumn{2}{c}{2\,cm, 2$^\circ$} \\
        STDLoc$_{\text{coarse}}$ & -- & 4.67/0.86 & 267.2/25.63 & -- & 67.6 & -- & 56.0 & -- & 27.5 \\
        SplatHLoc$_{\text{coarse}}$ & -- & 13.64/1.85 & 39.3/7.64 & -- & 44.3 & -- & 26.0 & -- & 8.4 \\
        ULF-Loc$_{\text{coarse}}$ & -- & 6.17/0.97 & 250.8/28.25 & -- & 61.9 & -- & 52.6 & -- & 28.1 \\
        SplitGS-Loc & -- & 2.73/0.47 & 147.2/13.36 & -- & 79.3 & -- & 71.2 & -- & 40.4 \\
        STDLoc$_{\text{fine}}$ & -- & 4.77/0.93 & 285.5/33.84 & -- & 67.3 & -- & 61.7 & -- & 37.6 \\
        SplatHLoc$_{\text{fine}}$ & -- & 4.63/0.80 & 31.1/6.65 & -- & 67.7 & -- & 57.5 & -- & 42.9 \\
        ULF-Loc$_{\text{fine}}$ & -- & 5.10/2.17 & 260.9/32.88 & -- & 61.7 & -- & 56.5 & -- & 35.8 \\
        \bottomrule
    \end{tabular}}
    \caption{\textbf{Sources of the baseline results in \cref{tab:stagea}.} Published: the number as reported in the cited paper. Ours: our run of the official code. It should be noted that no prior work publishes mean errors. 
    \textbf{Bold:} indicates cases where our run achieves a better value than the published one (lower median translation error or higher recall), at the precision of the published number. These values appear in parentheses in \cref{tab:stagea}. 
    For methods without a reported published value, \cref{tab:stagea} shows the result of our run only. 
    }
    \label{tab:provcheck}
\end{table*}

\noindent\textbf{Fine stages of the baselines.}
In \cref{tab:stagea}, the fine stages of STDLoc, SplatHLoc and ULF-Loc run 4, 4 and 1 iterations on 7-Scenes and 1, 2 and 5 on Cambridge, respectively, following the settings adopted by their authors.
On 12-Scenes and Indoor6, each method uses the same number of iterations as on 7-Scenes.
The fine stages of STDLoc and ULF-Loc do not validate pose updates, occasionally causing the estimated camera poses to diverge by several kilometers.
Therefore, for the mean errors of our runs reported in \cref{tab:stagea} and \crefrange{tab:ps7scenes}{tab:psindoor6}, we run the official code of each method unchanged and record the pose after each refinement iteration. When computing the errors, we apply a safeguard to handle occasional catastrophic pose updates:
if the translation between two consecutive iterations changes by more than 10\,m (or 50 m on Cambridge), we retain the pose estimated at the previous iteration.
This safeguard uses only the estimated poses, not the ground truth information, and it is also never triggered in the fine stages initialized from \ourmethod in the main comparison.
Its impact is particularly evident on Indoor6: without it, the mean translation error of STDLoc on Indoor6 would be 232\,km instead of 2.9\,m.

\section{Per-scene results}
\label{sec:suppl:perscene}
\Cref{tab:7scenes,tab:cambridge} show the per-scene median errors of the methods in \cref{tab:main_avg}.
\Crefrange{tab:ps7scenes}{tab:psindoor6} report every metric of \cref{tab:stagea} per scene.

\section{Runtime protocol}
\label{sec:suppl:runtime}
We time every method under the same setup, on a single A100 GPU with 8 CPU cores.
For each scene, we measure the runtime over 100 queries after 10 warm-up queries. Image loading is excluded from the measurements.
The coarse time covers keypoint extraction, matching and PnP-RANSAC, and includes retrieval and rendering for SplatHLoc.
Inliers in \cref{tab:runtime} are the mean number of PnP-RANSAC inliers per query.
Each fine stage is initialized with the pose estimated by its own coarse stage and runs its default number of iterations.
All evaluated scenes contain at most about 550K landmarks, allowing us to assess matching without retrieval at this map scale.

\section{Ablation details}
\label{sec:suppl:ablation}
\label{sec:suppl:abl:components}
Each row of \cref{tab:ablation} changes a single component of \ourmethod while keeping all others fixed: the 3DGS map and its rendered depth, the training and query keypoints, and the coarse localization of \cref{sec:suppl:impl}.
No fine stage is used.

\noindent\textbf{Placement.}
\emph{w/o landmark refinement} keeps the landmarks of \ourmethod, but uses their initial position, obtained by lifting the keypoint with the rendered depth, rather than the refined positions computed by \cref{eq:ref}. The landmark set and descriptors remain unchanged.
\emph{w/ Gaussian landmarks} replaces each landmark position of \ourmethod with that of its nearest 3DGS Gaussian center, selected by 3D Euclidean distance over the entire Gaussian set, while keeping its original descriptor.
\emph{w/o depth check} keeps all refined landmarks, regardless of their displacement in \cref{eq:depthcheck}.

\noindent\textbf{Descriptors.}
\emph{w/o cosine gate} removes the cosine similarity threshold $\tau_{\mathrm{cos}}$ from the keypoint--landmark association check (\cref{eq:association_check}): a keypoint within $r$ of a projected landmark can be associated with it, regardless of their similarity. Associations are still determined by mutual best matches in terms of cosine similarity.
\emph{w/o mutual best-match} %
lets each visible landmark select its most similar compatible keypoint, without requiring the keypoint to select that landmark as its best match. Consequently, multiple landmarks can be associated with the same keypoint.

\noindent\textbf{Coverage.}
Both variants keep 20K landmarks of \ourmethod, the same budget as ULF-Loc.
\emph{w/ 20K, random} uniformly samples them with a fixed seed.
\emph{w/ 20K, most observed} retains the 20K landmarks with the highest number of observations, breaking ties by the lower reprojection error.

\subsection{Descriptor compression}
\label{sec:suppl:abl:compression}
\ourmethod retains more landmarks than the 20K used in \cref{tab:ablation}, as it does not impose any budget, resulting in higher storage requirements.
In \cref{tab:compression}, we reduce this overhead by compressing the landmark descriptors.
We project them to 72 dimensions with PCA and store each value with 16 or 8 bits.
With 8 bits, the memory drops from 176 to 14\,MB per scene on 7-Scenes and from 108 to 9\,MB on Cambridge, both below the storage required by uncompressed descriptors under the 20K-landmark budget.
The median error changes by at most 0.01\,cm and the recall by at most 0.1 points.
We decode the descriptors to 256 dimensions before matching, and the query time changes by at most 1\,ms.
\begin{table}[t]
    \centering
    \footnotesize
    \setlength{\tabcolsep}{2.5pt}
    \resizebox{\columnwidth}{!}{%
    \begin{tabular}{@{}l rrr ccc@{}}
        \toprule
        Descriptors & Landm. & Memory & Time & Median & Mean & Recall \\
        \midrule
        \multicolumn{2}{@{}l}{\textit{7-Scenes, recall at 1\,cm, 1$^\circ$}} & MB & ms & cm & cm & \% \\
        \midrule
        \textbf{\ourmethod}, 256-D, 32-bit & 178K & 176 & 64 & 0.59 & 0.80 & 78.1 \\
        PCA-72, 16-bit & 178K & 27 & 64 & 0.59 & 0.80 & 78.1 \\
        PCA-72, 8-bit & 178K & 14 & 64 & 0.59 & 0.80 & 78.0 \\
        \midrule
        \multicolumn{7}{@{}l}{\textit{Cambridge Landmarks, recall at 10\,cm, 5$^\circ$}} \\
        \midrule
        \textbf{\ourmethod}, 256-D, 32-bit & 109K & 108 & 90 & 6.19 & 12.33 & 72.2 \\
        PCA-72, 16-bit & 109K & 16 & 89 & 6.18 & 12.39 & 72.2 \\
        PCA-72, 8-bit & 109K & 9 & 89 & 6.20 & 12.03 & 72.3 \\
        \bottomrule
    \end{tabular}}
    \caption{\textbf{\ourmethod with compressed descriptors.} The landmark descriptors are projected to 72 dimensions with PCA, fit per scene, and stored with 16 or 8 bits per value. They are decoded to 256 dimensions before matching. Memory: positions and descriptors of the landmarks (MB). Time: mean per-query runtime on one A100 GPU (ms). Median and Mean: translation error (cm). Recall in \%. All values are averaged over scenes.}
    \label{tab:compression}
\end{table}

\subsection{Other depth sources}
\label{sec:suppl:abl:depth}

\noindent\ourmethod uses depth only to lift keypoints during landmark initialization and for the depth check. Therefore, the depth rendered from 3DGS can be replaced with estimates from other sources.
In \cref{tab:gsfreesmall}, we evaluate four depth estimators: two multi-view stereo methods, COLMAP PatchMatch~\cite{schoenberger2016mvs} and MVSAnywhere~\cite{izquierdo2025mvsanywhere}, and two feed-forward models, Depth Anything 3~\cite{lin2025depthanything3} and MapAnything~\cite{keetha2026mapanything}.
All of them process only the training images, using their known poses and intrinsics.
COLMAP PatchMatch and MVSAnywhere run at about 640 pixels wide, as the 3DGS map, and the two feed-forward models at about 500 pixels.
Their depth predictions are aligned to the scale 
of the known camera centers and resized to the image resolution, using bilinear interpolation within surfaces and nearest-neighbor interpolation across depth discontinuities. 
Every row of \cref{tab:gsfree} is \ourmethod, with only the depth source changing.
The 3DGS row corresponds to the version of \ourmethod used in the main paper.
Among multi-view depth estimation methods, COLMAP PatchMatch~\cite{schoenberger2016mvs} achieves the lowest median error on Cambridge (5.90\,cm, compared with 6.19\,cm for 3DGS), but requires 3.2\,h per scene instead of 10\,min. 
On 7-Scenes, its median error remains comparable to that of 3DGS (0.60\,cm versus 0.59\,cm), although the processing time increases from 14\,min to 13.2\,h. 
MVSAnywhere~\cite{izquierdo2025mvsanywhere} also provides comparable accuracy, with median errors within 0.02\,cm and 0.32\,cm of 3DGS on 7-Scenes and Cambridge, respectively, while requiring 22 and 9\,min per scene.
Among the feed-forward models, Depth Anything 3 and MapAnything give the two largest median errors on both datasets: 0.70 and 0.79\,cm on 7-Scenes, and 7.54 and 6.53\,cm on Cambridge.
MapAnything is also the slowest learned estimator, with 60 and 38\,min per scene.
Overall, these results show that \ourmethod is not tied to a specific 3D map representation and can achieve comparable localization accuracy across different sources of depth information. On 7-Scenes, a fine stage that renders the 3DGS map can further improve the pose (\cref{tab:main_avg}).
\begin{table}[t]
    \centering
    \footnotesize
    \setlength{\tabcolsep}{2.5pt}
    \resizebox{\columnwidth}{!}{%
    \begin{tabular}{@{}l r ccc r@{}}
        \toprule
        Depth source & Landm. & Median & Mean & Recall & Time \\
        \midrule
        \multicolumn{6}{@{}l}{\textit{7-Scenes, recall at 1\,cm, 1$^\circ$}} \\
        \midrule
        3DGS & 178K & \textbf{0.59} & 0.80 & 78.1 & 14\,min \\
        MVSAnywhere~\cite{izquierdo2025mvsanywhere} & 191K & 0.61 & \textbf{0.77} & 77.2 & 22\,min \\
        Depth Anything 3~\cite{lin2025depthanything3} & 181K & 0.70 & 0.92 & 75.1 & 19\,min \\
        MapAnything~\cite{keetha2026mapanything} & 156K & 0.79 & 1.13 & 70.3 & 60\,min \\
        COLMAP PatchMatch~\cite{schoenberger2016mvs} & 190K & 0.60 & 0.94 & \textbf{80.8} & 13.2\,h \\
        \midrule
        \multicolumn{6}{@{}l}{\textit{Cambridge Landmarks, recall at 10\,cm, 5$^\circ$}} \\
        \midrule
        3DGS & 109K & 6.19 & 12.33 & 72.2 & 10\,min \\
        MVSAnywhere~\cite{izquierdo2025mvsanywhere} & 112K & 6.51 & 12.85 & 69.3 & 9\,min \\
        Depth Anything 3~\cite{lin2025depthanything3} & 112K & 7.54 & 15.35 & 65.4 & 11\,min \\
        MapAnything~\cite{keetha2026mapanything} & 102K & 6.53 & 13.28 & 69.3 & 38\,min \\
        COLMAP PatchMatch~\cite{schoenberger2016mvs} & 89K & \textbf{5.90} & \textbf{11.47} & \textbf{72.4} & 3.2\,h \\
        \bottomrule
    \end{tabular}}
    \caption{\textbf{\ourmethod with other depth sources}, the full version of \cref{tab:gsfreesmall}. Only the depth source changes. Median and Mean: translation error (cm). Recall in \%. Time: per-scene mean time to build the landmark map from training images on one A100 GPU, including 3DGS training or depth estimation. On Cambridge, the 3DGS map uses the CLAHE images (\cref{sec:suppl:impl}) and the other sources use the original images. \textbf{Bold}: best per dataset.}
    \label{tab:gsfree}
\end{table}

\noindent\textbf{Fewer forward passes.}
In \cref{tab:gsfree}, Depth Anything 3 and MapAnything take 32 views per pass but retain the depth maps of at most 8 views.
In \cref{tab:gsfreepasses}, we save the depth of all views in each pass, allowing each training view to be processed only once.
With 32 views, Depth Anything 3 builds in 8 instead of 19\,min on 7-Scenes and in 4 instead of 11\,min on Cambridge.
Its median error stays about the same, 0.68 against 0.70\,cm and 7.43 against 7.54\,cm.
MapAnything also builds faster, but its median error grows from 0.79 to 0.92\,cm on 7-Scenes and from 6.53 to 7.06\,cm on Cambridge.
With 16 views, the build time barely changes, and 7-Scenes gets worse for both methods.
\begin{table}[t]
    \centering
    \footnotesize
    \setlength{\tabcolsep}{2.5pt}
    \resizebox{\columnwidth}{!}{%
    \begin{tabular}{@{}l r ccc r@{}}
        \toprule
        Depth source and pass & Landm. & Median & Mean & Recall & Time \\
        \midrule
        \multicolumn{6}{@{}l}{\textit{7-Scenes, recall at 1\,cm, 1$^\circ$}} \\
        \midrule
        Depth Anything 3~\cite{lin2025depthanything3}, 32 views, up to 8 saved & 181K & 0.70 & 0.92 & 75.1 & 19\,min \\
        Depth Anything 3, 32 views, all saved & 173K & 0.68 & 0.86 & 74.6 & 8\,min \\
        Depth Anything 3, 16 views, all saved & 168K & 0.75 & 1.02 & 71.9 & 8\,min \\
        \addlinespace
        MapAnything~\cite{keetha2026mapanything}, 32 views, up to 8 saved & 156K & 0.79 & 1.13 & 70.3 & 60\,min \\
        MapAnything, 32 views, all saved & 142K & 0.92 & 1.15 & 68.3 & 20\,min \\
        MapAnything, 16 views, all saved & 134K & 1.07 & 1.57 & 59.6 & 19\,min \\
        \midrule
        \multicolumn{6}{@{}l}{\textit{Cambridge Landmarks, recall at 10\,cm, 5$^\circ$}} \\
        \midrule
        Depth Anything 3~\cite{lin2025depthanything3}, 32 views, up to 8 saved & 112K & 7.54 & 15.35 & 65.4 & 11\,min \\
        Depth Anything 3, 32 views, all saved & 111K & 7.43 & 14.63 & 65.6 & 4\,min \\
        Depth Anything 3, 16 views, all saved & 112K & 7.36 & 14.40 & 66.7 & 4\,min \\
        \addlinespace
        MapAnything~\cite{keetha2026mapanything}, 32 views, up to 8 saved & 102K & 6.53 & 13.28 & 69.3 & 38\,min \\
        MapAnything, 32 views, all saved & 101K & 7.06 & 13.79 & 67.7 & 8\,min \\
        MapAnything, 16 views, all saved & 101K & 7.26 & 13.62 & 67.1 & 7\,min \\
        \bottomrule
    \end{tabular}}
    \caption{\textbf{\ourmethod with feed-forward depth and fewer forward passes.} Every row is \ourmethod, with only the depth estimation changing. The first row of each method is the setup of \cref{tab:gsfree}: each pass takes 32 views, saves the depth of up to 8, and uses the others as context. In the other rows, each pass takes 32 or 16 views and saves the depth of all of them, so each training view is processed only once. Time: per-scene mean time on one A100 GPU for depth estimation and landmark construction. Median and Mean: translation error (cm). Recall in \%. All values are averaged over scenes.}
    \label{tab:gsfreepasses}
\end{table}

\clearpage

\begin{table*}[t]
    \def\bestAB#1{{\setlength{\fboxsep}{0pt}\colorbox{orange!25}{\textbf{#1}}}}  %
    \def\bestA#1{{\setlength{\fboxsep}{0pt}\colorbox{cyan!15}{\textbf{#1}}}}     %
    \def\oursrun#1{\textcolor{black!55}{#1}}  %
    \centering
    \small
    \renewcommand{\arraystretch}{0.9}
    \setlength{\tabcolsep}{4.5pt}
    \resizebox{\linewidth}{!}{%
    \begin{tabular}{@{}llc cccccccc@{}}
        \toprule
        & Method & Src. & Chess & Fire & Heads & Office & Pumpkin & RedKitchen & Stairs & Avg. \\
        \midrule
        \rowcolor[RGB]{236,236,243}[0pt][\tabcolsep]\multicolumn{11}{@{}l}{\textit{Coarse stage only}} \\
        \midrule
        \multirow{1}{*}{APR} & Marepo~\cite{chen2024marepo} & pub. & 1.9/0.83 & 2.3/0.92 & 2.1/1.24 & 2.9/0.93 & 2.5/0.88 & 2.9/0.98 & 5.9/1.48 & 2.9/1.04 \\
        \midrule
        \multirow{3}{*}{SCR} & DSAC*~\cite{brachmann2022dsacstar} & R & 0.50/0.17 & 0.78/0.28 & 0.50/0.34 & 1.16/0.34 & 1.17/0.28 & 0.74/0.21 & 2.65/0.78 & 1.07/0.34 \\
         & ACE~\cite{brachmann2023ace} & pub. & 0.55/0.18 & 0.83/0.33 & 0.53/0.33 & 1.05/0.29 & 1.06/0.22 & 0.77/0.21 & 2.89/0.81 & 1.10/0.34 \\
         & GLACE~\cite{wang2024glace} & pub. & 0.6/0.18 & 0.9/0.34 & 0.6/0.34 & 1.1/0.29 & 0.9/0.23 & 0.8/0.20 & 3.2/0.93 & 1.2/0.36 \\
        \midrule
        \multirow{2}{*}{\shortstack{Scene-\\agnostic}} & DUSt3R$^\ddagger$~\cite{wang2024dust3r} & \oursrun{ours} & \oursrun{1.33/0.41} & \oursrun{1.57/0.55} & \oursrun{1.12/0.80} & \oursrun{1.64/0.50} & \oursrun{2.07/0.46} & \oursrun{1.41/0.40} & \oursrun{4.13/1.26} & \oursrun{1.90/0.63}  \\
         & Reloc3r~\cite{dong2025reloc3r} & \oursrun{ours} & \oursrun{1.07/0.41} & \oursrun{1.67/0.51} & \oursrun{1.07/0.64} & \oursrun{2.01/0.53} & \oursrun{2.55/0.41} & \oursrun{1.44/0.40} & \oursrun{6.81/1.08} & \oursrun{2.38/0.57}  \\
        \midrule
        \multirow{7}{*}{NeRF/GS} & STDLoc$_{\text{coarse}}$~\cite{stdloc2025} & pub. & 1.0/0.21 & 0.9/0.30 & 0.6/0.30 & 1.4/0.30 & 1.2/0.22 & 1.4/0.23 & 2.7/0.71 & 1.3/0.32 \\ %
         &  & \oursrun{ours} & \oursrun{0.66/0.21} & \oursrun{0.76/0.33} & \oursrun{0.48/0.29} & \oursrun{1.30/0.34} & \oursrun{1.09/0.20} & \oursrun{1.28/0.31} & \oursrun{2.10/0.61} & \oursrun{1.10/0.33} \\
         & ULF-Loc$_{\text{coarse}}$~\cite{ulfloc2026} & \oursrun{ours} & \oursrun{0.74/0.19} & \oursrun{0.87/0.37} & \oursrun{0.61/0.33} & \oursrun{0.94/0.30} & \oursrun{1.04/0.26} & \oursrun{0.89/0.25} & \oursrun{1.89/0.62} & \oursrun{1.00/0.33}  \\
         & SplatHLoc$_{\text{coarse}}$~\cite{splathloc2026} & pub. & 1.14/0.36 & 1.50/0.53 & 0.98/0.69 & 3.33/0.66 & 2.67/0.53 & 2.51/0.57 & 4.40/1.14 & 2.36/0.64 \\
         &  & \oursrun{ours} & \oursrun{1.30/0.36} & \oursrun{1.76/0.63} & \oursrun{1.02/0.64} & \oursrun{3.52/0.66} & \oursrun{2.38/0.46} & \oursrun{2.82/0.60} & \oursrun{5.26/1.25} & \oursrun{2.58/0.66} \\
         & SplitGS-Loc~\cite{lee2026disambiguating} & pub. & 0.7/0.16 & 0.7/0.29 & 0.6/0.26 & 1.2/0.25 & 1.4/0.25 & 1.0/0.18 & 1.6/0.47 & 1.0/0.26 \\
         &  & \oursrun{ours} & \oursrun{0.43/0.16} & \oursrun{0.68/0.31} & \oursrun{0.40/0.22} & \oursrun{1.01/0.28} & \oursrun{1.20/0.24} & \oursrun{1.12/0.29} & \oursrun{1.47/0.46} & \oursrun{0.90/0.28} \\
        \midrule
        \multirow{5}{*}{FM} & AS (SIFT)~\cite{sattler2017efficient} & R & 0.43/0.14 & 0.55/0.23 & 0.46/0.28 & 0.82/0.24 & 0.90/0.20 & 0.55/0.16 & 1.43/0.44 & 0.73/0.24 \\
         & HLoc (SP+SG)~\cite{sarlin2019hloc,sarlin2020superglue} & R & 0.78/0.11 & 0.87/0.24 & 0.60/0.25 & 1.24/0.20 & 1.41/\bestA{0.15} & 1.10/0.14 & 2.89/0.80 & 1.27/0.27 \\
         & DeViLoc~\cite{giang2024deviloc} & \oursrun{ours} & \oursrun{0.42/0.14} & \oursrun{0.60/0.24} & \oursrun{0.43/0.26} & \oursrun{0.78/0.24} & \oursrun{\bestA{0.69}/\bestA{0.15}} & \oursrun{0.52/0.15} & \oursrun{1.96/0.60} & \oursrun{0.77/0.25}  \\
         & MASt3R~\cite{leroy2024mast3r} & \oursrun{ours} & \oursrun{0.92/0.29} & \oursrun{1.21/0.48} & \oursrun{0.92/0.62} & \oursrun{1.31/0.40} & \oursrun{1.73/0.41} & \oursrun{1.12/0.33} & \oursrun{2.24/0.70} & \oursrun{1.35/0.46}  \\
         & \textbf{\ourmethod} &  & \bestA{0.28}/\bestA{0.09} & \bestA{0.49}/\bestA{0.22} & \bestA{0.31}/\bestA{0.20} & \bestA{0.56}/\bestA{0.17} & 0.79/0.19 & \bestA{0.39}/\bestA{0.11} & \bestA{1.33}/\bestA{0.38} & \bestA{0.59}/\bestA{0.19} \\
        \midrule
        \rowcolor[RGB]{232,242,234}[0pt][\tabcolsep]\multicolumn{11}{@{}l}{\textit{Coarse + fine stages}} \\
        \midrule
        \multirow{12}{*}{NeRF/GS} & GSplatLoc$_{\text{fine}}$~\cite{sidorov2025gsplatloc} & pub. & 0.39/0.13 & 0.91/0.29 & 0.94/0.50 & 1.41/0.32 & 1.41/0.26 & 1.32/0.29 & 3.44/0.82 & 1.40/0.37 \\
         & FaVoR~\cite{polizzi2025favor} & pub. & 1/0.2 & 1/0.3 & 1/0.4 & 2/0.4 & 1/0.3 & 1/0.2 & 3/0.8 & 1.4/0.4 \\
         & GSFFs-PR Feature~\cite{pietrantoni2025gsffs} & pub. & 0.4/0.19 & 0.6/0.26 & 0.5/0.36 & 1.0/0.31 & 1.3/0.38 & 0.6/0.23 & 25.1/0.63 & 4.2/0.34 \\
         & ACE+GS-CPR~\cite{liu2025gscpr} & pub. & 0.5/0.15 & 0.6/0.25 & 0.4/0.28 & 0.9/0.26 & 1.0/0.23 & 0.7/0.17 & 1.4/0.42 & 0.79/0.25 \\
         & LoGS~\cite{cheng2025logs} & pub. & 0.4/0.10 & 0.6/0.18 & 0.5/0.26 & 0.7/0.22 & 0.7/0.22 & 0.5/0.14 & 1.6/0.43 & 0.71/0.22 \\
         & RAP$_{\text{fine}}$~\cite{li2025rap} & pub. & 0.33/0.11 & 0.51/0.21 & 0.40/0.29 & 0.59/0.17 & 0.83/0.20 & 0.50/0.12 & 1.11/0.32 & 0.61/0.20 \\
         & STDLoc$_{\text{fine}}$~\cite{stdloc2025} & pub. & 0.46/0.15 & 0.57/0.24 & 0.45/0.26 & 0.86/0.24 & 0.93/0.21 & 0.63/0.19 & 1.42/0.41 & 0.76/0.24 \\
         &  & \oursrun{ours} & \oursrun{0.42/0.13} & \oursrun{0.54/0.25} & \oursrun{0.37/0.24} & \oursrun{1.10/0.27} & \oursrun{1.09/0.20} & \oursrun{0.98/0.22} & \oursrun{1.34/0.39} & \oursrun{0.83/0.24} \\
         & ULF-Loc$_{\text{fine}}$~\cite{ulfloc2026} & pub. & 0.42/0.11 & 0.44/0.19 & 0.36/0.21 & 0.73/0.20 & 0.92/0.18 & 0.65/0.13 & 1.38/0.36 & 0.70/0.20 \\
         &  & \oursrun{ours} & \oursrun{0.45/0.14} & \oursrun{0.51/0.25} & \oursrun{0.40/0.26} & \oursrun{0.64/0.23} & \oursrun{0.80/0.21} & \oursrun{0.54/0.19} & \oursrun{1.53/0.51} & \oursrun{0.70/0.25} \\
         & SplatHLoc$_{\text{fine}}$~\cite{splathloc2026} & pub. & 0.28/0.09 & 0.44/0.19 & 0.29/\bestAB{0.18} & 0.62/0.18 & 0.70/0.15 & 0.49/0.12 & 1.03/0.30 & 0.55/0.17 \\
         &  & \oursrun{ours} & \oursrun{\bestAB{0.21}/\bestAB{0.07}} & \oursrun{\bestAB{0.35}/\bestAB{0.15}} & \oursrun{0.29/0.19} & \oursrun{0.53/\bestAB{0.15}} & \oursrun{0.55/\bestAB{0.12}} & \oursrun{0.34/\bestAB{0.09}} & \oursrun{0.95/0.30} & \oursrun{0.46/\bestAB{0.15}} \\
        \cmidrule{2-11}
         & \textbf{\ourmethod} + ULF-Loc fine &  & 0.25/0.08 & 0.40/0.18 & 0.31/0.19 & \bestAB{0.50}/\bestAB{0.15} & 0.68/0.16 & 0.35/0.10 & 1.18/0.34 & 0.52/0.17 \\
         & \textbf{\ourmethod} + STDLoc fine &  & 0.39/0.12 & 0.51/0.24 & 0.38/0.24 & 0.98/0.24 & 1.00/0.20 & 0.86/0.20 & 1.29/0.39 & 0.77/0.23 \\
         & \textbf{\ourmethod} + SplatHLoc fine &  & \bestAB{0.21}/\bestAB{0.07} & \bestAB{0.35}/\bestAB{0.15} & \bestAB{0.28}/0.19 & \bestAB{0.50}/\bestAB{0.15} & \bestAB{0.54}/\bestAB{0.12} & \bestAB{0.33}/\bestAB{0.09} & \bestAB{0.82}/\bestAB{0.26} & \bestAB{0.43}/\bestAB{0.15} \\
        \bottomrule
    \end{tabular}}
    \caption{\textbf{7-Scenes.} Median translation / rotation error (cm/$^\circ$). Src.: Source of the results; pub. = published number, source in \cref{tab:provsrc}; ours, in gray = our run of the official code; R = computed from the estimates released by Brachmann et al.~\cite{brachmann2021limits}.$^\ddagger$: see \cref{tab:provsrc}. The fine stages of the last three rows start from the pose estimated by \ourmethod. Best per stage group highlighted.}
    \label{tab:7scenes}
\end{table*}

\begin{table*}[t]
    \def\bestAB#1{{\setlength{\fboxsep}{0pt}\colorbox{orange!25}{\textbf{#1}}}}  %
    \def\bestA#1{{\setlength{\fboxsep}{0pt}\colorbox{cyan!15}{\textbf{#1}}}}     %
    \def\oursrun#1{\textcolor{black!55}{#1}}  %
    \centering
    \small
    \renewcommand{\arraystretch}{0.9}
    \setlength{\tabcolsep}{4.5pt}
    \resizebox{0.847\linewidth}{!}{%
    \begin{tabular}{@{}llc cccccc@{}}
        \toprule
        & Method & Src. & Court & College & Hospital & Shop & Church & Avg. \\
        \midrule
        \rowcolor[RGB]{236,236,243}[0pt][\tabcolsep]\multicolumn{9}{@{}l}{\textit{Coarse stage only}} \\
        \midrule
        \multirow{3}{*}{SCR} & DSAC*~\cite{brachmann2022dsacstar} & pub. & 34/0.2 & 18/0.3 & 21/0.4 & 5/0.3 & 15/0.6 & 18.6/0.36 \\
         & ACE~\cite{brachmann2023ace} & pub. & 43/0.2 & 28/0.4 & 31/0.6 & 5/0.3 & 18/0.6 & 25/0.4 \\
         & GLACE~\cite{wang2024glace} & pub. & 19/0.1 & 19/0.3 & 17/0.4 & 4/0.2 & 9/0.3 & 14/0.3 \\
        \midrule
        \multirow{7}{*}{NeRF/GS} & STDLoc$_{\text{coarse}}$~\cite{stdloc2025} & pub. & -- & -- & -- & -- & -- & 13.8/0.21 \\
         &  & \oursrun{ours} & \oursrun{13.14/0.08} & \oursrun{14.89/0.17} & \oursrun{16.93/0.32} & \oursrun{3.34/0.16} & \oursrun{5.30/0.16} & \oursrun{10.72/0.18} \\
         & ULF-Loc$_{\text{coarse}}$~\cite{ulfloc2026} & \oursrun{ours} & \oursrun{18.27/0.10} & \oursrun{17.27/0.17} & \oursrun{16.63/0.31} & \oursrun{3.95/0.20} & \oursrun{8.29/0.25} & \oursrun{12.88/0.21}  \\
         & SplatHLoc$_{\text{coarse}}$~\cite{splathloc2026} & pub. & 31/0.15 & 19/0.26 & 24/0.44 & 6/0.19 & 6/0.21 & 17/0.25 \\
         &  & \oursrun{ours} & \oursrun{29.07/0.14} & \oursrun{19.81/0.29} & \oursrun{22.73/0.44} & \oursrun{5.90/0.18} & \oursrun{6.74/0.20} & \oursrun{16.85/0.25} \\
         & SplitGS-Loc~\cite{lee2026disambiguating} & pub. & 9.3/0.06 & 14.1/0.17 & 13.8/0.29 & 2.5/0.12 & 3.8/0.13 & 8.7/0.15 \\
         &  & \oursrun{ours} & \oursrun{9.33/0.06} & \oursrun{14.20/0.15} & \oursrun{16.74/0.30} & \oursrun{2.76/0.11} & \oursrun{3.87/0.13} & \oursrun{9.38/0.15} \\
        \midrule
        \multirow{3}{*}{FM} & AS (SIFT)~\cite{sattler2017efficient}  & pub. & 24/0.13 & 13/0.22 & 20/0.36 & 4/0.21 & 8/0.25 & 14/0.23 \\
         & HLoc (SP+SG)~\cite{sarlin2019hloc,sarlin2020superglue} & pub. & 17.7/0.11 & 11.0/0.20 & 15.1/0.31 & 4.2/0.20 & 7.0/0.22 & 11.0/0.21 \\
         & \textbf{\ourmethod} &  & \bestA{7.81}/\bestA{0.04} & \bestA{7.07}/\bestA{0.11} & \bestA{10.85}/\bestA{0.21} & \bestA{2.06}/\bestA{0.09} & \bestA{3.14}/\bestA{0.11} & \bestA{6.19}/\bestA{0.11} \\
        \midrule
        \rowcolor[RGB]{232,242,234}[0pt][\tabcolsep]\multicolumn{9}{@{}l}{\textit{Coarse + fine stages}} \\
        \midrule
        \multirow{12}{*}{NeRF/GS} & GSplatLoc$_{\text{fine}}$~\cite{sidorov2025gsplatloc} & pub. & -- & 31/0.49 & 16/0.68 & 4/0.34 & 14/0.42 & 16/0.48$^\dagger$ \\
         & FaVoR~\cite{polizzi2025favor} & pub. & 27/0.1 & 15/0.2 & 19/0.4 & 5/0.3 & 10/0.3 & 15/0.3 \\
         & GSFFs-PR Feature~\cite{pietrantoni2025gsffs} & pub. & -- & 17/0.26 & 18/0.36 & 4/0.25 & 8/0.26 & 12/0.28$^\dagger$ \\
         & ACE+GS-CPR~\cite{liu2025gscpr} & pub. & -- & 20/0.29 & 21/0.40 & 5/0.24 & 13/0.40 & 15/0.33$^\dagger$ \\
         & LoGS~\cite{cheng2025logs} & pub. & 13/0.09 & \bestAB{11}/0.19 & 15/0.31 & 4/0.19 & 7/0.20 & 10/0.20 \\
         & RAP$_{\text{fine}}$~\cite{li2025rap} & pub. & 23/0.15 & 15/0.25 & 18/0.38 & 5/0.23 & 9/0.23 & 14/0.25 \\
         & STDLoc$_{\text{fine}}$~\cite{stdloc2025} & pub. & 15.7/0.06 & 15.0/0.17 & 11.9/0.21 & 3.0/0.13 & 4.7/0.14 & 10.1/0.14 \\
         &  & \oursrun{ours} & \oursrun{11.04/0.05} & \oursrun{14.73/0.15} & \oursrun{11.39/0.19} & \oursrun{2.35/0.11} & \oursrun{3.70/0.12} & \oursrun{8.64/0.13} \\
         & ULF-Loc$_{\text{fine}}$~\cite{ulfloc2026} & pub. & 7.49/\bestAB{0.04} & 17.03/0.19 & 10.26/0.19 & 2.83/0.14 & 3.65/0.11 & 8.3/0.13 \\
         &  & \oursrun{ours} & \oursrun{12.33/0.07} & \oursrun{16.59/0.17} & \oursrun{10.62/0.20} & \oursrun{2.54/0.13} & \oursrun{4.10/0.12} & \oursrun{9.24/0.14} \\
         & SplatHLoc$_{\text{fine}}$~\cite{splathloc2026} & pub. & 14/0.07 & 17/0.21 & \bestAB{8}/\bestAB{0.15} & 3/0.12 & 4/0.12 & 9/0.13 \\
         &  & \oursrun{ours} & \oursrun{13.24/0.07} & \oursrun{18.19/0.22} & \oursrun{8.46/0.17} & \oursrun{3.35/0.12} & \oursrun{3.77/0.13} & \oursrun{9.40/0.14} \\
        \cmidrule{2-9}
         & \textbf{\ourmethod} + ULF-Loc fine &  & \bestAB{7.43}/\bestAB{0.04} & 14.84/0.16 & 10.47/0.19 & 2.35/0.12 & 3.15/0.10 & 7.65/0.12 \\
         & \textbf{\ourmethod} + STDLoc fine &  & 8.58/\bestAB{0.04} & 11.77/\bestAB{0.12} & 8.02/\bestAB{0.15} & \bestAB{2.11}/\bestAB{0.10} & \bestAB{2.88}/\bestAB{0.08} & \bestAB{6.67}/\bestAB{0.10} \\
         & \textbf{\ourmethod} + SplatHLoc fine &  & 8.17/0.05 & 14.96/0.15 & 8.12/\bestAB{0.15} & 2.70/0.11 & 3.37/0.10 & 7.47/0.11 \\
        \bottomrule
    \end{tabular}}
    \caption{\textbf{Cambridge Landmarks.} Median translation / rotation error (cm/$^\circ$), original ground truth~\cite{kendall2015posenet}. Src.: Source of the results; pub. = published number, source in \cref{tab:provsrc}; ours, in gray = our run of the official code; --: not published. $^\dagger$: four scenes, without Court. The fine stages of the last three rows start from the pose estimated by \ourmethod. Best per stage group highlighted.}
    \label{tab:cambridge}
\end{table*}

\begin{table*}[t]
    \def\oursrun#1{\textcolor{black!55}{#1}}  %
    \centering
    \footnotesize
    \renewcommand{\arraystretch}{0.85}
    \setlength{\tabcolsep}{2.5pt}
    \resizebox{\linewidth}{!}{%
    \begin{tabular}{@{}llc cc ccc @{\hspace{10pt}} llc cc ccc@{}}
        \toprule
        & & & & & \multicolumn{3}{c}{Recall (\%)} & & & & & & \multicolumn{3}{c}{Recall (\%)} \\
        \cmidrule(lr){6-8}\cmidrule(l){14-16}
        Scene & Method & Src. & Median & Mean & 5\,cm, 5$^\circ$ & 2\,cm, 2$^\circ$ & 1\,cm, 1$^\circ$ & Scene & Method & Src. & Median & Mean & 5\,cm, 5$^\circ$ & 2\,cm, 2$^\circ$ & 1\,cm, 1$^\circ$ \\
        \midrule
        \multirow{14}{*}{Chess} & STDLoc$_{\text{coarse}}$ & pub. & 1.0/0.21 & -- & -- & -- & -- & \multirow{14}{*}{Pumpkin} & STDLoc$_{\text{coarse}}$ & pub. & 1.2/0.22 & -- & -- & -- & -- \\
         &  & \oursrun{ours} & \oursrun{0.66/0.21} & \oursrun{0.72/0.24} & \oursrun{\textbf{100.0}} & \oursrun{98.7} & \oursrun{81.3} &  &  & \oursrun{ours} & \oursrun{1.09/0.20} & \oursrun{1.22/\underline{0.25}} & \oursrun{\underline{99.9}} & \oursrun{88.1} & \oursrun{43.8} \\
         & SplatHLoc$_{\text{coarse}}$ & pub. & 1.14/0.36 & -- & -- & -- & -- &  & SplatHLoc$_{\text{coarse}}$ & pub. & 2.67/0.53 & -- & -- & -- & -- \\
         &  & \oursrun{ours} & \oursrun{1.30/0.36} & \oursrun{1.85/0.50} & \oursrun{\underline{94.7}} & \oursrun{68.2} & \oursrun{38.6} &  &  & \oursrun{ours} & \oursrun{2.38/0.46} & \oursrun{4.18/0.98} & \oursrun{77.8} & \oursrun{44.0} & \oursrun{14.8} \\
         & ULF-Loc$_{\text{coarse}}$ & \oursrun{ours} & \oursrun{0.74/0.19} & \oursrun{0.79/0.22} & \oursrun{\textbf{100.0}} & \oursrun{99.3} & \oursrun{77.1} &  & ULF-Loc$_{\text{coarse}}$ & \oursrun{ours} & \oursrun{1.04/0.26} & \oursrun{1.13/0.30} & \oursrun{\textbf{100.0}} & \oursrun{\underline{94.7}} & \oursrun{47.1} \\
         & SplitGS-Loc & pub. & 0.7/0.16 & -- & -- & -- & -- &  & SplitGS-Loc & pub. & 1.4/0.25 & -- & -- & -- & -- \\
         &  & \oursrun{ours} & \oursrun{0.43/0.16} & \oursrun{0.50/0.18} & \oursrun{\textbf{100.0}} & \oursrun{99.4} & \oursrun{93.8} &  &  & \oursrun{ours} & \oursrun{1.20/0.24} & \oursrun{1.31/0.28} & \oursrun{\textbf{100.0}} & \oursrun{87.6} & \oursrun{35.2} \\
        \cmidrule(lr){2-8}\cmidrule(l){10-16}
         & STDLoc$_{\text{fine}}$ & pub. & 0.46/0.15 & -- & -- & -- & -- &  & STDLoc$_{\text{fine}}$ & pub. & 0.93/0.21 & -- & -- & -- & -- \\
         &  & \oursrun{ours} & \oursrun{0.42/0.13} & \oursrun{0.69/0.22} & \oursrun{\textbf{100.0}} & \oursrun{99.5} & \oursrun{93.5} &  &  & \oursrun{ours} & \oursrun{1.09/0.20} & \oursrun{1.36/0.26} & \oursrun{98.4} & \oursrun{84.2} & \oursrun{43.5} \\
         & SplatHLoc$_{\text{fine}}$ & pub. & \underline{0.28}/\underline{0.09} & -- & -- & -- & -- &  & SplatHLoc$_{\text{fine}}$ & pub. & \underline{0.70}/\underline{0.15} & -- & -- & -- & -- \\
         &  & \oursrun{ours} & \oursrun{\textbf{0.21}/\textbf{0.07}} & \oursrun{\textbf{0.27}/\textbf{0.08}} & \oursrun{\textbf{100.0}} & \oursrun{\underline{99.8}} & \oursrun{\textbf{98.4}} &  &  & \oursrun{ours} & \oursrun{\textbf{0.55}/\textbf{0.12}} & \oursrun{\textbf{0.71}/\textbf{0.16}} & \oursrun{\textbf{100.0}} & \oursrun{\textbf{96.5}} & \oursrun{\textbf{82.2}} \\
         & ULF-Loc$_{\text{fine}}$ & pub. & 0.42/0.11 & -- & -- & -- & -- &  & ULF-Loc$_{\text{fine}}$ & pub. & 0.92/0.18 & -- & -- & -- & -- \\
         &  & \oursrun{ours} & \oursrun{0.45/0.14} & \oursrun{0.50/0.16} & \oursrun{\textbf{100.0}} & \oursrun{\underline{99.8}} & \oursrun{96.5} &  &  & \oursrun{ours} & \oursrun{0.80/0.21} & \oursrun{\underline{0.91}/\underline{0.25}} & \oursrun{\textbf{100.0}} & \oursrun{\textbf{96.5}} & \oursrun{\underline{65.6}} \\
        \cmidrule(lr){2-8}\cmidrule(l){10-16}
         & \cellcolor{keylocrow}\textbf{\ourmethod} & \cellcolor{keylocrow} & \cellcolor{keylocrow}\underline{0.28}/\underline{0.09} & \cellcolor{keylocrow}\underline{0.34}/\underline{0.11} & \cellcolor{keylocrow}\textbf{100.0} & \cellcolor{keylocrow}\textbf{99.9} & \cellcolor{keylocrow}\underline{97.4} &  & \cellcolor{keylocrow}\textbf{\ourmethod} & \cellcolor{keylocrow} & \cellcolor{keylocrow}0.79/0.19 & \cellcolor{keylocrow}1.14/0.31 & \cellcolor{keylocrow}97.7 & \cellcolor{keylocrow}88.8 & \cellcolor{keylocrow}65.1 \\
        \cmidrule(r){1-8}\cmidrule(l){9-16}
        \multirow{14}{*}{Fire} & STDLoc$_{\text{coarse}}$ & pub. & 0.9/0.30 & -- & -- & -- & -- & \multirow{14}{*}{RedKitchen} & STDLoc$_{\text{coarse}}$ & pub. & 1.4/0.23 & -- & -- & -- & -- \\
         &  & \oursrun{ours} & \oursrun{0.76/0.33} & \oursrun{0.95/0.40} & \oursrun{\textbf{100.0}} & \oursrun{91.8} & \oursrun{63.9} &  &  & \oursrun{ours} & \oursrun{1.28/0.31} & \oursrun{2.30/0.63} & \oursrun{98.5} & \oursrun{80.7} & \oursrun{32.5} \\
         & SplatHLoc$_{\text{coarse}}$ & pub. & 1.50/0.53 & -- & -- & -- & -- &  & SplatHLoc$_{\text{coarse}}$ & pub. & 2.51/0.57 & -- & -- & -- & -- \\
         &  & \oursrun{ours} & \oursrun{1.76/0.63} & \oursrun{2.93/0.85} & \oursrun{83.7} & \oursrun{57.0} & \oursrun{20.7} &  &  & \oursrun{ours} & \oursrun{2.82/0.60} & \oursrun{10.72/4.20} & \oursrun{70.8} & \oursrun{39.4} & \oursrun{17.7} \\
         & ULF-Loc$_{\text{coarse}}$ & \oursrun{ours} & \oursrun{0.87/0.37} & \oursrun{1.49/0.95} & \oursrun{99.6} & \oursrun{92.3} & \oursrun{59.3} &  & ULF-Loc$_{\text{coarse}}$ & \oursrun{ours} & \oursrun{0.89/0.25} & \oursrun{1.10/0.33} & \oursrun{99.4} & \oursrun{89.5} & \oursrun{56.7} \\
         & SplitGS-Loc & pub. & 0.7/0.29 & -- & -- & -- & -- &  & SplitGS-Loc & pub. & 1.0/0.18 & -- & -- & -- & -- \\
         &  & \oursrun{ours} & \oursrun{0.68/0.31} & \oursrun{0.86/0.44} & \oursrun{\textbf{100.0}} & \oursrun{96.9} & \oursrun{75.3} &  &  & \oursrun{ours} & \oursrun{1.12/0.29} & \oursrun{1.19/0.33} & \oursrun{\underline{99.9}} & \oursrun{93.4} & \oursrun{40.4} \\
        \cmidrule(lr){2-8}\cmidrule(l){10-16}
         & STDLoc$_{\text{fine}}$ & pub. & 0.57/0.24 & -- & -- & -- & -- &  & STDLoc$_{\text{fine}}$ & pub. & 0.63/0.19 & -- & -- & -- & -- \\
         &  & \oursrun{ours} & \oursrun{0.54/0.25} & \oursrun{0.65/0.29} & \oursrun{\textbf{100.0}} & \oursrun{\underline{97.4}} & \oursrun{83.8} &  &  & \oursrun{ours} & \oursrun{0.98/0.22} & \oursrun{1.70/0.49} & \oursrun{99.8} & \oursrun{95.4} & \oursrun{52.1} \\
         & SplatHLoc$_{\text{fine}}$ & pub. & \underline{0.44}/\underline{0.19} & -- & -- & -- & -- &  & SplatHLoc$_{\text{fine}}$ & pub. & 0.49/0.12 & -- & -- & -- & -- \\
         &  & \oursrun{ours} & \oursrun{\textbf{0.35}/\textbf{0.15}} & \oursrun{\textbf{0.47}/\textbf{0.18}} & \oursrun{\textbf{100.0}} & \oursrun{\textbf{99.7}} & \oursrun{\textbf{90.0}} &  &  & \oursrun{ours} & \oursrun{\textbf{0.34}/\textbf{0.09}} & \oursrun{6.83/3.45} & \oursrun{98.1} & \oursrun{97.5} & \oursrun{\textbf{92.4}} \\
         & ULF-Loc$_{\text{fine}}$ & pub. & \underline{0.44}/\underline{0.19} & -- & -- & -- & -- &  & ULF-Loc$_{\text{fine}}$ & pub. & 0.65/0.13 & -- & -- & -- & -- \\
         &  & \oursrun{ours} & \oursrun{0.51/0.25} & \oursrun{1.11/0.81} & \oursrun{\underline{99.7}} & \oursrun{96.5} & \oursrun{\underline{84.8}} &  &  & \oursrun{ours} & \oursrun{0.54/0.19} & \oursrun{\underline{0.65}/\underline{0.22}} & \oursrun{\textbf{100.0}} & \oursrun{\underline{98.7}} & \oursrun{82.8} \\
        \cmidrule(lr){2-8}\cmidrule(l){10-16}
         & \cellcolor{keylocrow}\textbf{\ourmethod} & \cellcolor{keylocrow} & \cellcolor{keylocrow}0.49/0.22 & \cellcolor{keylocrow}\underline{0.64}/\underline{0.26} & \cellcolor{keylocrow}\textbf{100.0} & \cellcolor{keylocrow}96.9 & \cellcolor{keylocrow}83.9 &  & \cellcolor{keylocrow}\textbf{\ourmethod} & \cellcolor{keylocrow} & \cellcolor{keylocrow}\underline{0.39}/\underline{0.11} & \cellcolor{keylocrow}\textbf{0.50}/\textbf{0.15} & \cellcolor{keylocrow}\textbf{100.0} & \cellcolor{keylocrow}\textbf{99.3} & \cellcolor{keylocrow}\underline{91.5} \\
        \cmidrule(r){1-8}\cmidrule(l){9-16}
        \multirow{14}{*}{Heads} & STDLoc$_{\text{coarse}}$ & pub. & 0.6/0.30 & -- & -- & -- & -- & \multirow{14}{*}{Stairs} & STDLoc$_{\text{coarse}}$ & pub. & 2.7/0.71 & -- & -- & -- & -- \\
         &  & \oursrun{ours} & \oursrun{0.48/0.29} & \oursrun{0.72/0.43} & \oursrun{\underline{99.8}} & \oursrun{94.5} & \oursrun{82.8} &  &  & \oursrun{ours} & \oursrun{2.10/0.61} & \oursrun{3.23/0.88} & \oursrun{87.6} & \oursrun{47.5} & \oursrun{14.4} \\
         & SplatHLoc$_{\text{coarse}}$ & pub. & 0.98/0.69 & -- & -- & -- & -- &  & SplatHLoc$_{\text{coarse}}$ & pub. & 4.40/1.14 & -- & -- & -- & -- \\
         &  & \oursrun{ours} & \oursrun{1.02/0.64} & \oursrun{2.20/1.42} & \oursrun{90.2} & \oursrun{70.0} & \oursrun{47.2} &  &  & \oursrun{ours} & \oursrun{5.26/1.25} & \oursrun{9.21/1.46} & \oursrun{46.2} & \oursrun{5.9} & \oursrun{0.3} \\
         & ULF-Loc$_{\text{coarse}}$ & \oursrun{ours} & \oursrun{0.61/0.33} & \oursrun{0.78/0.44} & \oursrun{\textbf{100.0}} & \oursrun{93.6} & \oursrun{84.1} &  & ULF-Loc$_{\text{coarse}}$ & \oursrun{ours} & \oursrun{1.89/0.62} & \oursrun{4.60/0.96} & \oursrun{88.0} & \oursrun{53.5} & \oursrun{16.7} \\
         & SplitGS-Loc & pub. & 0.6/0.26 & -- & -- & -- & -- &  & SplitGS-Loc & pub. & 1.6/0.47 & -- & -- & -- & -- \\
         &  & \oursrun{ours} & \oursrun{0.40/0.22} & \oursrun{0.59/\underline{0.34}} & \oursrun{\textbf{100.0}} & \oursrun{95.4} & \oursrun{90.2} &  &  & \oursrun{ours} & \oursrun{1.47/0.46} & \oursrun{2.06/0.60} & \oursrun{94.9} & \oursrun{66.0} & \oursrun{28.1} \\
        \cmidrule(lr){2-8}\cmidrule(l){10-16}
         & STDLoc$_{\text{fine}}$ & pub. & 0.45/0.26 & -- & -- & -- & -- &  & STDLoc$_{\text{fine}}$ & pub. & 1.42/0.41 & -- & -- & -- & -- \\
         &  & \oursrun{ours} & \oursrun{0.37/0.24} & \oursrun{0.56/\underline{0.34}} & \oursrun{\underline{99.8}} & \oursrun{\textbf{97.6}} & \oursrun{85.5} &  &  & \oursrun{ours} & \oursrun{1.34/0.39} & \oursrun{\textbf{1.47}/\textbf{0.43}} & \oursrun{\textbf{98.9}} & \oursrun{\textbf{83.4}} & \oursrun{32.2} \\
         & SplatHLoc$_{\text{fine}}$ & pub. & \textbf{0.29}/\textbf{0.18} & -- & -- & -- & -- &  & SplatHLoc$_{\text{fine}}$ & pub. & \underline{1.03}/\textbf{0.30} & -- & -- & -- & -- \\
         &  & \oursrun{ours} & \oursrun{\textbf{0.29}/\underline{0.19}} & \oursrun{\underline{0.53}/\textbf{0.30}} & \oursrun{99.2} & \oursrun{94.8} & \oursrun{\underline{91.3}} &  &  & \oursrun{ours} & \oursrun{\textbf{0.95}/\textbf{0.30}} & \oursrun{4.24/0.47} & \oursrun{88.7} & \oursrun{\underline{74.6}} & \oursrun{\textbf{51.9}} \\
         & ULF-Loc$_{\text{fine}}$ & pub. & 0.36/0.21 & -- & -- & -- & -- &  & ULF-Loc$_{\text{fine}}$ & pub. & 1.38/\underline{0.36} & -- & -- & -- & -- \\
         &  & \oursrun{ours} & \oursrun{0.40/0.26} & \oursrun{0.77/0.65} & \oursrun{97.6} & \oursrun{\underline{95.5}} & \oursrun{91.2} &  &  & \oursrun{ours} & \oursrun{1.53/0.51} & \oursrun{3.99/0.80} & \oursrun{89.9} & \oursrun{65.6} & \oursrun{26.5} \\
        \cmidrule(lr){2-8}\cmidrule(l){10-16}
         & \cellcolor{keylocrow}\textbf{\ourmethod} & \cellcolor{keylocrow} & \cellcolor{keylocrow}\underline{0.31}/0.20 & \cellcolor{keylocrow}\textbf{0.50}/\textbf{0.30} & \cellcolor{keylocrow}\textbf{100.0} & \cellcolor{keylocrow}95.2 & \cellcolor{keylocrow}\textbf{93.1} &  & \cellcolor{keylocrow}\textbf{\ourmethod} & \cellcolor{keylocrow} & \cellcolor{keylocrow}1.33/0.38 & \cellcolor{keylocrow}\underline{1.68}/\underline{0.46} & \cellcolor{keylocrow}\underline{97.9} & \cellcolor{keylocrow}69.3 & \cellcolor{keylocrow}\underline{37.5} \\
        \cmidrule(r){1-8}
        \multirow{14}{*}{Office} & STDLoc$_{\text{coarse}}$ & pub. & 1.4/0.30 & -- & -- & -- & -- &  &  &  &  &  &  &  &  \\
         &  & \oursrun{ours} & \oursrun{1.30/0.34} & \oursrun{1.55/0.42} & \oursrun{98.0} & \oursrun{81.3} & \oursrun{30.4} &  &  &  &  &  &  &  &  \\
         & SplatHLoc$_{\text{coarse}}$ & pub. & 3.33/0.66 & -- & -- & -- & -- &  &  &  &  &  &  &  &  \\
         &  & \oursrun{ours} & \oursrun{3.52/0.66} & \oursrun{5.89/1.06} & \oursrun{63.1} & \oursrun{32.0} & \oursrun{12.2} &  &  &  &  &  &  &  &  \\
         & ULF-Loc$_{\text{coarse}}$ & \oursrun{ours} & \oursrun{0.94/0.30} & \oursrun{1.15/0.38} & \oursrun{99.2} & \oursrun{90.3} & \oursrun{54.4} &  &  &  &  &  &  &  &  \\
         & SplitGS-Loc & pub. & 1.2/0.25 & -- & -- & -- & -- &  &  &  &  &  &  &  &  \\
         &  & \oursrun{ours} & \oursrun{1.01/0.28} & \oursrun{1.23/0.34} & \oursrun{98.7} & \oursrun{90.0} & \oursrun{49.2} &  &  &  &  &  &  &  &  \\
        \cmidrule(lr){2-8}
         & STDLoc$_{\text{fine}}$ & pub. & 0.86/0.24 & -- & -- & -- & -- &  &  &  &  &  &  &  &  \\
         &  & \oursrun{ours} & \oursrun{1.10/0.27} & \oursrun{1.30/0.31} & \oursrun{99.0} & \oursrun{88.2} & \oursrun{41.4} &  &  &  &  &  &  &  &  \\
         & SplatHLoc$_{\text{fine}}$ & pub. & 0.62/0.18 & -- & -- & -- & -- &  &  &  &  &  &  &  &  \\
         &  & \oursrun{ours} & \oursrun{\textbf{0.53}/\textbf{0.15}} & \oursrun{0.88/\underline{0.23}} & \oursrun{98.3} & \oursrun{\underline{94.1}} & \oursrun{\textbf{80.1}} &  &  &  &  &  &  &  &  \\
         & ULF-Loc$_{\text{fine}}$ & pub. & 0.73/0.20 & -- & -- & -- & -- &  &  &  &  &  &  &  &  \\
         &  & \oursrun{ours} & \oursrun{0.64/0.23} & \oursrun{\underline{0.86}/0.30} & \oursrun{\underline{99.5}} & \oursrun{93.7} & \oursrun{74.6} &  &  &  &  &  &  &  &  \\
        \cmidrule(lr){2-8}
         & \cellcolor{keylocrow}\textbf{\ourmethod} & \cellcolor{keylocrow} & \cellcolor{keylocrow}\underline{0.56}/\underline{0.17} & \cellcolor{keylocrow}\textbf{0.78}/\textbf{0.22} & \cellcolor{keylocrow}\textbf{99.6} & \cellcolor{keylocrow}\textbf{94.4} & \cellcolor{keylocrow}\underline{78.3} &  &  &  &  &  &  &  &  \\
        \bottomrule
    \end{tabular}}
    \caption{\textbf{Per-scene results on 7-Scenes} for the methods evaluated in \cref{tab:stagea}. Median and Mean: translation / rotation error (cm/$^\circ$). Src.: Source of the results; pub. = published number; ours, in gray = our run of the official code; --: not published. STDLoc$_{\text{coarse}}$: from~\cite{lee2026disambiguating}. \textbf{Best} and \underline{second best} per scene are highlighted.}
    \label{tab:ps7scenes}
\end{table*}

\begin{table*}[t]
    \def\oursrun#1{\textcolor{black!55}{#1}}  %
    \centering
    \footnotesize
    \renewcommand{\arraystretch}{0.85}
    \setlength{\tabcolsep}{2.5pt}
    \resizebox{\linewidth}{!}{%
    \begin{tabular}{@{}llc cc ccc @{\hspace{10pt}} llc cc ccc@{}}
        \toprule
        & & & & & \multicolumn{3}{c}{Recall (\%)} & & & & & & \multicolumn{3}{c}{Recall (\%)} \\
        \cmidrule(lr){6-8}\cmidrule(l){14-16}
        Scene & Method & Src. & Median & Mean & 50\,cm, 5$^\circ$ & 15\,cm, 5$^\circ$ & 10\,cm, 5$^\circ$ & Scene & Method & Src. & Median & Mean & 50\,cm, 5$^\circ$ & 15\,cm, 5$^\circ$ & 10\,cm, 5$^\circ$ \\
        \midrule
        \multirow{13}{*}{Court} & STDLoc$_{\text{coarse}}$ & \oursrun{ours} & \oursrun{13.14/0.08} & \oursrun{72.6/0.52} & \oursrun{82.9} & \oursrun{55.1} & \oursrun{40.5} & \multirow{13}{*}{Shop} & STDLoc$_{\text{coarse}}$ & \oursrun{ours} & \oursrun{3.34/0.16} & \oursrun{5.3/\underline{0.25}} & \oursrun{\textbf{99.0}} & \oursrun{\textbf{97.1}} & \oursrun{93.2} \\
         & SplatHLoc$_{\text{coarse}}$ & pub. & 31/0.15 & -- & -- & -- & -- &  & SplatHLoc$_{\text{coarse}}$ & pub. & 6/0.19 & -- & -- & -- & -- \\
         &  & \oursrun{ours} & \oursrun{29.07/0.14} & \oursrun{176.2/1.15} & \oursrun{60.1} & \oursrun{29.2} & \oursrun{17.8} &  &  & \oursrun{ours} & \oursrun{5.90/0.18} & \oursrun{28.9/1.20} & \oursrun{86.4} & \oursrun{77.7} & \oursrun{72.8} \\
         & ULF-Loc$_{\text{coarse}}$ & \oursrun{ours} & \oursrun{18.27/0.10} & \oursrun{71.0/0.51} & \oursrun{78.9} & \oursrun{41.3} & \oursrun{24.2} &  & ULF-Loc$_{\text{coarse}}$ & \oursrun{ours} & \oursrun{3.95/0.20} & \oursrun{6.8/0.33} & \oursrun{\underline{98.1}} & \oursrun{91.3} & \oursrun{86.4} \\
         & SplitGS-Loc & pub. & 9.3/0.06 & -- & -- & -- & -- &  & SplitGS-Loc & pub. & 2.5/0.12 & -- & -- & -- & -- \\
         &  & \oursrun{ours} & \oursrun{9.33/0.06} & \oursrun{\underline{36.4}/\underline{0.21}} & \oursrun{\textbf{92.8}} & \oursrun{\underline{66.4}} & \oursrun{\underline{52.5}} &  &  & \oursrun{ours} & \oursrun{2.76/\underline{0.11}} & \oursrun{\underline{4.6}/\textbf{0.21}} & \oursrun{\textbf{99.0}} & \oursrun{\underline{96.1}} & \oursrun{\underline{94.2}} \\
        \cmidrule(lr){2-8}\cmidrule(l){10-16}
         & STDLoc$_{\text{fine}}$ & pub. & 15.7/0.06 & -- & -- & -- & -- &  & STDLoc$_{\text{fine}}$ & pub. & 3.0/0.13 & -- & -- & -- & -- \\
         &  & \oursrun{ours} & \oursrun{11.04/\underline{0.05}} & \oursrun{67.4/0.80} & \oursrun{84.9} & \oursrun{60.3} & \oursrun{46.7} &  &  & \oursrun{ours} & \oursrun{\underline{2.35}/\underline{0.11}} & \oursrun{16.9/1.39} & \oursrun{97.1} & \oursrun{\underline{96.1}} & \oursrun{\textbf{95.1}} \\
         & SplatHLoc$_{\text{fine}}$ & pub. & 14/0.07 & -- & -- & -- & -- &  & SplatHLoc$_{\text{fine}}$ & pub. & 3/0.12 & -- & -- & -- & -- \\
         &  & \oursrun{ours} & \oursrun{13.24/0.07} & \oursrun{124.0/0.92} & \oursrun{71.2} & \oursrun{53.0} & \oursrun{41.3} &  &  & \oursrun{ours} & \oursrun{3.35/0.12} & \oursrun{17.6/0.76} & \oursrun{94.2} & \oursrun{85.4} & \oursrun{83.5} \\
         & ULF-Loc$_{\text{fine}}$ & pub. & \textbf{7.49}/\textbf{0.04} & -- & -- & -- & -- &  & ULF-Loc$_{\text{fine}}$ & pub. & 2.83/0.14 & -- & -- & -- & -- \\
         &  & \oursrun{ours} & \oursrun{12.33/0.07} & \oursrun{58.2/0.42} & \oursrun{86.1} & \oursrun{56.7} & \oursrun{40.9} &  &  & \oursrun{ours} & \oursrun{2.54/0.13} & \oursrun{5.4/\underline{0.25}} & \oursrun{\underline{98.1}} & \oursrun{93.2} & \oursrun{89.3} \\
        \cmidrule(lr){2-8}\cmidrule(l){10-16}
         & \cellcolor{keylocrow}\textbf{\ourmethod} & \cellcolor{keylocrow} & \cellcolor{keylocrow}\underline{7.81}/\textbf{0.04} & \cellcolor{keylocrow}\textbf{21.4}/\textbf{0.14} & \cellcolor{keylocrow}\underline{92.2} & \cellcolor{keylocrow}\textbf{74.1} & \cellcolor{keylocrow}\textbf{61.7} &  & \cellcolor{keylocrow}\textbf{\ourmethod} & \cellcolor{keylocrow} & \cellcolor{keylocrow}\textbf{2.06}/\textbf{0.09} & \cellcolor{keylocrow}\textbf{4.5}/\textbf{0.21} & \cellcolor{keylocrow}\underline{98.1} & \cellcolor{keylocrow}95.1 & \cellcolor{keylocrow}93.2 \\
        \cmidrule(r){1-8}\cmidrule(l){9-16}
        \multirow{13}{*}{College} & STDLoc$_{\text{coarse}}$ & \oursrun{ours} & \oursrun{14.89/0.17} & \oursrun{19.9/0.21} & \oursrun{96.8} & \oursrun{50.7} & \oursrun{21.3} & \multirow{13}{*}{Church} & STDLoc$_{\text{coarse}}$ & \oursrun{ours} & \oursrun{5.30/0.16} & \oursrun{10.5/0.24} & \oursrun{99.2} & \oursrun{92.6} & \oursrun{82.1} \\
         & SplatHLoc$_{\text{coarse}}$ & pub. & 19/0.26 & -- & -- & -- & -- &  & SplatHLoc$_{\text{coarse}}$ & pub. & 6/0.21 & -- & -- & -- & -- \\
         &  & \oursrun{ours} & \oursrun{19.81/0.29} & \oursrun{29.1/0.37} & \oursrun{83.7} & \oursrun{37.0} & \oursrun{18.7} &  &  & \oursrun{ours} & \oursrun{6.74/0.20} & \oursrun{14.5/0.37} & \oursrun{96.8} & \oursrun{76.4} & \oursrun{64.3} \\
         & ULF-Loc$_{\text{coarse}}$ & \oursrun{ours} & \oursrun{17.27/0.17} & \oursrun{42.1/0.51} & \oursrun{93.6} & \oursrun{43.1} & \oursrun{22.7} &  & ULF-Loc$_{\text{coarse}}$ & \oursrun{ours} & \oursrun{8.29/0.25} & \oursrun{813.9/12.79} & \oursrun{82.8} & \oursrun{71.5} & \oursrun{56.4} \\
         & SplitGS-Loc & pub. & \underline{14.1}/0.17 & -- & -- & -- & -- &  & SplitGS-Loc & pub. & 3.8/0.13 & -- & -- & -- & -- \\
         &  & \oursrun{ours} & \oursrun{14.20/\underline{0.15}} & \oursrun{19.8/\underline{0.20}} & \oursrun{96.8} & \oursrun{52.5} & \oursrun{16.6} &  &  & \oursrun{ours} & \oursrun{3.87/0.13} & \oursrun{\underline{7.5}/\underline{0.19}} & \oursrun{\underline{99.4}} & \oursrun{\underline{94.7}} & \oursrun{\textbf{89.2}} \\
        \cmidrule(lr){2-8}\cmidrule(l){10-16}
         & STDLoc$_{\text{fine}}$ & pub. & 15.0/0.17 & -- & -- & -- & -- &  & STDLoc$_{\text{fine}}$ & pub. & 4.7/0.14 & -- & -- & -- & -- \\
         &  & \oursrun{ours} & \oursrun{14.73/\underline{0.15}} & \oursrun{\underline{19.5}/0.23} & \oursrun{\underline{97.4}} & \oursrun{\underline{53.1}} & \oursrun{22.4} &  &  & \oursrun{ours} & \oursrun{3.70/\underline{0.12}} & \oursrun{15.2/0.49} & \oursrun{99.2} & \oursrun{\underline{94.7}} & \oursrun{88.3} \\
         & SplatHLoc$_{\text{fine}}$ & pub. & 17/0.21 & -- & -- & -- & -- &  & SplatHLoc$_{\text{fine}}$ & pub. & 4/\underline{0.12} & -- & -- & -- & -- \\
         &  & \oursrun{ours} & \oursrun{18.19/0.22} & \oursrun{24.0/0.27} & \oursrun{91.5} & \oursrun{38.2} & \oursrun{19.2} &  &  & \oursrun{ours} & \oursrun{3.77/0.13} & \oursrun{8.1/\underline{0.19}} & \oursrun{\underline{99.4}} & \oursrun{93.2} & \oursrun{87.5} \\
         & ULF-Loc$_{\text{fine}}$ & pub. & 17.03/0.19 & -- & -- & -- & -- &  & ULF-Loc$_{\text{fine}}$ & pub. & \underline{3.65}/\textbf{0.11} & -- & -- & -- & -- \\
         &  & \oursrun{ours} & \oursrun{16.59/0.17} & \oursrun{52.5/0.53} & \oursrun{94.8} & \oursrun{42.9} & \oursrun{\underline{23.6}} &  &  & \oursrun{ours} & \oursrun{4.10/\underline{0.12}} & \oursrun{799.3/12.16} & \oursrun{87.9} & \oursrun{83.6} & \oursrun{78.7} \\
        \cmidrule(lr){2-8}\cmidrule(l){10-16}
         & \cellcolor{keylocrow}\textbf{\ourmethod} & \cellcolor{keylocrow} & \cellcolor{keylocrow}\textbf{7.07}/\textbf{0.11} & \cellcolor{keylocrow}\textbf{9.3}/\textbf{0.13} & \cellcolor{keylocrow}\textbf{99.1} & \cellcolor{keylocrow}\textbf{85.4} & \cellcolor{keylocrow}\textbf{69.7} &  & \cellcolor{keylocrow}\textbf{\ourmethod} & \cellcolor{keylocrow} & \cellcolor{keylocrow}\textbf{3.14}/\textbf{0.11} & \cellcolor{keylocrow}\textbf{6.5}/\textbf{0.16} & \cellcolor{keylocrow}\textbf{99.8} & \cellcolor{keylocrow}\textbf{95.1} & \cellcolor{keylocrow}\underline{88.7} \\
        \cmidrule(r){1-8}
        \multirow{13}{*}{Hospital} & STDLoc$_{\text{coarse}}$ & \oursrun{ours} & \oursrun{16.93/0.32} & \oursrun{28.7/0.45} & \oursrun{85.2} & \oursrun{43.4} & \oursrun{25.8} &  &  &  &  &  &  &  &  \\
         & SplatHLoc$_{\text{coarse}}$ & pub. & 24/0.44 & -- & -- & -- & -- &  &  &  &  &  &  &  &  \\
         &  & \oursrun{ours} & \oursrun{22.73/0.44} & \oursrun{42.3/0.67} & \oursrun{79.1} & \oursrun{34.6} & \oursrun{25.8} &  &  &  &  &  &  &  &  \\
         & ULF-Loc$_{\text{coarse}}$ & \oursrun{ours} & \oursrun{16.63/0.31} & \oursrun{28.3/0.44} & \oursrun{85.7} & \oursrun{44.5} & \oursrun{30.2} &  &  &  &  &  &  &  &  \\
         & SplitGS-Loc & pub. & 13.8/0.29 & -- & -- & -- & -- &  &  &  &  &  &  &  &  \\
         &  & \oursrun{ours} & \oursrun{16.74/0.30} & \oursrun{30.1/0.48} & \oursrun{83.5} & \oursrun{48.4} & \oursrun{37.4} &  &  &  &  &  &  &  &  \\
        \cmidrule(lr){2-8}
         & STDLoc$_{\text{fine}}$ & pub. & 11.9/0.21 & -- & -- & -- & -- &  &  &  &  &  &  &  &  \\
         &  & \oursrun{ours} & \oursrun{11.39/0.19} & \oursrun{20.2/\underline{0.32}} & \oursrun{91.8} & \oursrun{61.0} & \oursrun{47.3} &  &  &  &  &  &  &  &  \\
         & SplatHLoc$_{\text{fine}}$ & pub. & \textbf{8}/\textbf{0.15} & -- & -- & -- & -- &  &  &  &  &  &  &  &  \\
         &  & \oursrun{ours} & \oursrun{\underline{8.46}/\underline{0.17}} & \oursrun{39.5/0.47} & \oursrun{\textbf{94.5}} & \oursrun{\textbf{66.5}} & \oursrun{\textbf{54.9}} &  &  &  &  &  &  &  &  \\
         & ULF-Loc$_{\text{fine}}$ & pub. & 10.26/0.19 & -- & -- & -- & -- &  &  &  &  &  &  &  &  \\
         &  & \oursrun{ours} & \oursrun{10.62/0.20} & \oursrun{\textbf{19.4}/\textbf{0.30}} & \oursrun{\underline{93.4}} & \oursrun{\underline{61.5}} & \oursrun{46.2} &  &  &  &  &  &  &  &  \\
        \cmidrule(lr){2-8}
         & \cellcolor{keylocrow}\textbf{\ourmethod} & \cellcolor{keylocrow} & \cellcolor{keylocrow}10.85/0.21 & \cellcolor{keylocrow}\underline{20.0}/\underline{0.32} & \cellcolor{keylocrow}91.8 & \cellcolor{keylocrow}57.1 & \cellcolor{keylocrow}\underline{47.8} &  &  &  &  &  &  &  &  \\
        \bottomrule
    \end{tabular}}
    \caption{\textbf{Per-scene results on Cambridge Landmarks} for the methods evaluated in \cref{tab:stagea}. Median and Mean: translation / rotation error (cm/$^\circ$). Src.: Source of the results; pub. = published number; ours, in gray = our run of the official code; --: not published. \textbf{Best} and \underline{second best} per scene are highlighted.}
    \label{tab:pscambridge}
\end{table*}

\begin{table*}[t]
    \def\oursrun#1{\textcolor{black!55}{#1}}  %
    \centering
    \footnotesize
    \renewcommand{\arraystretch}{0.85}
    \setlength{\tabcolsep}{2.5pt}
    \resizebox{\linewidth}{!}{%
    \begin{tabular}{@{}llc cc ccc @{\hspace{10pt}} llc cc ccc@{}}
        \toprule
        & & & & & \multicolumn{3}{c}{Recall (\%)} & & & & & & \multicolumn{3}{c}{Recall (\%)} \\
        \cmidrule(lr){6-8}\cmidrule(l){14-16}
        Scene & Method & Src. & Median & Mean & 5\,cm, 5$^\circ$ & 2\,cm, 2$^\circ$ & 1\,cm, 1$^\circ$ & Scene & Method & Src. & Median & Mean & 5\,cm, 5$^\circ$ & 2\,cm, 2$^\circ$ & 1\,cm, 1$^\circ$ \\
        \midrule
        \multirow{11}{*}{Kitchen-1} & STDLoc$_{\text{coarse}}$ & \oursrun{ours} & \oursrun{0.34/0.20} & \oursrun{0.40/0.23} & \oursrun{\textbf{100.0}} & \oursrun{\textbf{100.0}} & \oursrun{96.9} & \multirow{11}{*}{Gates362} & STDLoc$_{\text{coarse}}$ & \oursrun{ours} & \oursrun{0.42/0.18} & \oursrun{0.46/0.20} & \oursrun{\textbf{100.0}} & \oursrun{\textbf{100.0}} & \oursrun{96.9} \\
         & SplatHLoc$_{\text{coarse}}$ & \oursrun{ours} & \oursrun{0.82/0.32} & \oursrun{1.13/0.45} & \oursrun{\underline{99.4}} & \oursrun{83.8} & \oursrun{60.5} &  & SplatHLoc$_{\text{coarse}}$ & \oursrun{ours} & \oursrun{1.92/0.43} & \oursrun{3.10/0.91} & \oursrun{81.9} & \oursrun{51.8} & \oursrun{24.4} \\
         & ULF-Loc$_{\text{coarse}}$ & \oursrun{ours} & \oursrun{0.39/0.20} & \oursrun{0.43/0.22} & \oursrun{\textbf{100.0}} & \oursrun{\textbf{100.0}} & \oursrun{96.1} &  & ULF-Loc$_{\text{coarse}}$ & \oursrun{ours} & \oursrun{0.25/0.11} & \oursrun{0.30/0.13} & \oursrun{\textbf{100.0}} & \oursrun{\textbf{100.0}} & \oursrun{98.4} \\
         & SplitGS-Loc & \oursrun{ours} & \oursrun{0.27/0.14} & \oursrun{0.32/0.16} & \oursrun{\textbf{100.0}} & \oursrun{\textbf{100.0}} & \oursrun{\underline{99.4}} &  & SplitGS-Loc & \oursrun{ours} & \oursrun{0.32/0.13} & \oursrun{0.37/0.15} & \oursrun{\textbf{100.0}} & \oursrun{\textbf{100.0}} & \oursrun{97.7} \\
        \cmidrule(lr){2-8}\cmidrule(l){10-16}
         & STDLoc$_{\text{fine}}$ & pub. & 0.26/0.17 & -- & -- & -- & -- &  & STDLoc$_{\text{fine}}$ & pub. & 0.40/0.14 & -- & -- & -- & -- \\
         &  & \oursrun{ours} & \oursrun{0.21/0.11} & \oursrun{0.26/\underline{0.14}} & \oursrun{\textbf{100.0}} & \oursrun{\textbf{100.0}} & \oursrun{\underline{99.4}} &  &  & \oursrun{ours} & \oursrun{0.30/0.12} & \oursrun{0.33/0.13} & \oursrun{\textbf{100.0}} & \oursrun{\textbf{100.0}} & \oursrun{\underline{98.7}} \\
         & SplatHLoc$_{\text{fine}}$ & pub. & 0.29/0.18 & -- & -- & \underline{98.3} & -- &  & SplatHLoc$_{\text{fine}}$ & pub. & 0.32/0.13 & -- & -- & \underline{99.7} & -- \\
         &  & \oursrun{ours} & \oursrun{\underline{0.18}/\underline{0.10}} & \oursrun{\underline{0.25}/\underline{0.14}} & \oursrun{\textbf{100.0}} & \oursrun{\textbf{100.0}} & \oursrun{99.2} &  &  & \oursrun{ours} & \oursrun{0.25/0.11} & \oursrun{0.46/0.19} & \oursrun{\underline{99.7}} & \oursrun{96.4} & \oursrun{91.2} \\
         & ULF-Loc$_{\text{fine}}$ & pub. & 0.29/0.19 & -- & -- & -- & -- &  & ULF-Loc$_{\text{fine}}$ & pub. & 0.35/0.14 & -- & -- & -- & -- \\
         &  & \oursrun{ours} & \oursrun{0.26/0.13} & \oursrun{0.31/0.15} & \oursrun{\textbf{100.0}} & \oursrun{\textbf{100.0}} & \oursrun{97.8} &  &  & \oursrun{ours} & \oursrun{\underline{0.19}/\underline{0.09}} & \oursrun{\underline{0.25}/\underline{0.11}} & \oursrun{\textbf{100.0}} & \oursrun{\textbf{100.0}} & \oursrun{\textbf{99.0}} \\
        \cmidrule(lr){2-8}\cmidrule(l){10-16}
         & \cellcolor{keylocrow}\textbf{\ourmethod} & \cellcolor{keylocrow} & \cellcolor{keylocrow}\textbf{0.13}/\textbf{0.07} & \cellcolor{keylocrow}\textbf{0.17}/\textbf{0.09} & \cellcolor{keylocrow}\textbf{100.0} & \cellcolor{keylocrow}\textbf{100.0} & \cellcolor{keylocrow}\textbf{99.7} &  & \cellcolor{keylocrow}\textbf{\ourmethod} & \cellcolor{keylocrow} & \cellcolor{keylocrow}\textbf{0.17}/\textbf{0.07} & \cellcolor{keylocrow}\textbf{0.21}/\textbf{0.09} & \cellcolor{keylocrow}\textbf{100.0} & \cellcolor{keylocrow}\textbf{100.0} & \cellcolor{keylocrow}98.2 \\
        \cmidrule(r){1-8}\cmidrule(l){9-16}
        \multirow{11}{*}{Living-1} & STDLoc$_{\text{coarse}}$ & \oursrun{ours} & \oursrun{0.39/0.17} & \oursrun{0.46/0.20} & \oursrun{\textbf{100.0}} & \oursrun{99.4} & \oursrun{95.3} & \multirow{11}{*}{Gates381} & STDLoc$_{\text{coarse}}$ & \oursrun{ours} & \oursrun{0.46/0.23} & \oursrun{0.57/0.27} & \oursrun{\textbf{100.0}} & \oursrun{98.7} & \oursrun{87.9} \\
         & SplatHLoc$_{\text{coarse}}$ & \oursrun{ours} & \oursrun{0.55/0.24} & \oursrun{0.77/0.27} & \oursrun{\underline{99.6}} & \oursrun{95.3} & \oursrun{73.8} &  & SplatHLoc$_{\text{coarse}}$ & \oursrun{ours} & \oursrun{0.98/0.34} & \oursrun{1.58/0.54} & \oursrun{95.8} & \oursrun{76.0} & \oursrun{50.1} \\
         & ULF-Loc$_{\text{coarse}}$ & \oursrun{ours} & \oursrun{0.34/0.13} & \oursrun{0.38/0.16} & \oursrun{\textbf{100.0}} & \oursrun{99.6} & \oursrun{97.2} &  & ULF-Loc$_{\text{coarse}}$ & \oursrun{ours} & \oursrun{0.35/0.17} & \oursrun{0.43/0.21} & \oursrun{\textbf{100.0}} & \oursrun{99.1} & \oursrun{95.1} \\
         & SplitGS-Loc & \oursrun{ours} & \oursrun{0.31/0.13} & \oursrun{0.35/0.14} & \oursrun{\textbf{100.0}} & \oursrun{\textbf{100.0}} & \oursrun{98.6} &  & SplitGS-Loc & \oursrun{ours} & \oursrun{0.28/0.14} & \oursrun{0.35/0.16} & \oursrun{\textbf{100.0}} & \oursrun{\textbf{100.0}} & \oursrun{96.7} \\
        \cmidrule(lr){2-8}\cmidrule(l){10-16}
         & STDLoc$_{\text{fine}}$ & pub. & 0.36/0.17 & -- & -- & -- & -- &  & STDLoc$_{\text{fine}}$ & pub. & 0.36/0.17 & -- & -- & -- & -- \\
         &  & \oursrun{ours} & \oursrun{0.24/\underline{0.09}} & \oursrun{0.28/0.11} & \oursrun{\textbf{100.0}} & \oursrun{\textbf{100.0}} & \oursrun{98.8} &  &  & \oursrun{ours} & \oursrun{0.24/\underline{0.11}} & \oursrun{\underline{0.31}/\underline{0.14}} & \oursrun{\textbf{100.0}} & \oursrun{\textbf{100.0}} & \oursrun{\underline{97.5}} \\
         & SplatHLoc$_{\text{fine}}$ & pub. & 0.25/0.12 & -- & -- & \textbf{100} & -- &  & SplatHLoc$_{\text{fine}}$ & pub. & 0.30/0.13 & -- & -- & 98.8 & -- \\
         &  & \oursrun{ours} & \oursrun{\underline{0.16}/\textbf{0.07}} & \oursrun{\underline{0.20}/\underline{0.09}} & \oursrun{\textbf{100.0}} & \oursrun{\textbf{100.0}} & \oursrun{\textbf{99.4}} &  &  & \oursrun{ours} & \oursrun{\textbf{0.18}/\textbf{0.09}} & \oursrun{0.32/0.15} & \oursrun{\underline{99.4}} & \oursrun{98.7} & \oursrun{95.7} \\
         & ULF-Loc$_{\text{fine}}$ & pub. & 0.29/0.14 & -- & -- & -- & -- &  & ULF-Loc$_{\text{fine}}$ & pub. & 0.31/0.14 & -- & -- & -- & -- \\
         &  & \oursrun{ours} & \oursrun{0.21/\underline{0.09}} & \oursrun{0.25/0.11} & \oursrun{\textbf{100.0}} & \oursrun{\underline{99.8}} & \oursrun{98.4} &  &  & \oursrun{ours} & \oursrun{\underline{0.23}/\underline{0.11}} & \oursrun{\underline{0.31}/\underline{0.14}} & \oursrun{\textbf{100.0}} & \oursrun{\underline{99.3}} & \oursrun{97.2} \\
        \cmidrule(lr){2-8}\cmidrule(l){10-16}
         & \cellcolor{keylocrow}\textbf{\ourmethod} & \cellcolor{keylocrow} & \cellcolor{keylocrow}\textbf{0.15}/\textbf{0.07} & \cellcolor{keylocrow}\textbf{0.19}/\textbf{0.08} & \cellcolor{keylocrow}\textbf{100.0} & \cellcolor{keylocrow}\textbf{100.0} & \cellcolor{keylocrow}\underline{99.0} &  & \cellcolor{keylocrow}\textbf{\ourmethod} & \cellcolor{keylocrow} & \cellcolor{keylocrow}\textbf{0.18}/\textbf{0.09} & \cellcolor{keylocrow}\textbf{0.23}/\textbf{0.11} & \cellcolor{keylocrow}\textbf{100.0} & \cellcolor{keylocrow}\textbf{100.0} & \cellcolor{keylocrow}\textbf{99.3} \\
        \cmidrule(r){1-8}\cmidrule(l){9-16}
        \multirow{11}{*}{Bed} & STDLoc$_{\text{coarse}}$ & \oursrun{ours} & \oursrun{0.49/0.21} & \oursrun{0.59/0.27} & \oursrun{\textbf{100.0}} & \oursrun{98.4} & \oursrun{91.8} & \multirow{11}{*}{Lounge} & STDLoc$_{\text{coarse}}$ & \oursrun{ours} & \oursrun{0.56/0.21} & \oursrun{31.09/5.08} & \oursrun{96.0} & \oursrun{91.4} & \oursrun{75.2} \\
         & SplatHLoc$_{\text{coarse}}$ & \oursrun{ours} & \oursrun{0.40/0.19} & \oursrun{0.53/0.25} & \oursrun{\textbf{100.0}} & \oursrun{97.5} & \oursrun{89.8} &  & SplatHLoc$_{\text{coarse}}$ & \oursrun{ours} & \oursrun{2.08/0.60} & \oursrun{5.19/1.39} & \oursrun{74.6} & \oursrun{47.1} & \oursrun{17.1} \\
         & ULF-Loc$_{\text{coarse}}$ & \oursrun{ours} & \oursrun{0.34/0.16} & \oursrun{7.46/1.31} & \oursrun{\underline{99.2}} & \oursrun{98.4} & \oursrun{91.8} &  & ULF-Loc$_{\text{coarse}}$ & \oursrun{ours} & \oursrun{0.36/0.16} & \oursrun{11.33/3.23} & \oursrun{96.6} & \oursrun{95.1} & \oursrun{87.2} \\
         & SplitGS-Loc & \oursrun{ours} & \oursrun{0.33/0.14} & \oursrun{0.38/0.18} & \oursrun{\textbf{100.0}} & \oursrun{\textbf{100.0}} & \oursrun{96.7} &  & SplitGS-Loc & \oursrun{ours} & \oursrun{0.42/0.15} & \oursrun{16.85/2.46} & \oursrun{97.6} & \oursrun{96.0} & \oursrun{87.5} \\
        \cmidrule(lr){2-8}\cmidrule(l){10-16}
         & STDLoc$_{\text{fine}}$ & pub. & 0.31/0.16 & -- & -- & -- & -- &  & STDLoc$_{\text{fine}}$ & pub. & 0.47/0.15 & -- & -- & -- & -- \\
         &  & \oursrun{ours} & \oursrun{0.29/0.12} & \oursrun{0.35/0.15} & \oursrun{\textbf{100.0}} & \oursrun{\underline{99.6}} & \oursrun{\underline{98.4}} &  &  & \oursrun{ours} & \oursrun{0.40/0.14} & \oursrun{39.65/5.78} & \oursrun{95.7} & \oursrun{94.5} & \oursrun{88.1} \\
         & SplatHLoc$_{\text{fine}}$ & pub. & 0.24/0.11 & -- & -- & \underline{99.6} & -- &  & SplatHLoc$_{\text{fine}}$ & pub. & 0.48/0.14 & -- & -- & \underline{96.9} & -- \\
         &  & \oursrun{ours} & \oursrun{\underline{0.18}/\textbf{0.08}} & \oursrun{\textbf{0.22}/\textbf{0.10}} & \oursrun{\textbf{100.0}} & \oursrun{\textbf{100.0}} & \oursrun{\textbf{100.0}} &  &  & \oursrun{ours} & \oursrun{0.34/0.12} & \oursrun{\underline{1.58}/\underline{0.58}} & \oursrun{\underline{98.2}} & \oursrun{92.0} & \oursrun{81.3} \\
         & ULF-Loc$_{\text{fine}}$ & pub. & 0.29/0.12 & -- & -- & -- & -- &  & ULF-Loc$_{\text{fine}}$ & pub. & 0.43/0.13 & -- & -- & -- & -- \\
         &  & \oursrun{ours} & \oursrun{0.24/\underline{0.10}} & \oursrun{8.30/1.32} & \oursrun{\underline{99.2}} & \oursrun{98.8} & \oursrun{97.1} &  &  & \oursrun{ours} & \oursrun{\underline{0.29}/\underline{0.11}} & \oursrun{11.37/3.50} & \oursrun{96.3} & \oursrun{96.0} & \oursrun{\underline{92.0}} \\
        \cmidrule(lr){2-8}\cmidrule(l){10-16}
         & \cellcolor{keylocrow}\textbf{\ourmethod} & \cellcolor{keylocrow} & \cellcolor{keylocrow}\textbf{0.17}/\textbf{0.08} & \cellcolor{keylocrow}\underline{0.23}/\underline{0.11} & \cellcolor{keylocrow}\textbf{100.0} & \cellcolor{keylocrow}\textbf{100.0} & \cellcolor{keylocrow}98.0 &  & \cellcolor{keylocrow}\textbf{\ourmethod} & \cellcolor{keylocrow} & \cellcolor{keylocrow}\textbf{0.24}/\textbf{0.09} & \cellcolor{keylocrow}\textbf{0.28}/\textbf{0.11} & \cellcolor{keylocrow}\textbf{100.0} & \cellcolor{keylocrow}\textbf{100.0} & \cellcolor{keylocrow}\textbf{98.8} \\
        \cmidrule(r){1-8}\cmidrule(l){9-16}
        \multirow{11}{*}{Kitchen-2} & STDLoc$_{\text{coarse}}$ & \oursrun{ours} & \oursrun{0.31/0.16} & \oursrun{0.65/0.48} & \oursrun{\underline{99.6}} & \oursrun{\underline{99.6}} & \oursrun{98.7} & \multirow{11}{*}{Manolis} & STDLoc$_{\text{coarse}}$ & \oursrun{ours} & \oursrun{0.49/0.23} & \oursrun{0.65/0.30} & \oursrun{\textbf{100.0}} & \oursrun{97.4} & \oursrun{84.0} \\
         & SplatHLoc$_{\text{coarse}}$ & \oursrun{ours} & \oursrun{0.29/0.14} & \oursrun{0.45/0.20} & \oursrun{\textbf{100.0}} & \oursrun{98.3} & \oursrun{91.3} &  & SplatHLoc$_{\text{coarse}}$ & \oursrun{ours} & \oursrun{1.15/0.41} & \oursrun{2.13/0.83} & \oursrun{88.8} & \oursrun{71.9} & \oursrun{47.0} \\
         & ULF-Loc$_{\text{coarse}}$ & \oursrun{ours} & \oursrun{0.18/0.10} & \oursrun{0.22/0.12} & \oursrun{\textbf{100.0}} & \oursrun{\textbf{100.0}} & \oursrun{\underline{99.1}} &  & ULF-Loc$_{\text{coarse}}$ & \oursrun{ours} & \oursrun{0.33/0.17} & \oursrun{9.46/2.54} & \oursrun{97.9} & \oursrun{97.9} & \oursrun{95.3} \\
         & SplitGS-Loc & \oursrun{ours} & \oursrun{0.28/0.14} & \oursrun{0.29/0.16} & \oursrun{\textbf{100.0}} & \oursrun{\textbf{100.0}} & \oursrun{\underline{99.1}} &  & SplitGS-Loc & \oursrun{ours} & \oursrun{0.34/0.16} & \oursrun{\underline{0.45}/\underline{0.20}} & \oursrun{\textbf{100.0}} & \oursrun{97.8} & \oursrun{93.4} \\
        \cmidrule(lr){2-8}\cmidrule(l){10-16}
         & STDLoc$_{\text{fine}}$ & pub. & 0.28/0.18 & -- & -- & -- & -- &  & STDLoc$_{\text{fine}}$ & pub. & 0.34/0.17 & -- & -- & -- & -- \\
         &  & \oursrun{ours} & \oursrun{0.22/0.12} & \oursrun{0.26/0.14} & \oursrun{\textbf{100.0}} & \oursrun{\underline{99.6}} & \oursrun{\underline{99.1}} &  &  & \oursrun{ours} & \oursrun{0.26/0.12} & \oursrun{1.35/0.60} & \oursrun{\underline{99.6}} & \oursrun{\underline{98.9}} & \oursrun{91.8} \\
         & SplatHLoc$_{\text{fine}}$ & pub. & 0.25/0.17 & -- & -- & \textbf{100} & -- &  & SplatHLoc$_{\text{fine}}$ & pub. & 0.32/0.13 & -- & -- & 93.1 & -- \\
         &  & \oursrun{ours} & \oursrun{\underline{0.14}/0.09} & \oursrun{0.19/0.11} & \oursrun{\textbf{100.0}} & \oursrun{\textbf{100.0}} & \oursrun{98.3} &  &  & \oursrun{ours} & \oursrun{\underline{0.20}/\underline{0.10}} & \oursrun{0.82/0.37} & \oursrun{95.7} & \oursrun{93.1} & \oursrun{88.6} \\
         & ULF-Loc$_{\text{fine}}$ & pub. & 0.25/0.17 & -- & -- & -- & -- &  & ULF-Loc$_{\text{fine}}$ & pub. & 0.32/0.15 & -- & -- & -- & -- \\
         &  & \oursrun{ours} & \oursrun{\underline{0.14}/\underline{0.08}} & \oursrun{\underline{0.18}/\underline{0.10}} & \oursrun{\textbf{100.0}} & \oursrun{\textbf{100.0}} & \oursrun{\textbf{99.6}} &  &  & \oursrun{ours} & \oursrun{0.25/0.12} & \oursrun{11.89/2.69} & \oursrun{97.5} & \oursrun{97.4} & \oursrun{\underline{96.5}} \\
        \cmidrule(lr){2-8}\cmidrule(l){10-16}
         & \cellcolor{keylocrow}\textbf{\ourmethod} & \cellcolor{keylocrow} & \cellcolor{keylocrow}\textbf{0.12}/\textbf{0.06} & \cellcolor{keylocrow}\textbf{0.16}/\textbf{0.09} & \cellcolor{keylocrow}\textbf{100.0} & \cellcolor{keylocrow}\underline{99.6} & \cellcolor{keylocrow}\underline{99.1} &  & \cellcolor{keylocrow}\textbf{\ourmethod} & \cellcolor{keylocrow} & \cellcolor{keylocrow}\textbf{0.19}/\textbf{0.09} & \cellcolor{keylocrow}\textbf{0.22}/\textbf{0.11} & \cellcolor{keylocrow}\textbf{100.0} & \cellcolor{keylocrow}\textbf{100.0} & \cellcolor{keylocrow}\textbf{99.9} \\
        \cmidrule(r){1-8}\cmidrule(l){9-16}
        \multirow{11}{*}{Living-2} & STDLoc$_{\text{coarse}}$ & \oursrun{ours} & \oursrun{0.47/0.20} & \oursrun{0.51/0.22} & \oursrun{\textbf{100.0}} & \oursrun{\textbf{100.0}} & \oursrun{94.2} & \multirow{11}{*}{5a} & STDLoc$_{\text{coarse}}$ & \oursrun{ours} & \oursrun{0.99/0.42} & \oursrun{1.64/0.70} & \oursrun{95.0} & \oursrun{82.7} & \oursrun{50.1} \\
         & SplatHLoc$_{\text{coarse}}$ & \oursrun{ours} & \oursrun{1.30/0.32} & \oursrun{1.54/0.46} & \oursrun{\underline{99.4}} & \oursrun{74.7} & \oursrun{35.4} &  & SplatHLoc$_{\text{coarse}}$ & \oursrun{ours} & \oursrun{1.45/0.55} & \oursrun{2.07/0.82} & \oursrun{91.5} & \oursrun{70.6} & \oursrun{30.2} \\
         & ULF-Loc$_{\text{coarse}}$ & \oursrun{ours} & \oursrun{0.39/0.16} & \oursrun{0.44/0.19} & \oursrun{\textbf{100.0}} & \oursrun{\underline{99.7}} & \oursrun{96.4} &  & ULF-Loc$_{\text{coarse}}$ & \oursrun{ours} & \oursrun{0.64/0.27} & \oursrun{1.40/0.54} & \oursrun{96.4} & \oursrun{94.0} & \oursrun{71.4} \\
         & SplitGS-Loc & \oursrun{ours} & \oursrun{0.30/0.14} & \oursrun{0.35/0.16} & \oursrun{\textbf{100.0}} & \oursrun{\textbf{100.0}} & \oursrun{98.1} &  & SplitGS-Loc & \oursrun{ours} & \oursrun{0.68/0.30} & \oursrun{\underline{0.88}/\underline{0.40}} & \oursrun{\underline{99.2}} & \oursrun{95.4} & \oursrun{73.0} \\
        \cmidrule(lr){2-8}\cmidrule(l){10-16}
         & STDLoc$_{\text{fine}}$ & pub. & 0.31/0.13 & -- & -- & -- & -- &  & STDLoc$_{\text{fine}}$ & pub. & 0.58/0.24 & -- & -- & -- & -- \\
         &  & \oursrun{ours} & \oursrun{0.26/0.11} & \oursrun{0.30/0.14} & \oursrun{\textbf{100.0}} & \oursrun{\textbf{100.0}} & \oursrun{97.8} &  &  & \oursrun{ours} & \oursrun{0.53/0.25} & \oursrun{11.39/5.82} & \oursrun{94.8} & \oursrun{90.1} & \oursrun{74.4} \\
         & SplatHLoc$_{\text{fine}}$ & pub. & 0.25/0.12 & -- & -- & \textbf{100} & -- &  & SplatHLoc$_{\text{fine}}$ & pub. & \textbf{0.37}/\textbf{0.16} & -- & -- & \underline{96.6} & -- \\
         &  & \oursrun{ours} & \oursrun{\underline{0.21}/\underline{0.09}} & \oursrun{\underline{0.27}/\underline{0.12}} & \oursrun{\textbf{100.0}} & \oursrun{\textbf{100.0}} & \oursrun{97.8} &  &  & \oursrun{ours} & \oursrun{0.49/0.22} & \oursrun{1.05/0.45} & \oursrun{95.6} & \oursrun{90.1} & \oursrun{\underline{79.1}} \\
         & ULF-Loc$_{\text{fine}}$ & pub. & 0.26/0.12 & -- & -- & -- & -- &  & ULF-Loc$_{\text{fine}}$ & pub. & 0.47/0.22 & -- & -- & -- & -- \\
         &  & \oursrun{ours} & \oursrun{0.29/0.11} & \oursrun{0.32/0.14} & \oursrun{\textbf{100.0}} & \oursrun{\textbf{100.0}} & \oursrun{\textbf{99.2}} &  &  & \oursrun{ours} & \oursrun{0.54/\underline{0.21}} & \oursrun{1.33/2.99} & \oursrun{92.6} & \oursrun{90.1} & \oursrun{78.1} \\
        \cmidrule(lr){2-8}\cmidrule(l){10-16}
         & \cellcolor{keylocrow}\textbf{\ourmethod} & \cellcolor{keylocrow} & \cellcolor{keylocrow}\textbf{0.20}/\textbf{0.08} & \cellcolor{keylocrow}\textbf{0.23}/\textbf{0.11} & \cellcolor{keylocrow}\textbf{100.0} & \cellcolor{keylocrow}\textbf{100.0} & \cellcolor{keylocrow}\underline{98.3} &  & \cellcolor{keylocrow}\textbf{\ourmethod} & \cellcolor{keylocrow} & \cellcolor{keylocrow}\underline{0.44}/\underline{0.21} & \cellcolor{keylocrow}\textbf{0.61}/\textbf{0.27} & \cellcolor{keylocrow}\textbf{99.6} & \cellcolor{keylocrow}\textbf{97.2} & \cellcolor{keylocrow}\textbf{87.5} \\
        \cmidrule(r){1-8}\cmidrule(l){9-16}
        \multirow{11}{*}{Luke} & STDLoc$_{\text{coarse}}$ & \oursrun{ours} & \oursrun{0.71/0.31} & \oursrun{3.49/1.36} & \oursrun{99.0} & \oursrun{94.6} & \oursrun{64.7} & \multirow{11}{*}{5b} & STDLoc$_{\text{coarse}}$ & \oursrun{ours} & \oursrun{0.70/0.26} & \oursrun{0.98/0.36} & \oursrun{98.8} & \oursrun{90.1} & \oursrun{65.4} \\
         & SplatHLoc$_{\text{coarse}}$ & \oursrun{ours} & \oursrun{2.70/0.56} & \oursrun{3.73/0.97} & \oursrun{70.2} & \oursrun{39.6} & \oursrun{22.4} &  & SplatHLoc$_{\text{coarse}}$ & \oursrun{ours} & \oursrun{3.37/0.50} & \oursrun{4.53/1.10} & \oursrun{68.9} & \oursrun{29.1} & \oursrun{11.4} \\
         & ULF-Loc$_{\text{coarse}}$ & \oursrun{ours} & \oursrun{0.44/0.21} & \oursrun{1.10/0.45} & \oursrun{\underline{99.8}} & \oursrun{\underline{99.7}} & \oursrun{\underline{87.3}} &  & ULF-Loc$_{\text{coarse}}$ & \oursrun{ours} & \oursrun{0.57/0.19} & \oursrun{0.68/0.24} & \oursrun{\underline{99.3}} & \oursrun{\underline{98.3}} & \oursrun{84.4} \\
         & SplitGS-Loc & \oursrun{ours} & \oursrun{0.47/0.20} & \oursrun{\underline{0.58}/\underline{0.25}} & \oursrun{\underline{99.8}} & \oursrun{\underline{99.7}} & \oursrun{85.6} &  & SplitGS-Loc & \oursrun{ours} & \oursrun{0.51/0.17} & \oursrun{0.68/\underline{0.23}} & \oursrun{99.0} & \oursrun{97.3} & \oursrun{86.2} \\
        \cmidrule(lr){2-8}\cmidrule(l){10-16}
         & STDLoc$_{\text{fine}}$ & pub. & 0.49/0.20 & -- & -- & -- & -- &  & STDLoc$_{\text{fine}}$ & pub. & 0.57/0.22 & -- & -- & -- & -- \\
         &  & \oursrun{ours} & \oursrun{0.45/0.19} & \oursrun{12.87/4.86} & \oursrun{95.7} & \oursrun{94.9} & \oursrun{82.1} &  &  & \oursrun{ours} & \oursrun{0.41/0.15} & \oursrun{9.57/3.72} & \oursrun{94.8} & \oursrun{92.1} & \oursrun{84.0} \\
         & SplatHLoc$_{\text{fine}}$ & pub. & 0.45/0.18 & -- & -- & 97.3 & -- &  & SplatHLoc$_{\text{fine}}$ & pub. & \underline{0.36}/0.14 & -- & -- & 86.9 & -- \\
         &  & \oursrun{ours} & \oursrun{\underline{0.34}/\underline{0.13}} & \oursrun{0.80/0.32} & \oursrun{97.3} & \oursrun{93.1} & \oursrun{85.4} &  &  & \oursrun{ours} & \oursrun{0.38/\underline{0.13}} & \oursrun{1.48/0.54} & \oursrun{90.6} & \oursrun{82.2} & \oursrun{75.6} \\
         & ULF-Loc$_{\text{fine}}$ & pub. & 0.41/0.17 & -- & -- & -- & -- &  & ULF-Loc$_{\text{fine}}$ & pub. & 0.38/0.16 & -- & -- & -- & -- \\
         &  & \oursrun{ours} & \oursrun{0.35/0.14} & \oursrun{1.18/2.52} & \oursrun{97.0} & \oursrun{96.6} & \oursrun{86.7} &  &  & \oursrun{ours} & \oursrun{0.45/0.15} & \oursrun{\underline{0.65}/2.34} & \oursrun{96.8} & \oursrun{95.3} & \oursrun{\underline{87.7}} \\
        \cmidrule(lr){2-8}\cmidrule(l){10-16}
         & \cellcolor{keylocrow}\textbf{\ourmethod} & \cellcolor{keylocrow} & \cellcolor{keylocrow}\textbf{0.25}/\textbf{0.10} & \cellcolor{keylocrow}\textbf{0.32}/\textbf{0.13} & \cellcolor{keylocrow}\textbf{100.0} & \cellcolor{keylocrow}\textbf{99.8} & \cellcolor{keylocrow}\textbf{98.7} &  & \cellcolor{keylocrow}\textbf{\ourmethod} & \cellcolor{keylocrow} & \cellcolor{keylocrow}\textbf{0.28}/\textbf{0.09} & \cellcolor{keylocrow}\textbf{0.38}/\textbf{0.14} & \cellcolor{keylocrow}\textbf{100.0} & \cellcolor{keylocrow}\textbf{99.8} & \cellcolor{keylocrow}\textbf{94.1} \\
        \bottomrule
    \end{tabular}}
    \caption{\textbf{Per-scene results on 12-Scenes} for the methods evaluated in \cref{tab:stagea}. Median and Mean: translation / rotation error (cm/$^\circ$). Src.: Source of the results; pub. = published number; ours, in gray = our run of the official code; --: not published. STDLoc$_{\text{fine}}$: from~\cite{ulfloc2026}. \textbf{Best} and \underline{second best} per scene are highlighted.}
    \label{tab:ps12scenes}
\end{table*}

\begin{table*}[t]
    \def\oursrun#1{\textcolor{black!55}{#1}}  %
    \centering
    \footnotesize
    \renewcommand{\arraystretch}{0.85}
    \setlength{\tabcolsep}{2.5pt}
    \resizebox{\linewidth}{!}{%
    \begin{tabular}{@{}llc cc ccc @{\hspace{10pt}} llc cc ccc@{}}
        \toprule
        & & & & & \multicolumn{3}{c}{Recall (\%)} & & & & & & \multicolumn{3}{c}{Recall (\%)} \\
        \cmidrule(lr){6-8}\cmidrule(l){14-16}
        Scene & Method & Src. & Median & Mean & 10\,cm, 10$^\circ$ & 5\,cm, 5$^\circ$ & 2\,cm, 2$^\circ$ & Scene & Method & Src. & Median & Mean & 10\,cm, 10$^\circ$ & 5\,cm, 5$^\circ$ & 2\,cm, 2$^\circ$ \\
        \midrule
        \multirow{8}{*}{Scene 1} & STDLoc$_{\text{coarse}}$ & \oursrun{ours} & \oursrun{6.76/1.30} & \oursrun{350.0/37.68} & \oursrun{54.2} & \oursrun{43.9} & \oursrun{20.2} & \multirow{8}{*}{Scene 4a} & STDLoc$_{\text{coarse}}$ & \oursrun{ours} & \oursrun{2.52/0.53} & \oursrun{76.6/12.29} & \oursrun{85.4} & \oursrun{72.8} & \oursrun{41.8} \\
         & SplatHLoc$_{\text{coarse}}$ & \oursrun{ours} & \oursrun{12.03/1.68} & \oursrun{\underline{43.5}/12.83} & \oursrun{45.9} & \oursrun{25.7} & \oursrun{8.8} &  & SplatHLoc$_{\text{coarse}}$ & \oursrun{ours} & \oursrun{12.76/2.18} & \oursrun{21.0/3.86} & \oursrun{43.0} & \oursrun{22.2} & \oursrun{6.3} \\
         & ULF-Loc$_{\text{coarse}}$ & \oursrun{ours} & \oursrun{8.53/1.26} & \oursrun{308.4/40.25} & \oursrun{51.3} & \oursrun{43.1} & \oursrun{19.8} &  & ULF-Loc$_{\text{coarse}}$ & \oursrun{ours} & \oursrun{2.40/0.53} & \oursrun{51.1/6.90} & \oursrun{83.5} & \oursrun{75.9} & \oursrun{45.6} \\
         & SplitGS-Loc & \oursrun{ours} & \oursrun{3.68/0.65} & \oursrun{226.6/22.79} & \oursrun{66.2} & \oursrun{\underline{57.1}} & \oursrun{31.9} &  & SplitGS-Loc & \oursrun{ours} & \oursrun{2.00/0.37} & \oursrun{25.5/3.71} & \oursrun{\underline{91.1}} & \oursrun{\underline{82.3}} & \oursrun{50.0} \\
        \cmidrule(lr){2-8}\cmidrule(l){10-16}
         & STDLoc$_{\text{fine}}$ & \oursrun{ours} & \oursrun{4.74/0.84} & \oursrun{369.5/47.11} & \oursrun{57.1} & \oursrun{50.9} & \oursrun{31.8} &  & STDLoc$_{\text{fine}}$ & \oursrun{ours} & \oursrun{1.88/\underline{0.36}} & \oursrun{91.8/14.16} & \oursrun{87.3} & \oursrun{\underline{82.3}} & \oursrun{\underline{55.7}} \\
         & SplatHLoc$_{\text{fine}}$ & \oursrun{ours} & \oursrun{\underline{3.62}/\underline{0.59}} & \oursrun{\textbf{36.1}/\underline{11.75}} & \oursrun{\underline{66.6}} & \oursrun{55.7} & \oursrun{\underline{40.2}} &  & SplatHLoc$_{\text{fine}}$ & \oursrun{ours} & \oursrun{3.38/0.75} & \oursrun{\underline{13.9}/\underline{2.66}} & \oursrun{67.7} & \oursrun{54.4} & \oursrun{41.8} \\
         & ULF-Loc$_{\text{fine}}$ & \oursrun{ours} & \oursrun{7.75/1.39} & \oursrun{326.2/46.23} & \oursrun{50.8} & \oursrun{44.7} & \oursrun{26.5} &  & ULF-Loc$_{\text{fine}}$ & \oursrun{ours} & \oursrun{\underline{1.73}/0.38} & \oursrun{60.8/6.99} & \oursrun{87.3} & \oursrun{81.0} & \oursrun{52.5} \\
        \cmidrule(lr){2-8}\cmidrule(l){10-16}
         & \cellcolor{keylocrow}\textbf{\ourmethod} & \cellcolor{keylocrow} & \cellcolor{keylocrow}\textbf{1.69}/\textbf{0.31} & \cellcolor{keylocrow}67.3/\textbf{11.49} & \cellcolor{keylocrow}\textbf{80.0} & \cellcolor{keylocrow}\textbf{72.3} & \cellcolor{keylocrow}\textbf{53.8} &  & \cellcolor{keylocrow}\textbf{\ourmethod} & \cellcolor{keylocrow} & \cellcolor{keylocrow}\textbf{1.31}/\textbf{0.27} & \cellcolor{keylocrow}\textbf{5.5}/\textbf{1.01} & \cellcolor{keylocrow}\textbf{95.6} & \cellcolor{keylocrow}\textbf{86.1} & \cellcolor{keylocrow}\textbf{65.8} \\
        \cmidrule(r){1-8}\cmidrule(l){9-16}
        \multirow{8}{*}{Scene 2a} & STDLoc$_{\text{coarse}}$ & \oursrun{ours} & \oursrun{3.49/0.37} & \oursrun{75.0/5.81} & \oursrun{87.9} & \oursrun{70.0} & \oursrun{18.3} & \multirow{8}{*}{Scene 5} & STDLoc$_{\text{coarse}}$ & \oursrun{ours} & \oursrun{7.78/1.33} & \oursrun{369.2/30.89} & \oursrun{56.1} & \oursrun{40.1} & \oursrun{12.5} \\
         & SplatHLoc$_{\text{coarse}}$ & \oursrun{ours} & \oursrun{12.19/0.86} & \oursrun{25.7/2.29} & \oursrun{43.2} & \oursrun{26.5} & \oursrun{5.4} &  & SplatHLoc$_{\text{coarse}}$ & \oursrun{ours} & \oursrun{21.41/2.87} & \oursrun{\underline{57.4}/9.73} & \oursrun{20.8} & \oursrun{5.2} & \oursrun{0.2} \\
         & ULF-Loc$_{\text{coarse}}$ & \oursrun{ours} & \oursrun{3.92/0.38} & \oursrun{298.3/11.61} & \oursrun{79.0} & \oursrun{61.5} & \oursrun{17.1} &  & ULF-Loc$_{\text{coarse}}$ & \oursrun{ours} & \oursrun{9.37/1.34} & \oursrun{271.4/39.67} & \oursrun{50.7} & \oursrun{39.2} & \oursrun{17.5} \\
         & SplitGS-Loc & \oursrun{ours} & \oursrun{2.47/0.26} & \oursrun{19.2/1.84} & \oursrun{\underline{95.3}} & \oursrun{\underline{87.5}} & \oursrun{37.4} &  & SplitGS-Loc & \oursrun{ours} & \oursrun{\underline{4.25}/\underline{0.71}} & \oursrun{202.6/17.67} & \oursrun{\underline{68.6}} & \oursrun{\underline{54.0}} & \oursrun{\underline{21.7}} \\
        \cmidrule(lr){2-8}\cmidrule(l){10-16}
         & STDLoc$_{\text{fine}}$ & \oursrun{ours} & \oursrun{2.51/\underline{0.22}} & \oursrun{75.3/7.06} & \oursrun{93.0} & \oursrun{87.2} & \oursrun{36.2} &  & STDLoc$_{\text{fine}}$ & \oursrun{ours} & \oursrun{10.37/1.80} & \oursrun{395.5/44.19} & \oursrun{48.6} & \oursrun{37.5} & \oursrun{11.8} \\
         & SplatHLoc$_{\text{fine}}$ & \oursrun{ours} & \oursrun{\underline{1.91}/0.23} & \oursrun{\underline{14.3}/\underline{1.40}} & \oursrun{76.7} & \oursrun{68.1} & \oursrun{\underline{51.0}} &  & SplatHLoc$_{\text{fine}}$ & \oursrun{ours} & \oursrun{11.18/1.70} & \oursrun{\textbf{47.1}/\underline{8.55}} & \oursrun{47.4} & \oursrun{31.4} & \oursrun{11.6} \\
         & ULF-Loc$_{\text{fine}}$ & \oursrun{ours} & \oursrun{2.61/0.24} & \oursrun{295.8/12.38} & \oursrun{84.4} & \oursrun{79.0} & \oursrun{37.0} &  & ULF-Loc$_{\text{fine}}$ & \oursrun{ours} & \oursrun{10.15/4.02} & \oursrun{282.0/46.36} & \oursrun{46.5} & \oursrun{36.8} & \oursrun{15.3} \\
        \cmidrule(lr){2-8}\cmidrule(l){10-16}
         & \cellcolor{keylocrow}\textbf{\ourmethod} & \cellcolor{keylocrow} & \cellcolor{keylocrow}\textbf{1.19}/\textbf{0.15} & \cellcolor{keylocrow}\textbf{1.6}/\textbf{0.22} & \cellcolor{keylocrow}\textbf{99.2} & \cellcolor{keylocrow}\textbf{96.5} & \cellcolor{keylocrow}\textbf{73.2} &  & \cellcolor{keylocrow}\textbf{\ourmethod} & \cellcolor{keylocrow} & \cellcolor{keylocrow}\textbf{2.13}/\textbf{0.39} & \cellcolor{keylocrow}75.1/\textbf{7.53} & \cellcolor{keylocrow}\textbf{78.3} & \cellcolor{keylocrow}\textbf{68.4} & \cellcolor{keylocrow}\textbf{47.6} \\
        \cmidrule(r){1-8}\cmidrule(l){9-16}
        \multirow{8}{*}{Scene 3} & STDLoc$_{\text{coarse}}$ & \oursrun{ours} & \oursrun{3.71/0.84} & \oursrun{448.9/35.27} & \oursrun{62.5} & \oursrun{54.9} & \oursrun{33.3} & \multirow{8}{*}{Scene 6} & STDLoc$_{\text{coarse}}$ & \oursrun{ours} & \oursrun{3.78/0.81} & \oursrun{283.6/31.83} & \oursrun{59.1} & \oursrun{54.2} & \oursrun{38.7} \\
         & SplatHLoc$_{\text{coarse}}$ & \oursrun{ours} & \oursrun{19.45/2.97} & \oursrun{\underline{61.8}/14.54} & \oursrun{37.5} & \oursrun{18.7} & \oursrun{3.2} &  & SplatHLoc$_{\text{coarse}}$ & \oursrun{ours} & \oursrun{3.98/0.57} & \oursrun{\underline{26.5}/\underline{2.62}} & \oursrun{75.5} & \oursrun{57.6} & \oursrun{26.3} \\
         & ULF-Loc$_{\text{coarse}}$ & \oursrun{ours} & \oursrun{6.30/1.23} & \oursrun{257.0/36.97} & \oursrun{53.7} & \oursrun{47.3} & \oursrun{30.8} &  & ULF-Loc$_{\text{coarse}}$ & \oursrun{ours} & \oursrun{6.51/1.05} & \oursrun{318.3/34.12} & \oursrun{52.9} & \oursrun{48.9} & \oursrun{38.1} \\
         & SplitGS-Loc & \oursrun{ours} & \oursrun{\underline{2.55}/\underline{0.49}} & \oursrun{288.8/22.02} & \oursrun{\underline{73.0}} & \oursrun{\underline{66.7}} & \oursrun{\underline{41.0}} &  & SplitGS-Loc & \oursrun{ours} & \oursrun{1.43/0.35} & \oursrun{120.3/12.13} & \oursrun{81.7} & \oursrun{79.9} & \oursrun{60.7} \\
        \cmidrule(lr){2-8}\cmidrule(l){10-16}
         & STDLoc$_{\text{fine}}$ & \oursrun{ours} & \oursrun{7.54/2.00} & \oursrun{472.5/54.53} & \oursrun{50.2} & \oursrun{46.3} & \oursrun{35.9} &  & STDLoc$_{\text{fine}}$ & \oursrun{ours} & \oursrun{1.58/0.33} & \oursrun{308.7/35.97} & \oursrun{67.8} & \oursrun{66.3} & \oursrun{54.5} \\
         & SplatHLoc$_{\text{fine}}$ & \oursrun{ours} & \oursrun{7.01/1.37} & \oursrun{\textbf{55.0}/\textbf{13.62}} & \oursrun{54.3} & \oursrun{45.1} & \oursrun{32.4} &  & SplatHLoc$_{\text{fine}}$ & \oursrun{ours} & \oursrun{\underline{0.70}/\underline{0.17}} & \oursrun{\textbf{20.4}/\textbf{1.90}} & \oursrun{\underline{93.5}} & \oursrun{\underline{90.4}} & \oursrun{\underline{80.5}} \\
         & ULF-Loc$_{\text{fine}}$ & \oursrun{ours} & \oursrun{6.29/6.50} & \oursrun{265.2/46.10} & \oursrun{45.1} & \oursrun{42.5} & \oursrun{34.0} &  & ULF-Loc$_{\text{fine}}$ & \oursrun{ours} & \oursrun{2.06/0.49} & \oursrun{335.2/39.20} & \oursrun{56.0} & \oursrun{54.8} & \oursrun{49.2} \\
        \cmidrule(lr){2-8}\cmidrule(l){10-16}
         & \cellcolor{keylocrow}\textbf{\ourmethod} & \cellcolor{keylocrow} & \cellcolor{keylocrow}\textbf{1.20}/\textbf{0.28} & \cellcolor{keylocrow}123.2/\underline{13.96} & \cellcolor{keylocrow}\textbf{79.7} & \cellcolor{keylocrow}\textbf{75.9} & \cellcolor{keylocrow}\textbf{64.8} &  & \cellcolor{keylocrow}\textbf{\ourmethod} & \cellcolor{keylocrow} & \cellcolor{keylocrow}\textbf{0.57}/\textbf{0.13} & \cellcolor{keylocrow}45.7/4.32 & \cellcolor{keylocrow}\textbf{94.7} & \cellcolor{keylocrow}\textbf{92.0} & \cellcolor{keylocrow}\textbf{87.6} \\
        \bottomrule
    \end{tabular}}
    \caption{\textbf{Per-scene results on Indoor6} for the methods evaluated in \cref{tab:stagea}. Median and Mean: translation / rotation error (cm/$^\circ$). All baseline numbers, in gray, are our runs of the official code. \textbf{Best} and \underline{second best} per scene are highlighted.}
    \label{tab:psindoor6}
\end{table*}

\clearpage

\end{document}